\documentclass{article}

\usepackage[eandd, preprint]{neurips_2026}

\usepackage{booktabs}
\usepackage{xcolor}
\usepackage{array}
\usepackage{ragged2e}
\usepackage{graphicx}
\usepackage{caption}
\usepackage{microtype}
\usepackage{enumitem}
\usepackage{amsmath}
\usepackage{bm}
\usepackage{mathtools}
\usepackage{bbm}
\usepackage{titletoc}
\usepackage{placeins}
\usepackage{float}
\usepackage{makecell}
\usepackage[scaled]{inconsolata}

\definecolor{headerblue}{RGB}{28, 54, 95}
\definecolor{accentrule}{RGB}{28, 54, 95}
\definecolor{posgreen}{RGB}{39, 174, 96}
\definecolor{negred}{RGB}{192, 57, 43}

\newcolumntype{F}{>{\bfseries\centering\arraybackslash\color{headerblue}}p{1.1cm}}
\newcolumntype{D}{>{\RaggedRight\arraybackslash}X}
\newcolumntype{I}{>{\centering\arraybackslash}p{4.0cm}}

\usepackage{graphicx}
\usepackage{amsmath}

\usepackage[utf8]{inputenc} %
\usepackage[T1]{fontenc}    %
\usepackage{hyperref}       %
\usepackage{url}            %
\usepackage{booktabs}       %
\usepackage{amsfonts}       %
\usepackage{nicefrac}       %
\usepackage{microtype}      %
\usepackage{xcolor}         %
\usepackage{multirow}

\title{Characterizing the Aesthetic Defaults \\ of Generative Image Models}

\author{%
  Maty Bohacek\textsuperscript{1} \quad
  Raina Panda\textsuperscript{2} \quad
  Daniel Fein\textsuperscript{1} \quad
  Arpita Singhal\textsuperscript{1} \\[2pt]
  \textbf{Mark Fiore\textsuperscript{1}} \quad
  \textbf{William T. Freeman\textsuperscript{3}} \quad
  \textbf{Maneesh Agrawala\textsuperscript{1}} \\[4pt]
  \textsuperscript{1}Stanford University \quad
  \textsuperscript{2}UC Davis \quad
  \textsuperscript{3}MIT
}

\makeatletter
\AtBeginDocument{%
  \renewcommand{\NAT@hyper@}[1]{%
    \mbox{\hyper@natlinkstart{\@citeb\@extra@b@citeb}#1\hyper@natlinkend}%
  }%
}
\makeatother

\begin{document}

\maketitle

\begin{abstract}
Contemporary text-to-image (T2I) models are widely observed to exhibit a recognizable, model-specific look even when prompted without stylistic instruction (e.g., the so-called ``Midjourney look'').
However, this default aesthetic has not been explicitly characterized; existing T2I evaluations measure realism, prompt adherence, or pairwise preference, but do not describe what that look actually consists of.
We address this with \textit{LouvreSAE}, a sparse autoencoder over CLIP image embeddings with a vocabulary of ${\sim}800$ interpretable aesthetic concepts (e.g., brushwork, lighting, and texture), and \textit{LatentAesthetic}, an evaluation methodology that uses it to estimate each generator's default aesthetic as a profile over these concepts under content-controlled, style-neutral prompts.
This default aesthetic can be used to compare each model to reference image distributions (from painterly art to photorealistic imagery) and to other models, as well as to track it across version releases.
We apply \textit{LatentAesthetic} to 26 generators released over four years and show that each has a stable, distinctive profile, that all of them are closer to lifestyle and editorial photography than to art-historical imagery, and that model families are converging on a shared aesthetic.
Code, weights, and data are available at \url{https://louvresae.github.io/} for the evaluation of future models.
\end{abstract}
\section{Introduction} 
\label{sec:intro}

\begin{figure}[t]
  \centering
  \includegraphics[width=\linewidth]{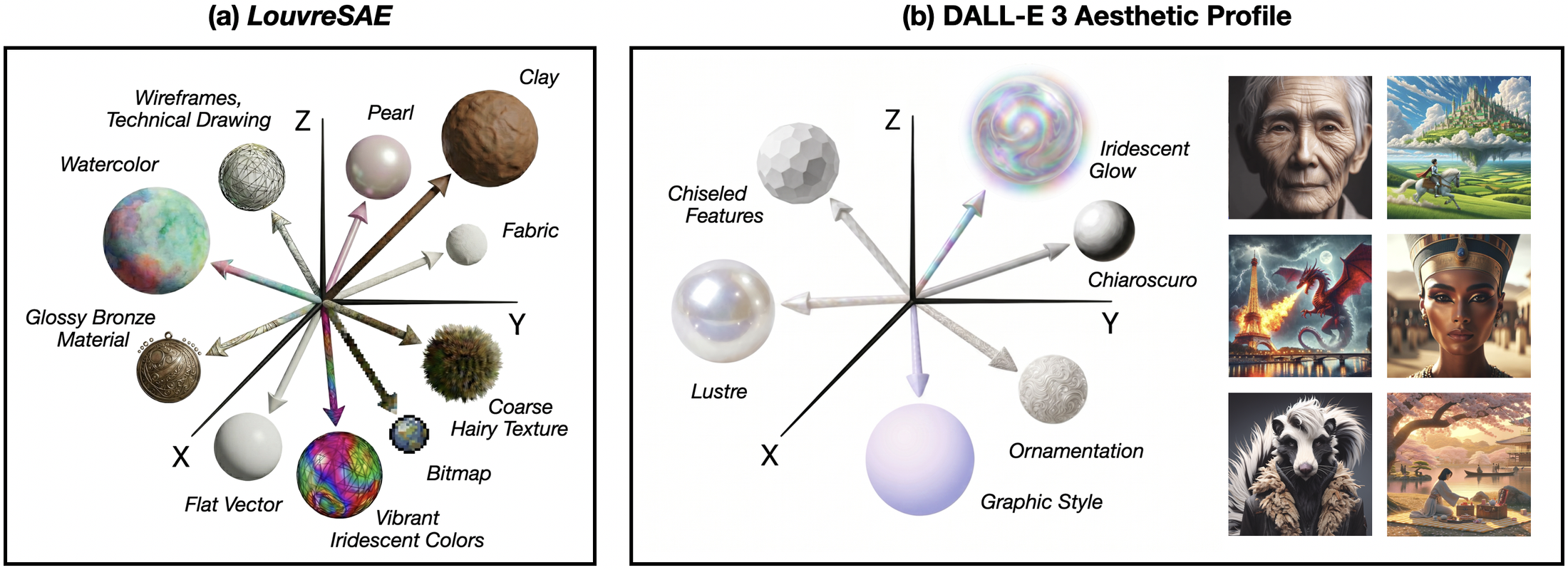}
  \caption{\textbf{Method Overview.} \textbf{(a)} \textit{LouvreSAE} (Sec.~\ref{sec:louvresae}) is a sparse autoencoder over CLIP image embeddings whose dictionary focuses on stylistic, material, and perceptual concepts. \textbf{(b)} Each generator's \emph{default aesthetic profile} is its expected sparse activation in this basis under content-only, style-neutral prompts. We show the profile of DALL-E 3, with its top-activating concepts and representative generations. \textit{LatentAesthetic} (Sec.~\ref{sec:latentaesthetic}) turns these profiles into population-level claims.}
  \label{fig:teaser}
\end{figure}

Generative image models now produce images indistinguishable to the human eye from human-made photographs, paintings, and illustrations~\citep{rombach2022high, podell2023sdxl, esser2024scaling, fluxlabs2024, midjourney2025}, reproduce the styles of famous artists in a zero-shot setting from their name alone~\citep{somepalli2024investigating, somepalli2023diffusion, ruiz2023dreambooth, hu2022lora}, and imitate even lesser-known artists in a few-shot setting from just a handful of examples~\citep{ye2023ip, wang2024instantstyle}. Yet even without stylistic instruction, contemporary text-to-image (T2I) models produce outputs with a recognizable, model-specific look---such as the ``Midjourney look'' or the ``DALL{\textperiodcentered}E sheen''~\citep{gioia2025, smith2026ai, shin2026interrogating}. Analyses of generated imagery in the CLIP space~\citep{radford2021learning} confirm this empirically~\citep{naseh2025text, naseh2026identifying}, echoing earlier forensic fingerprints of GANs and diffusion models~\citep{marra2019gans, yu2019attributing, wang2020cnn, corvi2023detection, sha2023defake}.

Despite numerous qualitative observations of this property, the features that make up these stylistic profiles have not been formally characterized, and characterizing them is not yet a standard form of T2I evaluation. This gap persists even though T2I models are evaluated extensively, including through distributional metrics~\citep{heusel2017gans, hessel2021clipscore} that score realism on scalars of contested validity~\citep{stein2023exposing, naeem2020reliable, sajjadi2018assessing, friedman2022vendi}, capability benchmarks~\citep{huang2023t2i, ghosh2023geneval, hu2023tifa, wu2024conceptmix} that target compositional stress tests, preference datasets~\citep{kirstain2023pick, wu2023human, ma2025hpsv3, xu2023imagereward} and aesthetic-quality scores~\mbox{\citep{murray2012ava, talebi2018nima}} that compress aesthetics into a single judgment, and holistic benchmarks~\citep{lee2023holistic, cho2023dall} that ask whether outputs are pleasing without characterizing them. Multi-generator datasets~\citep{wang2023diffusiondb, zhu2023genimage, hong2024wildfake, bertazzini2025dragon} often likewise target forensic detection, using prompt distributions that include style descriptions. The closest prior work~\citep{naseh2025text, naseh2026identifying} finds model signatures in CLIP space, but does not identify which concepts drive them, how they shift across releases, or how they relate to real-world distributions. This leaves the stylistic-diversity questions raised by the algorithmic-monoculture~\citep{kleinberg2021algorithmic, bommasani2022picking, doshi2024generative, anderson2024evaluating} and sociotechnical~\citep{bianchi2023easily} literature unanswered from a technical standpoint.

\paragraph{This work.} As illustrated in Fig.~\ref{fig:teaser}, we propose an evaluation methodology that addresses this gap. First, we introduce a concept-level sparse decomposition of image embeddings, aimed at establishing the presence and intensity of aesthetic concepts. To be consistent with existing T2I objectives and evaluation tooling~\citep{naseh2025text}, this decomposition operates in the CLIP space. We build on sparse autoencoders (SAEs), which have been shown to convert dense embeddings into sparse activations over an interpretable dictionary~\citep{lim2024sparse, zaigrajew2025interpreting, fel2025archetypal, bricken2023towards, gandelsman2023interpreting, surkov2025unpacking, cywinski2025saeuron, bohacek2025uncovering}, complementing approaches based on pre-specified directions~\citep{kim2018interpretability, bills2023language}. However, generic SAEs on CLIP primarily allocate capacity to object content~\citep{lim2024sparse}, which narrows their usefulness in this context. We therefore train \textit{LouvreSAE} on ${\sim}5$M art- and style-dominated images, with an autointerpretability filter retaining ${\sim}800$ aesthetic concepts. Second, we build \textit{LatentAesthetic}, which applies this decomposition under content-controlled, style-neutral prompts and specifies the prompt distribution and evaluation as modular components~\citep{gebru2021datasheets, mitchell2019model} that can be re-instantiated for future releases. Code, weights, data, and documentation~\citep{gebru2021datasheets, mitchell2019model, pushkarna2022data} are available at \href{https://louvresae.github.io}{\texttt{louvresae.github.io}}. Our contributions are as follows:

\begin{itemize}[leftmargin=14pt, itemsep=2pt, topsep=2pt, parsep=2pt, partopsep=2pt]
\item \textbf{\textit{LouvreSAE} (Sec.~\ref{sec:louvresae}).} An SAE over CLIP with a curated ${\sim}800$-concept aesthetic vocabulary spanning brushwork, texture, lighting, palette, and composition. We formalize a generator's default aesthetic as its expected sparse activation under content-only prompts, and verify that our dictionary describes style substantially better than existing SAEs on top of CLIP.

\item \textbf{\textit{LatentAesthetic} (Sec.~\ref{sec:latentaesthetic}).} An evaluation methodology around \textit{LouvreSAE} that combines \emph{(i)} a content-stratified, style-neutral prompt distribution; \emph{(ii)} grounding with respect to real-world reference distributions; \emph{(iii)} a statistical testing mechanism for FDR-corrected per-concept comparisons, cross-model clustering, temporal-drift regression, and within-release variant testing; and \emph{(iv)} documentation of assumptions and supported claims.

\item \textbf{Empirical findings across 26 generators (Sec.~\ref{sec:findings}).} Across four years of releases, our methodology lets us answer whether generators have innate aesthetic profiles \emph{(RQ1)}, whether these are preserved across variants and scales \emph{(RQ2)}, how families develop style across releases \emph{(RQ3)}, whether they pull toward photographic or art-historical styles \emph{(RQ4)}, and whether profiles are converging \emph{(RQ5)}. To our knowledge, our findings provide the first concept-level characterization of the aesthetic contraction anticipated by the algorithmic-monoculture literature (Sec.~\ref{sec:discussion}).
\end{itemize}
\section{\textit{LouvreSAE}: A Style-Trained SAE for Decomposing Default T2I Aesthetics}
\label{sec:louvresae}

We introduce \textit{LouvreSAE}, a sparse autoencoder (SAE) trained on CLIP image embeddings to capture stylistic, perceptual, and compositional features~\citep{bricken2023towards, lim2024sparse, zaigrajew2025interpreting}. We achieve this through an art- and style-heavy training mixture combined with a downstream interpretability filter. Below, we formalize the decomposition (Sec.~\ref{subsec:notation}), describe the architecture, training procedure (Sec.~\ref{subsec:training_overview}), and autointerpretability pipeline (Sec.~\ref{subsec:dictionary}), and compare style specificity against an existing CLIP SAE (Sec.~\ref{subsec:vs_featlab}). Details are in App.~\ref{app:louvresae}.

\begin{figure*}[t]
\centering
\renewcommand{\arraystretch}{1.05}
\setlength{\tabcolsep}{4pt}

\begin{tabular}{
    >{\centering\arraybackslash}m{2.8cm}
    >{\centering\arraybackslash}m{1.55cm}|
    >{\centering\arraybackslash}m{1.55cm}
    >{\centering\arraybackslash}m{1.55cm}
    >{\centering\arraybackslash}m{1.55cm}
    >{\centering\arraybackslash}m{1.55cm}
    >{\centering\arraybackslash}m{1.55cm}
}
\toprule
\multicolumn{2}{c|}{\textbf{Concept}} &
\multicolumn{5}{c}{\textbf{Representative Exemplars}} \\
\midrule

\raisebox{0pt}[0pt][0pt]{%
\parbox{2.8cm}{\centering
    Surreal Volumetric Curvature\\[3pt]
    \colorbox{gray!20}{\parbox{2.4cm}{\centering Artistic\\Aesthetics}}
}}
&
\includegraphics[width=1.55cm,height=1.55cm]{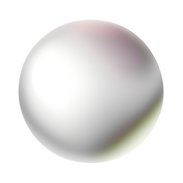}
&
\includegraphics[width=1.55cm,height=1.55cm]{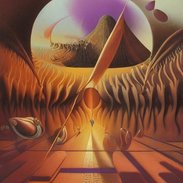}
&
\includegraphics[width=1.55cm,height=1.55cm]{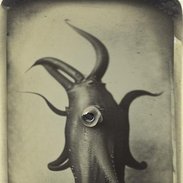}
&
\includegraphics[width=1.55cm,height=1.55cm]{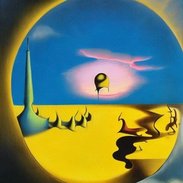}
&
\includegraphics[width=1.55cm,height=1.55cm]{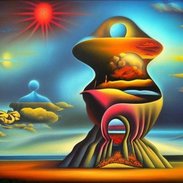}
&
\includegraphics[width=1.55cm,height=1.55cm]{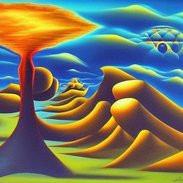}
\\

\raisebox{0pt}[0pt][0pt]{%
\parbox{2.8cm}{\centering
   Watercolor\\[3pt]
    \colorbox{gray!20}{\parbox{2.4cm}{\centering Artistic \\ Aesthetics}}
}}
&
\includegraphics[width=1.55cm,height=1.55cm]{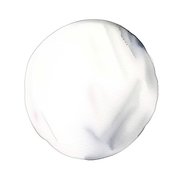}
&
\includegraphics[width=1.55cm,height=1.55cm]{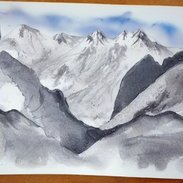}
&
\includegraphics[width=1.55cm,height=1.55cm]{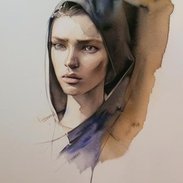}
&
\includegraphics[width=1.55cm,height=1.55cm]{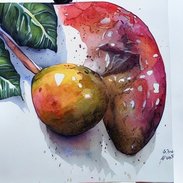}
&
\includegraphics[width=1.55cm,height=1.55cm]{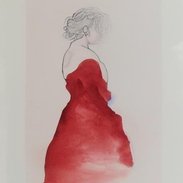}
&
\includegraphics[width=1.55cm,height=1.55cm]{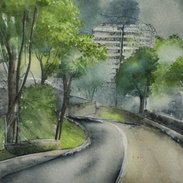}
\\

\bottomrule
\end{tabular}

\caption{
\textbf{Examples of \textit{LouvreSAE} Concepts.} Shown above are the autointerpretability name and label, the prototype visualization, and four representative exemplars for two representative concepts.}
\label{fig:louvre_concept_examples}
\end{figure*}

\subsection{Sparse Decomposition of CLIP Embeddings}
\label{subsec:notation}

Let $\mathcal{X}$ denote the image space and $\phi : \mathcal{X} \to \mathbb{R}^{D}$ a frozen CLIP image encoder with embedding dimension~$D$. We use OpenCLIP ViT-bigG/14~\citep{ilharco2021openclip, schuhmann2022laion} throughout ($D = 1280$). An SAE on top of $\phi$ consists of an encoder $f : \mathbb{R}^{D} \to \mathbb{R}^{M}_{\ge 0}$, which maps an embedding to the activations of $M$ concepts, and a decoder with dictionary $\mathbf{W} \in \mathbb{R}^{D \times M}$, whose columns $\mathbf{w}_{k} \in \mathbb{R}^{D}$ are the corresponding concept directions. For an image $\mathbf{x} \in \mathcal{X}$, the encoder gives the concept activations $\mathbf{z}(\mathbf{x})$, and the decoder reconstructs the image embedding as a weighted sum of concept directions,
\begin{equation}
    \mathbf{z}(\mathbf{x}) \;=\; f\!\left(\phi(\mathbf{x})\right) \;\in\; \mathbb{R}^{M}_{\ge 0}, \qquad \hat{\phi}(\mathbf{x}) \;=\; \mathbf{W} \mathbf{z}(\mathbf{x}) \;=\; \sum_{k=1}^{M} z_{k}(\mathbf{x})\,\mathbf{w}_{k},
    \label{eq:concept_activation}
\end{equation}
where $z_{k}(\mathbf{x})$ is the activation of concept $k$. Because the SAE is sparse, only a few concepts are active for any given image (about $32$; App.~\ref{app:louvresae_training}). Through a process commonly referred to as autointerpretability, each concept is given a short natural-language description $c_{k}$ (Sec.~\ref{subsec:dictionary}), yielding a label set $\mathcal{C} = \{c_{1}, \dots, c_{M}\}$. We only keep labeled concepts that describe aesthetic, stylistic, or perceptual properties; we refer to this subset $\mathcal{A} \subseteq [M]$ as the \emph{aesthetic vocabulary}. When it is clear from context, we drop $\mathbf{x}$ and write $\mathbf{z}, z_{k}, \hat{\phi}$.

Given a T2I generator $g : \mathcal{T} \times \mathcal{N} \to \mathcal{X}$ that maps a prompt $\mathbf{t}$ and noise $\eta \sim \mathcal{N}(\bm{0}, \bm{I})$ to an image, and a prompt distribution $\mathcal{P}$ over $\mathcal{T}$, we define $g$'s \emph{aesthetic profile} under $\mathcal{P}$ as the mean activation across the aesthetic vocabulary,
\begin{equation}
    \bar{z}_{g,k}(\mathcal{P}) \;=\; \mathbb{E}_{\,\mathbf{t} \sim \mathcal{P},\, \eta \sim \mathcal{N}(\bm{0},\bm{I})}\!\left[\, z_{k}\!\left(g(\mathbf{t}, \eta)\right) \,\right], \qquad k \in \mathcal{A},
    \label{eq:concept_profile}
\end{equation}
forming the vector $\bar{\mathbf{z}}_{g}(\mathcal{P}) \in \mathbb{R}^{|\mathcal{A}|}_{\ge 0}$. When $\mathcal{P}$ consists of content-only, style-neutral prompts (Sec.~\ref{sec:latentaesthetic}), we call $\bar{\mathbf{z}}_{g}(\mathcal{P})$ the \emph{default aesthetic} of $g$, as it describes how $g$ renders images without stylistic instruction in terms of the interpretable concepts $\{c_{k}\}_{k \in \mathcal{A}}$. This profile is a function of the training recipe and the filter over autointerpretability labels, which inform how the SAE allocates capacity in the CLIP space and which concepts ultimately pass into $\mathcal{A}$, respectively (Secs.~\ref{subsec:training_overview} and~\ref{subsec:dictionary}).

\subsection{Architecture and Training}
\label{subsec:training_overview}

\textit{LouvreSAE} uses the BatchTopK SAE architecture~\citep{bussmann2024batchtopk}, which enforces sparsity across a batch. We train on ${\sim}5.15$M images from an art- and style-heavy data mixture, where WikiArt~\citep{karayev2013recognizing}, LAION Art~\citep{schuhmann2022laion}, and StyleBreeder~\citep{zheng2024stylebreeder} make up $54\%$ of the data and the rest comes from LAION-5B~\citep{schuhmann2022laion} and ImageNet~\citep{deng2009imagenet} to maintain general semantic coverage. Because of this data mixture, the learned dictionary directions primarily capture visual properties of art and stylized imagery (see Sec.~\ref{subsec:vs_featlab}). We sweep across hyperparameters and select the Pareto-optimal checkpoint; full training details are in App.~\ref{app:louvresae_training}.

\subsection{Concept Dictionary and the Aesthetic Vocabulary \texorpdfstring{$\mathcal{A}$}{A}}
\label{subsec:dictionary}

The trained SAE learns $20{,}480$ concept directions, each labeled by a vision-language model (VLM) and filtered out if it does not pertain to aesthetics, which yields the vocabulary $\mathcal{A}$ of Eq.~\ref{eq:concept_profile}.

\paragraph{Concept labeling.} Each concept's label is produced by a VLM (Gemini 2.5 Flash), instructed to describe in a few words a shared property visible in a representative collage. This collage comprises a grid of $12$ training images that activate the concept most strongly and a prototype visualization, which shows the concept applied to a plain white sphere at increasing strength, to avoid any semantic confounding. Specifically, we take an image of a white sphere, turn it into a CLIP embedding, shift it along the decoder direction $\mathbf{w}_{k}$, and decode the result back into an image (App.~\ref{app:steering}). Since the sphere has no object content of its own, the prototype isolates the concept's effect on lighting, texture, and material. We group all labels into a coarse taxonomy, where an LLM proposes a category for each one, and a human verifies it. We provide the full prompts, category counts, and verification details in App.~\ref{app:autointerp}, and an ablation without the prototype in App.~\ref{app:concept_validity}.

\paragraph{Aesthetic filtering.} A concept $k$ belongs to $\mathcal{A}$ if its taxonomy category describes an aesthetic property: style and cultural aesthetics, reflectivity and specular light, lighting and shading, texture and material, color and chroma, form and geometry, or pattern and composition. We filter out concepts labeled as objects, scenes, text and watermarks, compression artifacts, or NSFW content. This leaves $807$ of the original $M = 20{,}480$ dictionary directions to form $\mathcal{A}$.

\begin{figure*}[t]
\centering
\renewcommand{\arraystretch}{1.05}
\setlength{\tabcolsep}{4pt}

\begin{tabular}{
    >{\centering\arraybackslash}m{0.6cm}
    >{\centering\arraybackslash}m{2.8cm}
    >{\centering\arraybackslash}m{1.55cm}|
    >{\centering\arraybackslash}m{1.55cm}
    >{\centering\arraybackslash}m{1.55cm}
    >{\centering\arraybackslash}m{1.55cm}
    >{\centering\arraybackslash}m{1.55cm}
    >{\centering\arraybackslash}m{0.6cm}
}
\toprule
& \multicolumn{2}{c|}{\textbf{Concept}} &
$\boldsymbol{\alpha_1}$ &
$\boldsymbol{\alpha_2}$ &
$\boldsymbol{\alpha_3}$ &
$\boldsymbol{\alpha_4}$ & \\
\midrule

&
\raisebox{0pt}[0pt][0pt]{%
\parbox{2.8cm}{\centering
    Painterliness\\[3pt]
    \colorbox{gray!20}{\parbox{2.4cm}{\centering Artistic Aesthetics}}
}}
&
\includegraphics[width=1.55cm,height=1.55cm]{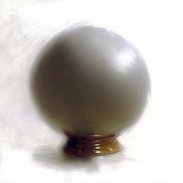}
&
\includegraphics[width=1.55cm,height=1.55cm]{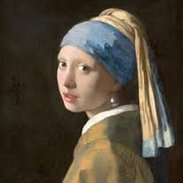}
&
\includegraphics[width=1.55cm,height=1.55cm]{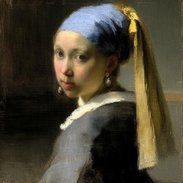}
&
\includegraphics[width=1.55cm,height=1.55cm]{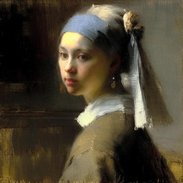}
&
\includegraphics[width=1.55cm,height=1.55cm]{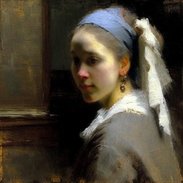} & 
\\[0.35cm]

&
\raisebox{0pt}[0pt][0pt]{%
\parbox{2.8cm}{\centering
    Aerial Perspective\\[3pt]
    \colorbox{gray!20}{\parbox{2.4cm}{\centering Form, Volume, Geometry}}
}}
&
\includegraphics[width=1.55cm,height=1.55cm]{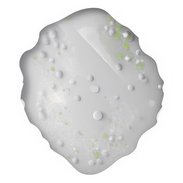}
&
\includegraphics[width=1.55cm,height=1.55cm]{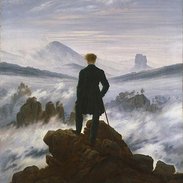}
&
\includegraphics[width=1.55cm,height=1.55cm]{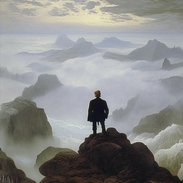}
&
\includegraphics[width=1.55cm,height=1.55cm]{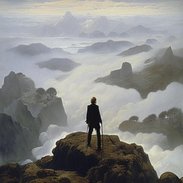}
&
\includegraphics[width=1.55cm,height=1.55cm]{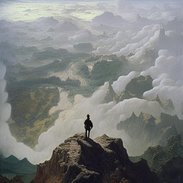} &
\\

\bottomrule
\end{tabular}

\caption{\textbf{Examples of \textit{LouvreSAE} Steering.} Increasing steering intensity governed by the $\alpha$ coefficient is shown above for two concepts.}
\label{fig:louvre_steering_examples}
\end{figure*}

To compute an aesthetic profile $\bar{\mathbf{z}}_{g}(\mathcal{P})$ (Sec.~\ref{sec:latentaesthetic}), we embed each image $\mathbf{x}$ from $g$ using CLIP, pass $\phi(\mathbf{x})$ through the SAE to get $\mathbf{z}(\mathbf{x})$, keep only the $|\mathcal{A}|$ aesthetic dimensions, and average over the generator's images. Fig.~\ref{fig:louvre_concept_examples} shows representative concepts and Fig.~\ref{fig:louvre_steering_examples} steering examples, where we add a concept's direction to an image at increasing strength; more of both are in Apps.~\ref{app:additional_concepts} and~\ref{app:additional_steering}.

\subsection{Is \textit{LouvreSAE} Suitable for Style-Related Tasks?}

Before evaluating T2I generators in Sec.~\ref{sec:findings}, we test whether $\mathcal{A}$ captures meaningful stylistic signal on human artists, whose largely consistent styles give us a known ground truth.\footnote{Artists do, of course, evolve throughout their careers---sometimes gradually, and other times with more abrupt pivots---but we still consider them a helpful testbed, especially given the amount of existing art-historical study.} Computing Eq.~\ref{eq:concept_profile} over an artist's work gives an artist-level profile $\bar{\mathbf{z}}_{a}$. First, we use $\bar{\mathbf{z}}_{a}$ to steer image generation toward the artist's style on the benchmark from \citet{liao2022artbench}. This approach achieves the best style scores against three style-transfer baselines and the same steering pipeline where \textit{LouvreSAE} is replaced with a regular, off-the-shelf CLIP SAE (App.~\ref{app:conventional_style_steering}). Second, we run two unsupervised analyses on WikiArt, scoring each artist's originality against the mean profile of artists active at least $10$ years earlier (to understand in what ways the artist was novel) and reconstructing each artist's profile as a sparse non-negative combination of earlier artists' profiles (to understand who influenced their work). The top originality scores and the strongest influence links agree with well-known art-historical relationships (e.g., Monet's most novel concept is \texttt{Impressionistic brushwork}, and Courbet emerges as an influence on Monet; App.~\ref{app:conventional_style_analysis}).

\subsection{Why Train Our Own SAE?}
\label{subsec:vs_featlab}

A natural alternative would be to use an existing CLIP SAE, such as \textit{FeatureLab}~\citep{daujotas2024interpreting}, which is trained on the same ViT-bigG/14 backbone using LAION-5B. However, existing SAEs on top of CLIP are not well suited for our task because they allocate most of their dictionary capacity to object and scene categories. Comparing the two models directly, \textit{LouvreSAE}'s most active concepts capture stylistic and perceptual properties (e.g., \texttt{Reflectivity}, \texttt{Sharp light reflections}, and \texttt{Soft Glow}), whereas \textit{FeatureLab}'s capture objects and scenes (e.g., \texttt{cat}, \texttt{animals}, and \texttt{hidden in grass}). \textit{LouvreSAE} also outperforms \textit{FeatureLab} on style steering (App.~\ref{app:vs_featlab}).
\section{\textit{LatentAesthetic}: Mapping Default T2I Aesthetics}
\label{sec:latentaesthetic} 

Sec.~\ref{sec:louvresae} gives us a way to describe a generator's default aesthetic as a profile $\bar{\mathbf{z}}_{g}(\mathcal{P})$. \textit{LatentAesthetic} builds on these profiles to answer \emph{(RQ1-5)} from Sec.~\ref{sec:intro}. It specifies a style-neutral, content-stratified prompt distribution for eliciting default aesthetics (Sec.~\ref{subsec:prompt_dist}) and grounds the resulting profiles against reference distributions (Sec.~\ref{subsec:reference_grounding}). Additionally, it includes checks that each profile is stable and specific to its generator (Sec.~\ref{subsec:identifiability}), as well as statistical tests for comparing profiles across generators, releases, and references (Sec.~\ref{subsec:stats}). We provide the full list of assumptions, the variance decompositions, and reproduction details in App.~\ref{app:latentaesthetic}.

\subsection{Style-Neutral, Content-Stratified Prompt Distribution}
\label{subsec:prompt_dist}

To elicit each generator's default aesthetic, we use prompts without a particular style (e.g., ``a bicycle leaning against a fence,'' or ``a crowded train station at midday''). We obtain these by compiling a style lexicon (covering medium, technique, period, artist, generator style, lighting, and camera settings) from prior datasets~\citep{somepalli2024investigating, zheng2024stylebreeder} and model documentation, and by removing any candidate prompt that contains one of its terms. We confirm that the remaining prompts carry little residual style compared to a styled control set by projecting them onto a style axis in the CLIP text embedding space (App.~\ref{app:style_neutrality}). Because the depicted scene can still influence the assumed aesthetic sought by the user (e.g., portraits, interiors, and food are most often depicted in photographs), we also balance the prompts across content. Specifically, we partition the prompt space $\mathcal{T}$ into $J$ disjoint categories $\{\mathcal{T}_{j}\}_{j=1}^{J}$ of common T2I subjects (e.g., objects, people, and scenes) and sample from each with a fixed weight $\pi_{j}$, which makes the prompt distribution $\mathcal{P}$ both \emph{style-neutral} and \emph{content-stratified},
\begin{equation}
    \mathcal{P} \;=\; \sum_{j=1}^{J} \pi_{j} \,\mathcal{P}_{j}, \qquad \mathcal{P}_{j} \text{ supported on } \mathcal{T}_{j}, \qquad \sum_{j} \pi_{j} = 1.
    \label{eq:stratified_prompt}
\end{equation}
To make the generators directly comparable, we pair each prompt $\mathbf{t}$ with $R$ noise seeds $\eta_{r} \sim \mathcal{N}(\bm{0}, \bm{I})$ and use consistent prompt--seed pairs $\{(\mathbf{t}, \{\eta_{r}\}_{r=1}^{R})\}$ across generators.

\subsection{Reference Grounding}
\label{subsec:reference_grounding}

An aesthetic profile $\bar{\mathbf{z}}_{g}(\mathcal{P})$ is hard to interpret on its own; for example, a high activation of the concept \texttt{Soft Glow} only means something relative to how often \texttt{Soft Glow} appears in natural-world image distributions. To account for this, we compare each generator against $L$ reference distributions $\{\mathcal{R}_{\ell}\}_{\ell=1}^{L}$. In our experiments, these are curated stock photography (\texttt{Unsplash}), news and documentary photography (\texttt{photojournalism}), web images (\texttt{datacomp}), and fine art (\texttt{wikiart}; App.~\ref{app:instant_reference}). Each reference is a finite sample of real images $\mathcal{D}_{\ell} \subset \mathcal{X}$ whose content matches that of $\mathcal{P}$ but spans diverse styles, and we compute its profile the same way as for a generator (Eq.~\ref{eq:concept_profile}),
\begin{equation}
    \bar{z}_{\mathcal{R}_{\ell}, k} \;=\; \frac{1}{|\mathcal{D}_{\ell}|} \sum_{\mathbf{x} \in \mathcal{D}_{\ell}} z_{k}(\mathbf{x}), \qquad k \in \mathcal{A}.
    \label{eq:reference_profile}
\end{equation}
Because some concepts are much more active than others, we report both the raw activation $\bar{z}_{g,k}$ and the \emph{reference-relative deviation}, which scales a generator's difference from the reference by how much the concept varies across the reference images,
\begin{equation}
    \tilde{\Delta}_{g,k}^{(\ell)} \;=\; \frac{\bar{z}_{g,k} - \bar{z}_{\mathcal{R}_{\ell},k}}{\hat{s}_{k}^{(\ell)}}, \qquad \hat{s}_{k}^{(\ell)} = \mathrm{MAD}\!\left(z_{k}(\cdot)\,\big|\,\mathcal{D}_{\ell}\right),
    \label{eq:relative_deviation}
\end{equation}
with MAD denoting the median absolute deviation.

\subsection{Profile Estimation and Identifiability}
\label{subsec:identifiability}

Before comparing models, we ensure that each profile $\bar{\mathbf{z}}_{g}(\mathcal{P})$ is stable and specific to its generator. To measure stability, we split a generator's images into two random halves, compute a separate aesthetic profile from each, and compare the two with cosine similarity (\emph{split-half coherence}). By repeating this across sample sizes $n$, we are able to find the point at which the profile stabilizes. To verify specificity, we train a multinomial classifier $h: \mathbb{R}^{|\mathcal{A}|} \to G$ to predict $\mathbf{x}$'s generator based on activations $\mathbf{z}(\mathbf{x})$. For both checks, we pre-register satisfying criteria, and later only compare concepts that satisfy them. That means only comparing concepts whose half coherence saturates and whose across-generator variance exceeds the thresholds (App.~\ref{app:identifiability}).

\subsection{Statistical Tests}
\label{subsec:stats}

\paragraph{Per-concept differences (Sec.~\ref{subsec:findings_q1}-\ref{subsec:findings_q2}).} To identify concepts that set a generator apart \emph{(RQ1-2)}, we compare its per-image activations on each concept $k \in \mathcal{A}$ with those of a reference, another generator, or its own previous release (namely, $(A, B) \in \{(g, \mathcal{R}_{\ell}),\, (g_{1}, g_{2}),\, (g_{t}, g_{t-1})\}$). Due to the BatchTopK nature of \textit{LouvreSAE}, only a few concepts activate meaningfully in any given image, and so we test these differences with a Mann-Whitney $U$-test. We only switch to Welch's $t$-test on $\log(1+z_{k})$ for concepts that active strongly in most images and correct all $|\mathcal{A}|$ p-values with the Benjamini-Hochberg procedure at FDR $\alpha$~\citep{benjamini1995controlling}. We deem a concept \emph{differentiating} only if it remains significant and its reference-relative deviation $|\tilde{\Delta}|$ also exceeds a magnitude threshold.

\paragraph{Cross-model clustering (Sec.~\ref{subsec:findings_q5}).} To see which generators share an aesthetic defaults \emph{(RQ5)}, we stack all of their aesthetic profiles into $\mathbf{Z} \in \mathbb{R}^{|G| \times |\mathcal{A}|}$, compute pairwise cosine distances $1 - \cos(\bar{\mathbf{z}}_{g_{1}}, \bar{\mathbf{z}}_{g_{2}})$, and run hierarchical agglomerative clustering with average linkage at $K=4$ (App.~\ref{app:add_find_sensitivity}). We repeat the clustering on bootstrap resamples~\citep{hennig2007cluster} and only consider a cluster to be stable if its pairwise co-clustering rates $\bar{\mathbf{S}}$ across resamples close to $1$ and $0$, respectively.

\paragraph{Temporal drift and cross-family convergence (Sec.~\ref{subsec:findings_q3}-\ref{subsec:findings_q5}).} To see how a model family changes over time \emph{(RQ3-5)}, we order its releases by date, $g_{0} \prec \cdots \prec g_{T}$ with $\tau_{0} < \cdots < \tau_{T}$, and fit a linear trend to each concept's activation,
\begin{equation}
    \bar{z}_{g_{t},k} \;=\; \beta_{0,k} + \beta_{1,k}\, \tau_{t} + \varepsilon_{t,k}, \qquad k \in \mathcal{A}.
    \label{eq:drift_regression}
\end{equation}
The slope $\beta_{1,k}$ is the rate at which concept $k$ changes across releases (tested with bootstrap confidence intervals and BH correction), and the distance $\|\bar{\mathbf{z}}_{g_{T}} - \bar{\mathbf{z}}_{g_{0}}\|_{2}$ between a family's first and last release shows how far it has drifted overall. To test whether different families are converging toward a shared aesthetic, we also regress the cosine distance between contemporaneous releases of different families on release date, where a negative slope indicates convergence. We also track \emph{cohort dispersion}, the mean pairwise distance $\mathrm{mean}(1-\cos(\cdot,\cdot))$ among generators released in the same year.

\paragraph{Within-release variant invariance (Sec.~\ref{subsec:findings_q2}).} Many model releases come in several variants, which differ in size, distillation, or default sampler (e.g., \texttt{Flux 1.0} comes as \texttt{schnell} and \texttt{dev}). To see whether these variants share the aesthetic of their release \emph{(RQ2)}, we split the generator effect on each concept $k$ into a release term $\alpha_{k,r}$ and a variant term $\delta_{k, v \mid r}$, where release $r$ has $V_{r} \geq 1$ variants. The \emph{variant invariance ratio} then measures how much of the within-family variance on concept $k$ comes from the variant,
\begin{equation}
    \nu_{k} \;=\; \frac{\sigma^{2}_{\delta_{k, v \mid r}}}{\sigma^{2}_{\alpha_{k,r}} + \sigma^{2}_{\delta_{k, v \mid r}}}.
    \label{eq:variant_invariance}
\end{equation}
A ratio close to $0$ means that all variants of a release share the concept, whereas a ratio close to $1$ means that the concept changes from one variant to another. For releases with more than one variant, we also run the per-concept tests described above between every pair of variants.

\section{Findings}
\label{sec:findings}

We apply \textit{LatentAesthetic} to $|G|=26$ T2I generators released between April 2022 and August 2025 across seven model families. We generate ${\sim}17$K images across 588 content-controlled, style-neutral prompts and decompose each through \textit{LouvreSAE}. The 588 prompts comprise a 320-prompt main bank stratified evenly across four content categories (\emph{abstract}, \emph{objects}, \emph{people}, and \emph{scenes}; 80 each) and three supplementary subsets of 80 leaderboard, 148 paraphrase, and 40 temporal prompts. To control for content-level confounds, we also report the reference-grounding and convergence analyses within each of these eight prompt groups separately (App.~\ref{app:add_find_category}). Reference grounding uses ${\sim}23$K images sampled from four reference distributions (\texttt{Unsplash}, \texttt{photojournalism}, \texttt{datacomp}, and \texttt{wikiart}). We summarize key takeaways here and include additional details in App.~\ref{app:instant}.

\subsection{Generators have stable, distinctive aesthetic profiles.}
\label{subsec:findings_q1}

The evaluated aesthetic profiles are both stable and distinguishable across generators. Per-generator split-half coherence is uniformly high under bootstrap resampling ($[0.989, 0.996]$, median $0.995$; Tab.~\ref{tab:per_generator_coherence} in App.~\ref{app:add_find_stability}). Moreover, a per-image classifier trained on these aesthetic profiles separates generators well above chance, achieving a balanced accuracy of $0.360$ (${\approx}9\times$ chance across $|G|=26$ classes), with errors concentrated within model families or between contemporaneous releases.

\begin{figure*}[b]
    \centering
    \renewcommand{\arraystretch}{1.05}
    \setlength{\tabcolsep}{4pt}
    \begin{tabular}{>{\centering\arraybackslash}m{4.4cm} >{\centering\arraybackslash}m{1.55cm} >{\centering\arraybackslash}m{1.55cm} >{\centering\arraybackslash}m{1.55cm} >{\centering\arraybackslash}m{1.55cm} >{\centering\arraybackslash}m{1.55cm}}
        \toprule
        \textbf{Concept} & \multicolumn{5}{c}{\textbf{Representative Examples}} \\
        \midrule
        \parbox[c][0cm][c]{4.4cm}{\centering
        Geometric Painting\\[4pt]
        $z = +3.81$
    } & \includegraphics[width=1.55cm,height=1.55cm]{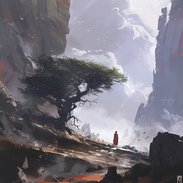} & \includegraphics[width=1.55cm,height=1.55cm]{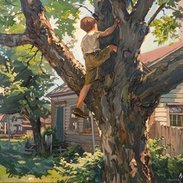} & \includegraphics[width=1.55cm,height=1.55cm]{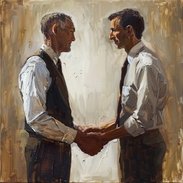} & \includegraphics[width=1.55cm,height=1.55cm]{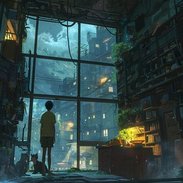} & \includegraphics[width=1.55cm,height=1.55cm]{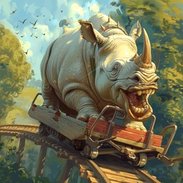} \\[0.25cm]
        \parbox[c][0cm][c]{4.4cm}{\centering
        Vibrant Glow\\[4pt]
        $z = +3.32$
    } & \includegraphics[width=1.55cm,height=1.55cm]{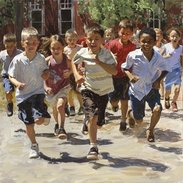} & \includegraphics[width=1.55cm,height=1.55cm]{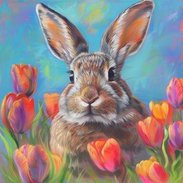} & \includegraphics[width=1.55cm,height=1.55cm]{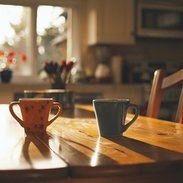} & \includegraphics[width=1.55cm,height=1.55cm]{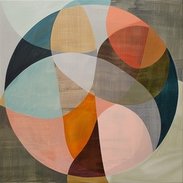} & \includegraphics[width=1.55cm,height=1.55cm]{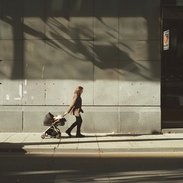} \\[0.25cm]
        \parbox[c][0cm][c]{4.4cm}{\centering
        Shabby Chic\\[4pt]
        $z = +2.86$
    } & \includegraphics[width=1.55cm,height=1.55cm]{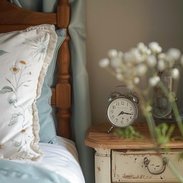} & \includegraphics[width=1.55cm,height=1.55cm]{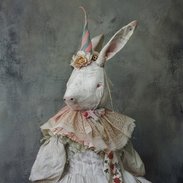} & \includegraphics[width=1.55cm,height=1.55cm]{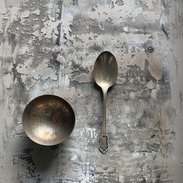} & \includegraphics[width=1.55cm,height=1.55cm]{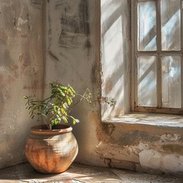} & \includegraphics[width=1.55cm,height=1.55cm]{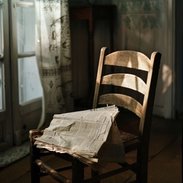} \\[0.25cm]
        \bottomrule
    \end{tabular}
    \caption{\textbf{Default Aesthetic Profile of \texttt{midjourney\_v6}.} Each row shows a distinctive concept, as determined by z-scores against the generator population, alongside example generations from this model that activate the concept. Only a subset of the profile is shown.}
    \label{fig:profile_midjourney_v6}
\end{figure*}

Fig.~\ref{fig:profile_midjourney_v6} illustrates the aesthetic profile of Midjourney v6. Its top concepts are \texttt{Geometric Painting} ($z=3.81$), \texttt{Collage} ($3.55$), \texttt{Composition} ($3.46$), \texttt{Vibrant Glow} ($3.32$), \texttt{Shabby Chic} ($2.86$), and \texttt{Faceted} ($2.84$), which form a painterly, compositional signature that contrasts with the photorealistic, textural profile of v7 (Sec.~\ref{subsec:findings_q3}). Profile figures for the remaining generators are in App.~\ref{app:add_find_profiles}.

\subsection{Parameter-count scaling preserves the aesthetic profile; sampler changes can break it.}
\label{subsec:findings_q2}

In our sample, parameter-count variants of the same model are nearly indistinguishable in concept space, whereas variants modified at inference time differ as much as separate model releases (Tab.~\ref{tab:variant_release_summary} in App.~\ref{app:add_find_variants}). Of our three within-release pairs, the two parameter-count ones, \texttt{Flux 1.0} (\texttt{schnell} and \texttt{dev}) and \texttt{SD 3.5} (\texttt{medium} and \texttt{large}), have within-pair cosine distances of only $0.0058$ and $0.0051$, respectively. By contrast, the sampler-preset pair \texttt{Flux 1.1} (\texttt{pro} and \texttt{ultra}) has a within-pair distance of $0.0612$, which exceeds the median distance between separate releases in our roster, and differs on $24$ concepts after FDR correction (compared to at most $12$ for the parameter-count pairs).

Both \texttt{Flux 1.1} variants come from the same training run, with \texttt{ultra} using a higher-step quality preset at inference time. Yet this is enough to place the two in different clusters of the full roster (Sec.~\ref{subsec:findings_q5}). Inference-time choices such as the sampler preset can thus shift a model's default aesthetic as much as a new release, and distillation that modifies sampling likely has a similar effect.

\subsection{Stable Diffusion and Midjourney drift toward the average; the remaining families drift away, with DALL-E most pronounced.}
\label{subsec:findings_q3}

Two of the six multi-release families, Stable Diffusion and Midjourney, move closer to the roster-wide average profile with each release, while the remaining four (DALL-E, Flux, Ideogram, and Imagen) drift away (Tab.~\ref{tab:family_drift_summary} in App.~\ref{app:add_find_family}). Across families, the total drift between the earliest and latest release ranges from $0.0045$ for Imagen to $0.072$ for DALL-E. The DALL-E shift from v2 to v3 stands out in particular, as it is the largest within-family drift in the roster, the third-largest distance between any two generators, and the largest move away from the roster average (from $0.020$ to $0.034$).

\begin{figure*}[t]
    \centering
    \renewcommand{\arraystretch}{1.05}
    \setlength{\tabcolsep}{4pt}
    \begin{tabular}{>{\centering\arraybackslash}m{2.6cm} >{\centering\arraybackslash}m{1.45cm} >{\centering\arraybackslash}m{1.45cm}| >{\centering\arraybackslash}m{1.45cm} >{\centering\arraybackslash}m{1.45cm}| >{\centering\arraybackslash}m{1.45cm} >{\centering\arraybackslash}m{1.45cm}}
        \toprule
        \textbf{Concept} & \multicolumn{2}{c|}{\textbf{Pair 1}} & \multicolumn{2}{c|}{\textbf{Pair 2}} & \multicolumn{2}{c}{\textbf{Pair 3}} \\
         & \texttt{dall\_e\_2} & \texttt{dall\_e\_3} & \texttt{dall\_e\_2} & \texttt{dall\_e\_3} & \texttt{dall\_e\_2} & \texttt{dall\_e\_3} \\
        \midrule
        \parbox[c][0cm][c]{2.6cm}{\centering
        2D Art\\[4pt]
        $\Delta z = -4.752$
    } & \includegraphics[width=1.45cm,height=1.45cm]{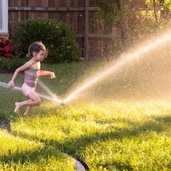} & \includegraphics[width=1.45cm,height=1.45cm]{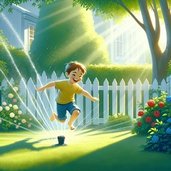} & \includegraphics[width=1.45cm,height=1.45cm]{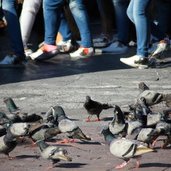} & \includegraphics[width=1.45cm,height=1.45cm]{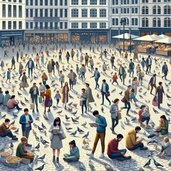} & \includegraphics[width=1.45cm,height=1.45cm]{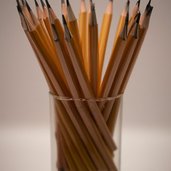} & \includegraphics[width=1.45cm,height=1.45cm]{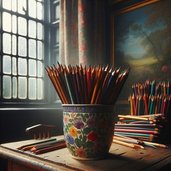} \\[0.2cm]
        \parbox[c][0cm][c]{2.6cm}{\centering
        Reflective Surface Definition\\[4pt]
        $\Delta z = -2.841$
    } & \includegraphics[width=1.45cm,height=1.45cm]{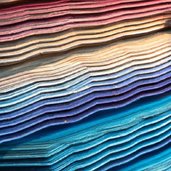} & \includegraphics[width=1.45cm,height=1.45cm]{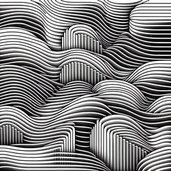} & \includegraphics[width=1.45cm,height=1.45cm]{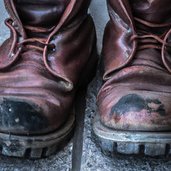} & \includegraphics[width=1.45cm,height=1.45cm]{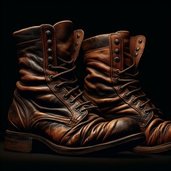} & \includegraphics[width=1.45cm,height=1.45cm]{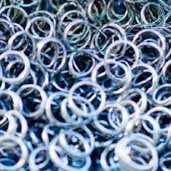} & \includegraphics[width=1.45cm,height=1.45cm]{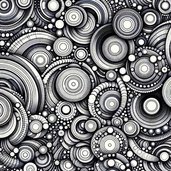} \\[0.2cm]
        \parbox[c][0cm][c]{2.6cm}{\centering
        Dramatic Framing\\[4pt]
        $\Delta z = +2.749$
    } & \includegraphics[width=1.45cm,height=1.45cm]{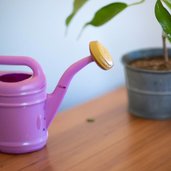} & \includegraphics[width=1.45cm,height=1.45cm]{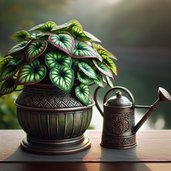} & \includegraphics[width=1.45cm,height=1.45cm]{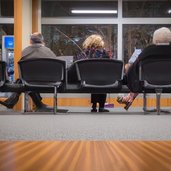} & \includegraphics[width=1.45cm,height=1.45cm]{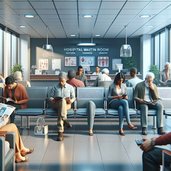} & \includegraphics[width=1.45cm,height=1.45cm]{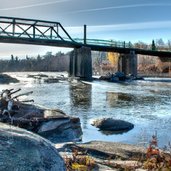} & \includegraphics[width=1.45cm,height=1.45cm]{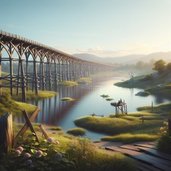} \\[0.2cm]
        \bottomrule
    \end{tabular}
    \caption{\textbf{Concept-Level Transition from \texttt{dall\_e\_2} to \texttt{dall\_e\_3}.} Each row corresponds to one of the labeled SAE concepts whose mean activation shifted most across the version step. Image pairs, ranked by the per-pair activation difference on the concept, share the same prompt. Left to right, the pairs represent the qualitative realization of the version-level change.}
    \label{fig:transition_dall_e_2_to_dall_e_3}
\end{figure*}

Fig.~\ref{fig:transition_dall_e_2_to_dall_e_3} shows which concepts drive this shift. Compared to DALL-E~2, DALL-E~3 moves away from painterly and surface-rendering concepts (e.g., \texttt{2D Art} at $\Delta z = -4.75$ and \texttt{Reflective Surface Definition} at $-2.84$) and toward stylized portraits and naturalistic scenes (e.g., \texttt{Dramatic Framing} at $+2.75$ and \texttt{Biophilic} at $+2.38$). App.~\ref{app:add_find_transitions} shows the remaining within-family transitions.

\subsection{Default aesthetics are uniformly photographic.}
\label{subsec:findings_q4}

We find that every generator's aesthetic profile in our roster is closer to lifestyle and editorial photography than to art-historical imagery, regardless of family, provider, or release year (Tab.~\ref{tab:closest_reference_per_model} in App.~\ref{app:add_find_reference}). Of the $26$ generators, $24$ are closest to \texttt{Unsplash} or \texttt{photojournalism} ($0.90$-$0.93$ cosine similarity), and the remaining two (\texttt{flux1\_pro} and \texttt{hidream\_full}) are closest to \texttt{datacomp} ($0.90$-$0.92$). Meanwhile, \texttt{wikiart} is the farthest reference for every included generator, with similarities between $0.65$ and $0.74$, roughly $0.20$ below \texttt{Unsplash} (see App.~\ref{app:instant_reference} for the visual genres each reference covers). Since \texttt{Unsplash} consists of curated stock photography, we also add two uncurated photographic references ($10$K Flickr snapshots and $5$K COCO consumer photos). All generators in our roster remain closest to a photographic reference and farthest from \texttt{wikiart}, suggesting the gap does not stem from curation alone (App.~\ref{app:instant_reference}). The ranking holds across all eight prompt groups, including the \emph{abstract} category (App.~\ref{app:add_find_category}).

Fig.~\ref{fig:f3_4_family_arrows_unsplash_vs_wikiart} (App.~\ref{app:add_find_reference}) shows per-family trajectories in (\texttt{Unsplash}, \texttt{wikiart}) reference space. Similarity to \texttt{Unsplash} increases monotonically across releases for both Midjourney ($0.897\to0.903\to0.911$ from v6 to v7) and Stable Diffusion ($0.893\to0.920\to0.926$ from v1.5 to v3.5-medium). DALL-E is the sole exception, with v3 moving further from all reference distributions than v2 ($\Delta=-0.027$ to \texttt{Unsplash}, $-0.066$ to \texttt{photojournalism}, and $-0.104$ to \texttt{datacomp}).

\subsection{Across families, model lineages are converging on a shared aesthetic.}
\label{subsec:findings_q5}

Cross-family pairwise distances decrease over time, with the roster grouping into a single consensus cluster that spans every major family (Tab.~\ref{tab:cluster_summary} in App.~\ref{app:add_find_convergence}). Across the $\binom{5}{2}=10$ pairs of multi-release families (DALL-E, Midjourney, Stable Diffusion, Imagen, and Ideogram), the mean distance between families drops by $25\%$ from their earliest to their latest releases ($0.047 \to 0.035$), and $8$ of the $10$ pairs move closer together. Hierarchical clustering at $K = 4$ also recovers a $23$-member cluster with at least one release from every major family, leaving out only \texttt{flux1\_pro} and \texttt{hidream\_full}, which cluster together, and \texttt{sd15}, which forms its own cluster. (We leave Flux out of the cross-family pairs because its 1.0 and 1.1 releases came out within months of each other in 2024, but include all four Flux variants in the clustering.) Year-on-year cohort dispersion likewise drops from $0.044$ in 2022 to $0.029$ in 2024, before rising slightly to $0.039$ in 2025.

We next evaluate sensitivity across clustering choices and roster subsets (App.~\ref{app:add_find_sensitivity}). At $K = 4$, Euclidean and correlation distance recover exactly the same partition as cosine distance under the same linkage (adjusted Rand index $1.0$). Complete linkage and Ward split the consensus cluster into a $17$-member core and a $7$-member subgroup, both of which still span multiple families. Similarly, under our default configuration, setting $K \geq 5$ separates the three Midjourney releases from the consensus cluster. The cross-family contraction is even more robust, holding under four of five distance metrics ($7.4\%$-$23.8\%$), when any single family is dropped ($+11.2\%$ to $+33.5\%$), and when any single model is dropped in $13$ of $14$ cases. The one exception is \texttt{sd15}, the only open-weight release from 2022 in our roster. Removing it shortens the time window from ${\sim}2.5$ to ${\sim}1.5$ years and flattens the earliest-to-latest contraction to $-0.3\%$, although the cohort-dispersion trend stays the same. The size of the pairwise contraction thus depends on having \texttt{sd15} in the earliest cohort.

Fig.~\ref{fig:f4_1_dispersion_by_release_year} (App.~\ref{app:add_find_convergence}) illustrates this cohort-level contraction. The largest single pair contraction occurs between Stable Diffusion and Imagen, dropping from $0.062$ (\texttt{sd15} vs.\ \texttt{imagen\_3}) to $0.023$ (\texttt{sd35\_large} vs.\ \texttt{imagen\_4}), which is smaller than several within-family release steps. Finally, the consensus aesthetic shifts over time, as the most active concepts in the roster (\texttt{Biophilic}, \texttt{Charm}, and \texttt{Granular detail}) are also the fastest-growing ones ($+0.96$/yr, $+0.62$/yr, and $+0.33$/yr).
\section{Limitations}
\label{sec:limitations}

\paragraph{Coverage is bounded by the frozen encoder.}
Since we learn $\mathcal{A}$ inside CLIP, our method only captures properties that CLIP encodes. Re-running it on SigLIP-2~\citep{tschannen2025siglip2} and DINOv2~\citep{oquab2024dinov2} reproduces our main results, with the exception of the within-release variant ordering (Sec.~\ref{subsec:findings_q2}), which only holds in CLIP (App.~\ref{app:encoder_mixture}). At the same time, cross-modal binding failures of CLIP~\citep{lewis2024does, koishigarina2025clip} do not affect our method, since it only decomposes image embeddings.

\paragraph{Content and style co-occur in abstract prompts.}
Our style-neutrality probe clearly separates the filtered prompts from a styled control for \emph{objects}, \emph{people}, and \emph{scenes} (AUROC $0.991$), but much less so for \emph{abstract} prompts (AUROC $0.601$), since abstract geometric descriptions are partly stylistic by nature (App.~\ref{app:style_neutrality}). Within the \emph{abstract} category, the main findings are therefore weaker in magnitude, although they still reproduce the overall trends (App.~\ref{app:add_find_category}).

\paragraph{Concept labels, reference panels, and single-seed sampling.}
Over half of the directions in $\mathcal{C}$ share their text label with another direction, yet merging identically-labeled concepts leaves all results unchanged (App.~\ref{app:concept_validity}). Additionally, our prompts are in English and our references (e.g., \texttt{wikiart} and \texttt{Unsplash}) are Western, although both can be swapped out of the box (App.~\ref{app:claims}). Finally, API generators use $R = 1$ seed per prompt; however, a $4$-seed study on open-weight models shows that population profiles agree at cosine $\geq 0.9989$ across seeds (App.~\ref{app:seed_variance}).
\section{Discussion}
\label{sec:discussion}

\paragraph{Style control and training-time monitoring.} Measuring a generator's default profile $\bar{\mathbf{z}}_{g}(\mathcal{P})$ also allows us to shape it. Given a target profile $\bar{\mathbf{z}}^{\star}$, $\|\bar{\mathbf{z}}_{g} - \bar{\mathbf{z}}^{\star}\|$ can be plugged into the training loop as a periodic validation monitor, a data-curation criterion, or an auxiliary objective, all three of which we evaluate on SD~1.5 against a \texttt{wikiart} target. As a monitor (App.~\ref{app:control}~(i)), the profile shows the model's default moving toward the target at every checkpoint without hurting prompt adherence, and across three simulated training failures, it catches degradation that CLIPScore and the diffusion loss miss. As a data-curation criterion (App.~\ref{app:control}~(ii)), it selects the $6$K most target-like images from an unlabeled mixed pool, outperforming random sampling from the same pool. Finally, as a loss term (App.~\ref{app:control}~(iii)), where $\|\bar{\mathbf{z}}_{g} - \bar{\mathbf{z}}^{\star}\|$ is added directly to the diffusion loss, it shifts the model on existing training data, with a trade-off between target similarity and prompt adherence that can be controlled through the weight of this term. Since the target is a vector of interpretable concepts, the profile also reports \emph{which} aesthetic properties change in each case, unlike scalar metrics such as FID or CLIPScore.

\paragraph{Extensions to other modalities.} Our method transfers to any modality whose outputs map to a single embedding vector, requiring only modality-specific components to be swapped out. For video and audio, one possible instantiation of this would be replacing ViT-bigG/14 with a video-CLIP backbone~\citep{wang2023internvid} or a CLAP-style audio backbone~\citep{wu2023large}, retraining the SAE on a stylized in-domain mixture, and grounding the profiles against real footage or audio recordings in place of real-world images. Extending our method to text generation is less direct, because the generated text is a token sequence, and defining a style-neutral prompt would require a different formulation. We leave this direction for future work.

\paragraph{On the monoculture framing.} The contraction reported in Sec.~\ref{subsec:findings_q5} aligns with predictions from the algorithmic-monoculture literature~\citep{kleinberg2021algorithmic, bommasani2022picking, doshi2024generative, anderson2024evaluating} for image generation. That said, our measurements are descriptive and do not afford causal statements (App.~\ref{app:claims}). We expect that, in either context, the observed phenomena are due to the increasingly overlapping web-sourced pretraining data, similar preference-tuning and reward objectives, shared commercial defaults, and safety filtering. To better understand the implications of the phenomena described in this paper in relation to the monoculture literature, one would have to execute controlled interventions that black-box commercial systems do not allow. They could be tested on open-weight models, however, by evaluating a grid of data mixtures, preference-tuning setups, distillation methods, and more; the single-factor experiment in App.~\ref{app:control} is a first step in this direction.

Overall, our primary contribution is an evaluation tool and methodology, with the empirical trends in Sec.~\ref{sec:findings} illustrating the comparisons that our method supports. Its main value is longitudinal, as the prompt distribution, reference datasets, and generator roster can be reapplied to future releases.

\begin{ack}
This project was supported in part by a 2025-2026 Magic Grant from the Brown Institute for Media Innovation. The authors thank Yael Vinker for helpful discussions.

The authors report no competing interests.
\end{ack}

\newpage
\bibliographystyle{abbrvnat}
\bibliography{neurips_2026}

\appendix

\newpage
\startcontents[appendix]
\renewcommand\contentsname{Appendix Contents}
\printcontents[appendix]{}{0}{\section*{Appendix Contents}}

\newpage
\section{\textit{LouvreSAE}}
\label{app:louvresae}

This appendix covers the details of \textit{LouvreSAE} that we deferred from Sec.~\ref{sec:louvresae}. We first report the loss, optimizer, per-source mixture counts, and hyperparameter sweep behind the selected configuration (App.~\ref{app:louvresae_training}), followed by the VLM prompt and category schema of the autointerpretability pipeline (App.~\ref{app:autointerp}). We then report the concept-validity checks and the prototype-visualization ablation (App.~\ref{app:concept_validity}). Next, we cover out-of-distribution generalization (App.~\ref{app:generalization}), the steering pipeline behind the prototype visualization and the steering grids (App.~\ref{app:steering}), and two artist-style sanity checks (App.~\ref{app:conventional_style_steering}, \ref{app:conventional_style_analysis}). Finally, we give the full comparison to the \textit{FeatureLab} CLIP SAE~\citep{daujotas2024interpreting} (App.~\ref{app:vs_featlab}), the encoder- and mixture-swap ablations (App.~\ref{app:encoder_mixture}), and additional concept and steering examples (App.~\ref{app:additional_concepts}, \ref{app:additional_steering}).

\subsection{Architecture, Objective, and Training Configuration}
\label{app:louvresae_training}

\paragraph{Objective.} Given the CLIP embedding $\phi(\mathbf{x}) \in \mathbb{R}^{D}$ and the encoder pre-activations $\mathbf{z}_{\mathrm{pre}} \in \mathbb{R}^{M}$, BatchTopK~\citep{bussmann2024batchtopk} keeps the $K_{\mathrm{batch}} = k \cdot B$ largest entries across the entire batch (with target per-sample sparsity $k$ and batch size $B$) and sets the rest to zero. We train against a reconstruction loss with an auxiliary term that reanimates features left inactive within a sliding window, defined as
\begin{equation}
    \mathcal{L}\!\left(\mathbf{x}, \hat{\mathbf{x}}, \mathbf{z}_{\mathrm{pre}}\right) \;=\; \left\|\phi(\mathbf{x}) - \hat{\phi}(\mathbf{x})\right\|_{2}^{2} \;-\; \lambda \cdot \mathrm{mean}\!\left(\mathbf{z}_{\mathrm{pre}} \cdot \mathbb{I}_{\mathrm{dead}}\right),
    \label{eq:sae_loss}
\end{equation}
where $\mathbb{I}_{\mathrm{dead}} \in \{0,1\}^{M}$ flags inactive features and $\lambda$ is the reanimation coefficient. We optimize with Adam~\citep{kingma2014adam} and linear warmup.

\paragraph{Mixture composition.} The mixture summarized in Sec.~\ref{subsec:training_overview} draws $81$K images from WikiArt~\citep{karayev2013recognizing}, $1.57$M from LAION Art~\citep{schuhmann2022laion}, $1.13$M from StyleBreeder~\citep{zheng2024stylebreeder}, $1.50$M from LAION-5B~\citep{schuhmann2022laion}, and $881$K from ImageNet~\citep{deng2009imagenet}, for a total of ${\sim}5.15$M images.

\paragraph{Hyperparameter sweep and selected configuration.} We sweep $M \in \{10{,}240,\, 20{,}480,\, 40{,}960,\, 81{,}920\}$, $k \in \{16, 32\}$, and the learning rate $\eta \in \{10^{-4},\, 5 \!\times\! 10^{-5},\, 10^{-5}\}$. We select $M = 20{,}480$, $k = 32$, and $\eta = 5 \!\times\! 10^{-5}$ as the Pareto optimum across reconstruction $R^{2}$, decoder stable rank, and concept coherence under manual inspection. This checkpoint, which we refer to as \textit{LouvreSAE} throughout the paper, achieves $R^{2} = 0.734$, a mean sparsity of $\|\mathbf{z}\|_{0} = 32.48$, and a $19.9\%$ dead-feature fraction on a held-out validation split.

\subsection{Autointerpretability Pipeline}
\label{app:autointerp}

The pipeline of Sec.~\ref{subsec:dictionary} produces the concept labels $\mathcal{C}$ and the aesthetic vocabulary $\mathcal{A}$ in two stages. First, a VLM labels each of the $M = 20{,}480$ dictionary directions in free form; second, a taxonomy pass decides which of the resulting categories count as aesthetic.

\paragraph{Labeling prompt.} We pass the composite of the top-$12$ activating images and the prototype visualization (constructed with the steering pipeline of App.~\ref{app:steering}) to Gemini 2.5 Flash~\citep{comanici2025gemini} with the prompt below.
\begin{quote}\small\itshape
The grid of images represents a visual concept or feature. Your task is to concisely label this feature. The top row contains a prototype of this concept: a blank white sphere followed by increasingly powerful expressions of the feature. The images underneath are those that contain the described feature. Use this information to provide a label for the feature. Do not give a complete sentence, just your label for the feature.
\end{quote}

\paragraph{Taxonomy and aesthetic adjudication.} We organize the free-form labels into the coarse taxonomy of Sec.~\ref{subsec:dictionary} with a hybrid procedure, where an LLM proposes a category for each label, a human auditor adjudicates, and labels outside the adjudicator's confidence band are flagged for manual review. The nine aesthetic categories are \emph{Style \& Cultural / Artistic Aesthetics}, \emph{Reflectivity \& Specular Light Behavior}, \emph{General Lighting \& Shading}, \emph{Texture \& Material Properties}, \emph{Color \& Chromatic Qualities}, \emph{Form, Volume, Geometry}, \emph{Pattern \& Structural Repetition}, \emph{Composition \& Spatial Layout}, and \emph{Abstract / Meta-Aesthetic Concepts}. The non-aesthetic categories, which are excluded from $\mathcal{A}$ by construction, are \emph{Semantic Content (Objects, People, Animals, Scenes)}, \emph{Text / Letters / Numbers / Branding}, \emph{Image Quality \& Processing Artifacts}, and an \emph{NSFW} bucket. Note that the dictionary populates both \emph{Style \& Cultural / Artistic Aesthetics} and \emph{Semantic Content}. Some entanglement between style and content is expected from the training data (e.g., impressionist brushwork co-occurs predominantly with landscapes), and separating the two is the purpose of the aesthetic filter.

\subsection{Concept Validity Checks}
\label{app:concept_validity}

The autointerpretability pass of App.~\ref{app:autointerp} turns dictionary directions into the vocabulary $\mathcal{A}$, so every per-concept statement in the paper depends on it. We run three checks on it, testing whether an independent rater reconstructs the same vocabulary, whether activation magnitude tracks the labeled property, and whether the vocabulary contains redundant directions that should be merged. All three run on a sample of $120$ aesthetic concepts drawn with a fixed seed and stratified proportionally across the nine aesthetic categories.

\begin{table}[t]
    \centering
    \small
    \caption{\textbf{Concept-label validity and the role of the prototype visualization.} A second rater from a different model family (Qwen2.5-VL-32B~\citep{bai2025qwen25vl}) re-labels the same $120$ aesthetic-vocabulary concepts, stratified across the nine aesthetic categories, under the paper's protocol with and without the white-sphere prototype of App.~\ref{app:steering}. \emph{Taxonomy} is agreement with the original label on the $13$-way category (chance $4.4\%$); \emph{aesthetic gate} is agreement on the single decision that admits a concept to $\mathcal{A}$; \emph{object-level} is the share of concepts the rater assigns to a non-aesthetic category. Free-text label similarity is measured in CLIP text-embedding space against a shuffled null, and is compressed by construction here (see text).}
    \label{tab:concept_validity}
    \begin{tabular}{llccccc}
    \toprule
    \textbf{rater} & \textbf{input} & \textbf{taxonomy} & \makecell{\textbf{aesthetic}\\\textbf{gate}} & \makecell{\textbf{object-}\\\textbf{level}} & \makecell{\textbf{label}\\\textbf{sim.}} & \textbf{AUROC} \\
    \midrule
    Qwen2.5-VL-7B  & exemplars only        & $15.0\%$ & --- & --- & 0.666 & 0.593 \\
    Qwen2.5-VL-32B & exemplars only        & $12.5\%$ & $35.8\%$ & $64\%$ & 0.706 & 0.623 \\
    Qwen2.5-VL-32B & $+$ sphere prototype  & $\mathbf{28.3\%}$ & $\mathbf{86.7\%}$ & $\mathbf{13\%}$ & 0.726 & 0.614 \\
    \bottomrule
    \end{tabular}
\end{table}

\paragraph{Inter-rater agreement.} We relabel the sample under the full protocol with a second rater from a different model family (Qwen2.5-VL-32B~\citep{bai2025qwen25vl} instead of Gemini 2.5 Flash; Tab.~\ref{tab:concept_validity}). The two raters agree at both levels that matter for the pipeline. The second rater picks the same one of $13$ taxonomy categories for $28.3\%$ of concepts ($6.4\times$ the $4.4\%$ expected by chance), and it makes the same aesthetic-versus-semantic decision (the one that admits a concept to $\mathcal{A}$) for $86.7\%$. As such, the two raters construct nearly the same vocabulary. Free-text label similarity, measured against a shuffled null in CLIP text-embedding space, is weaker (AUROC $0.614$). This is because the stratified sample is dominated by \emph{Reflectivity \& Specular Light Behavior} ($34$ of $120$), and CLIP text embeddings do not separate near-synonyms such as \texttt{Specularity}, \texttt{Specular highlight}, and \texttt{Polished surface reflections}, so the matched and the null similarities rise together. At this granularity, the categorical statistics are more informative.

\paragraph{Necessity of the prototype visualization.} To isolate what the visualization contributes, we hold the rater and the exemplar grids fixed and only add or remove the white-sphere prototype of App.~\ref{app:steering}. Without the sphere, even a strong rater reads the exemplar grid at the level of \emph{objects}. For example, a \texttt{Reflectivity} concept whose top activators are mostly car photographs is labeled \emph{``Chevrolet Vehicles and Flowers''} without the sphere and \emph{``Reflections and Shadows''} with it. Quantitatively, the sphere raises taxonomy agreement from $12.5\%$ to $28.3\%$, raises agreement on the vocabulary-admission decision from $35.8\%$ to $86.7\%$, and reduces object-level category choices from $64\%$ to $13\%$ (Tab.~\ref{tab:concept_validity}). This is the exemplar-correlate failure that motivates synthesized stimuli in the interpretability literature~\citep{olah2017feature, borowski2021exemplary, zimmermann2021how}, where exemplar-based automated labeling remains the dominant protocol despite its known limitations~\citep{bills2023language, bricken2023towards, paulo2024automatically}. In the style domain, this failure is systematic, since the top activators of a style concept are thematically correlated by construction.

\paragraph{Concept monotonicity.} For the same $120$ concepts, we test whether images with higher activation look more like the concept. The three groups of top-activating, mid-activating, and non-activating images are ordered as expected by their similarity to the concept's visual centroid for $87.5\%$ of concepts. Additionally, the top-$12$ exemplars are more visually self-similar than a source-matched random baseline for $82.5\%$ of concepts (mean uplift $+0.086$), and the similarity between the label text and the images decreases monotonically across the three groups ($0.145 / 0.133 / 0.131$). At the single-image level, the correlation between activation and label is only moderate (positive for $59\%$ of concepts). This is expected for sparse features, and it is why we define the profile of Eq.~\ref{eq:concept_profile} as a population mean.

\paragraph{Redundancy and merging.} At the level of decoder directions, the vocabulary is already deduplicated. Across all pairs of aesthetic dictionary atoms, the maximum cosine similarity is $0.411$ ($0.422$ across the full $20{,}480$-atom dictionary), the $99$th percentile is $0.077$, and \emph{no} pair exceeds $0.5$, so merging at any conventional threshold leaves every reported number unchanged. The redundancy is only in the labels. Over half ($53\%$) of the aesthetic concepts share their exact label with at least one other concept (e.g., $26$ concepts are labeled \texttt{shading} and $16$ \texttt{specular highlights}), even though their directions are near-orthogonal. In other words, the SAE learns distinct directions that the annotator gives the same label. As a stress test, we merged \emph{every} group of identically labeled concepts, which reduces the number of distinct measured quantities by $43\%$, and re-ran the analyses. The closest reference is unchanged for $25$ of $26$ generators (the single flip, \texttt{sd35\_medium}, was already a tie at $0.0013$ cosine), the $26 \times 26$ pairwise distance matrix correlates with the original at $r = 0.998$, and the release-year dispersion ordering is unchanged. This means that no finding in Sec.~\ref{sec:findings} depends on label granularity.

\subsection{Out-of-Distribution Generalization}
\label{app:generalization}

We verify that $\mathbf{z}(\cdot)$ does not collapse or produce degenerate activation profiles on photographic images, which the art-leaning training mixture underrepresents. Specifically, we test web-scraped photography and the photorealistic outputs of contemporary T2I generators. On these out-of-distribution pools, mean activity, reconstruction $R^{2}$, and the dead-feature fraction all stay within the ranges observed on the held-out training distribution. This confirms that the SAE is well-defined across all the distributions we analyze in Sec.~\ref{sec:findings}.

\subsection{Steering}
\label{app:steering}

Several parts of the methodology require moving along an SAE concept direction and seeing what that movement does in pixels. These include the prototype visualization passed to the autointerpretability VLM (Sec.~\ref{subsec:dictionary}), the qualitative grids of Fig.~\ref{fig:louvre_steering_examples} and App.~\ref{app:additional_steering}, and the sanity check of App.~\ref{app:conventional_style_steering}.
We refer to this readout as \emph{steering}, which is an additive intervention in CLIP space that an off-the-shelf image decoder inverts back to pixels.
Steering serves only as a visualization tool here; we do not claim it as a contribution or as a style-transfer method, and no claim in Sec.~\ref{sec:findings} depends on it.

\paragraph{Inverter.} The SAE operates entirely in ViT-bigG/14 CLIP space and cannot produce images on its own. To map CLIP-space movements back to pixels, we use the prior$\to$decoder pipeline of Kandinsky 2.2~\citep{razzhigaev2023kandinsky}, whose CLIP-aligned prior $P : \mathcal{X} \to \mathbb{R}^{D}$ and decoder $D : \mathbb{R}^{D} \to \mathcal{X}$ both work in the same embedding space as the SAE. Any CLIP-space vector (including the SAE's decoder atoms $\mathbf{w}_{k}$ and profile-weighted sums of them) can therefore be passed through $D$ without fine-tuning or adapters. We treat Kandinsky as a black-box inverter; any I2I model with a CLIP-aligned prior would serve the same purpose.

\paragraph{Additive intervention.} For a content image $\mathbf{x}_{C}$ with prior embedding $\mathbf{e}_{C} = P(\mathbf{x}_{C})$ and a sparse activation vector $\bm{\zeta} \in \mathbb{R}^{M}_{\ge 0}$, we form the CLIP-space residual $\bm{\Delta}(\bm{\zeta}) = \mathbf{W}\bm{\zeta}$ with the SAE decoder $\mathbf{W} \in \mathbb{R}^{D \times M}$ and pass
\begin{equation}
    \mathbf{e}_{\mathrm{steered}} \;=\; \mathbf{e}_{C} \;+\; \alpha\,\bm{\Delta}(\bm{\zeta})
    \label{eq:steering_residual}
\end{equation}
through $D$ under a standard DDIM schedule~\citep{song2020denoising}. We prefer additive intervention over coordinate clamping, since clamping disrupts the semantic structure of $\mathbf{e}_{C}$, whereas additive shifts move stylistic axes and leave the content geometry intact. Every use of steering in the paper is one of two special cases. \emph{Single-concept inspection} sets $\bm{\zeta} = m_{k}\,\mathbf{e}_{k}$, a one-hot vector at concept $k$ scaled by its empirical maximum $m_{k}$, and sweeps $\alpha \in [0.5, 3.5]$ for the $\alpha_{1}\!\to\!\alpha_{4}$ progressions of Fig.~\ref{fig:louvre_steering_examples}. \emph{Profile inspection} sets $\bm{\zeta} = \bar{\mathbf{z}}_{g}$ (or any other profile) at $\alpha = 2$, which we use in App.~\ref{app:conventional_style_steering}.

\paragraph{Concept prototypes.} The white-sphere visualizations shown next to concepts in Figs.~\ref{fig:louvre_concept_examples} and \ref{fig:louvre_steering_examples} are single-concept inversions of a fixed, content-free input (a rendered white sphere on a white background). Since the sphere has constant geometry and neutral albedo, the result separates what $\mathbf{w}_{k}$ contributes in CLIP space (lighting, surface, palette, and material) from the object identity that might co-vary with it on natural exemplars. For example, \texttt{Watercolor} renders as a sphere with watercolor texture and \texttt{Specular Highlight} as a sphere with a pronounced highlight. Together with each concept's top-$12$ training exemplars, the prototype forms the input to the VLM that produces the labels behind the aesthetic vocabulary $\mathcal{A}$ (App.~\ref{app:autointerp}).

\subsection{Conventional Style Steerings}
\label{app:conventional_style_steering}

We define the aesthetic vocabulary $\mathcal{A}$ in Sec.~\ref{subsec:dictionary} to capture stylistic and perceptual structure separately from object content. Before relying on it for the measurements of Sec.~\ref{sec:findings}, we run a basic check that it does. A direct test is to reuse the steering pipeline of App.~\ref{app:steering} on a task with a known ground truth. We compute the aesthetic profile of a human artist with the same construction as for a generator (Eq.~\ref{eq:concept_profile}, with the artist's reference set in place of the prompt distribution), use it as the profile in the steering of Eq.~\ref{eq:steering_residual}, and test whether the result reproduces the artist's style as well as dedicated style-transfer baselines do. This check is diagnostic, and no claim in the paper depends on it; we report it because a positive result rules out that $\mathcal{A}$ is stylistically vacuous.

We follow the artist-style setup of \citet{liao2022artbench}, drawing a subset of artists from ArtBench-10 with $40$ reference images per artist as the profile pool and $10$ held out for evaluation. For each artist $a$, we compute the aesthetic profile $\bar{\mathbf{z}}_{a}$ as the mean activation over the reference pool, restricted to concepts active on a fraction $P \ge 0.6$ of the references and scaled by a profile-strength factor $S = 5$. We then steer with $\bar{\mathbf{z}}_{a}$ at $\alpha = 2$. We compare against three reference-based methods that share our prompt-free, one-shot style-transfer setting (B-LoRA~\citep{frenkel2024implicit}, InstantStyle~\citep{wang2024instantstyle}, and StyleShot~\citep{gao2025styleshot}), as well as against a \textit{FeatureLab} control~\citep{daujotas2024interpreting} that swaps the SAE basis and keeps the Kandinsky inverter fixed, which isolates the basis as the source of any gain. We report the five standard metrics for this task, which are the VGG style and content losses~\citep{johnson2016perceptual, gatys2016image}, LPIPS~\citep{zhang2018unreasonable}, and CLIP style and content~\citep{radford2021learning}.

\begin{table*}[h]
\centering
\renewcommand{\arraystretch}{1.2}
\setlength{\tabcolsep}{3pt}
\resizebox{\textwidth}{!}{%
\begin{tabular}{
    l l l | *{6}{>{\centering\arraybackslash}m{1.911cm}}
}
\toprule
\textbf{Method} & \textbf{I2I Backbone} & \textbf{SAE Backbone} & \textbf{VGG Loss: Style} $\downarrow$ & \textbf{VGG Loss: Content} $\downarrow$ & \textbf{LPIPS} $\downarrow$ & \textbf{CLIP Score: Style} $\uparrow$ & \textbf{CLIP Score: Content} $\uparrow$ \\
\midrule
B-LoRA        & SD XL          & ---                 & 1.63\ensuremath{\times}10\ensuremath{^{-4}} & 42.53 & 0.75 & 0.21 & 0.18 \\
InstantStyle  & SD X          & ---                 & 2.48\ensuremath{\times}10\ensuremath{^{-5}}  & \textbf{22.94} & \textbf{0.64} & 0.25 & 0.24 \\
StyleShot     & SD 1.5         & ---                 & 3.74\ensuremath{\times}10\ensuremath{^{-5}}  & 29.17 & 0.71 & 0.25 & 0.20 \\
\midrule
 Steering     & Kan. 2.2      & \textit{FeatureLab} SAE     & 2.18\ensuremath{\times}10\ensuremath{^{-5}} & 37.32 & 0.77 & 0.21 & \textbf{0.30} \\
Steering     & Kan. 2.2      & \textit{LouvreSAE} (Ours)                & \textbf{1.73\ensuremath{\times}10\ensuremath{^{-5}}} & 35.04 & 0.73 & \textbf{0.27} & 0.26 \\
\bottomrule
\end{tabular}
}
\caption{\textbf{Quantitative Results of Artist-Style Steering.} We score steering with \textit{LouvreSAE} as the basis under the Kandinsky 2.2 inverter against three reference-based style-transfer baselines and a \textit{FeatureLab}-basis control on the ArtBench-10 style and content metrics, as a check that the SAE basis carries stylistic signal (App.~\ref{app:conventional_style_steering}).}
\label{tab:baselines}
\end{table*}

\begin{figure*}[h]
    \centering
    \resizebox{\textwidth}{!}{%
    \begin{tabular}{
        >{\centering\arraybackslash}m{2.4cm}|
        >{\centering\arraybackslash}m{2.0cm}
        >{\centering\arraybackslash}m{2.0cm}|
        >{\centering\arraybackslash}m{2.0cm}
        >{\centering\arraybackslash}m{2.0cm}
        >{\centering\arraybackslash}m{2.0cm}|
        >{\centering\arraybackslash}m{2.0cm}
    }
    \toprule
    \shortstack{\textbf{Style}} &
    \shortstack{\textbf{Reference}\\\textbf{Sample}} &
    \shortstack{\textbf{Content}\\\textbf{Image}} &
    \shortstack{\textbf{B-LoRA}} &
    \shortstack{\textbf{InstantStyle}} &
    \shortstack{\textbf{StyleShot}} &
    \shortstack{\textbf{\textit{LouvreSAE}}} \\
    \midrule
    
    \shortstack{ Arthur \\ Rackham} &
    \includegraphics[width=2cm,height=2cm]{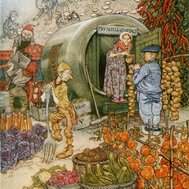} &
    \includegraphics[width=2cm,height=2cm]{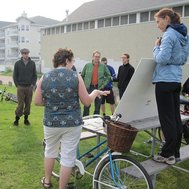} &
    \includegraphics[width=2cm,height=2cm]{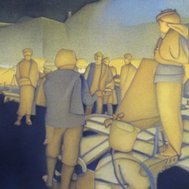} &
    \includegraphics[width=2cm,height=2cm]{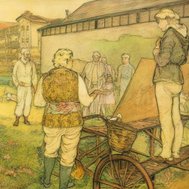} &
    \includegraphics[width=2cm,height=2cm]{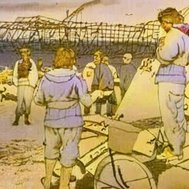} &
    \includegraphics[width=2cm,height=2cm]{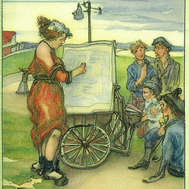} \\[0.4cm]
    
    \multirow{1}{*}{\centering Franz Marc} &
    \includegraphics[width=2cm,height=2cm]{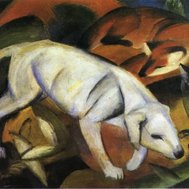} &
    \includegraphics[width=2cm,height=2cm]{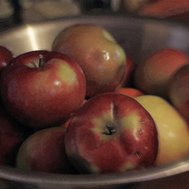} &
    \includegraphics[width=2cm,height=2cm]{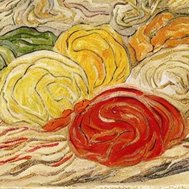} &
    \includegraphics[width=2cm,height=2cm]{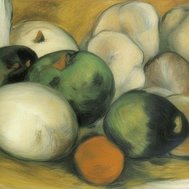} &
    \includegraphics[width=2cm,height=2cm]{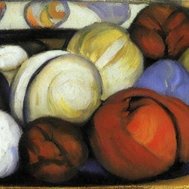} &
    \includegraphics[width=2cm,height=2cm]{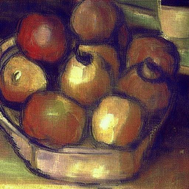} \\[0.4cm]

    \multirow{1}{*}{\centering Hiroshige} &
    \includegraphics[width=2cm,height=2cm]{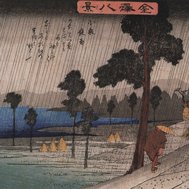} &
    \includegraphics[width=2cm,height=2cm]{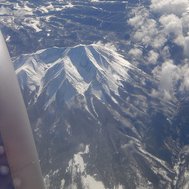} &
    \includegraphics[width=2cm,height=2cm]{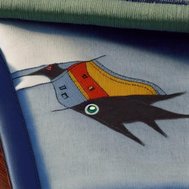} &
    \includegraphics[width=2cm,height=2cm]{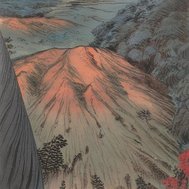} &
    \includegraphics[width=2cm,height=2cm]{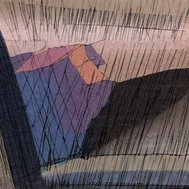} &
    \includegraphics[width=2cm,height=2cm]{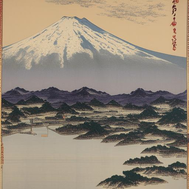} \\[0.4cm]

    \shortstack{ Theodor \\ Severin \\ Kittelsen } &
    \includegraphics[width=2cm,height=2cm]{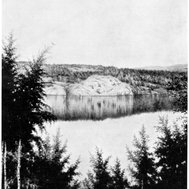} &
    \includegraphics[width=2cm,height=2cm]{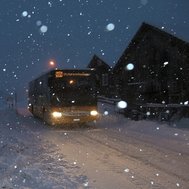} &
    \includegraphics[width=2cm,height=2cm]{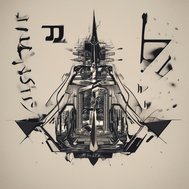} &
    \includegraphics[width=2cm,height=2cm]{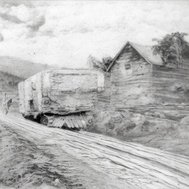} &
    \includegraphics[width=2cm,height=2cm]{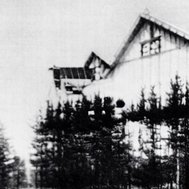} &
    \includegraphics[width=2cm,height=2cm]{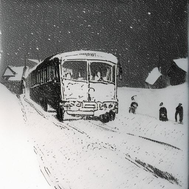} \\
    \bottomrule
    \end{tabular}
    }

    \caption{\textbf{Qualitative Comparison of Artist-Style Steering.} We compare steering with \textit{LouvreSAE} under Kandinsky 2.2 (rightmost column) to three reference-based style-transfer baselines on identical inputs, as a sanity check that the SAE basis carries usable stylistic signal (App.~\ref{app:conventional_style_steering}).}
    \label{fig:qual_baseline_comp}
\end{figure*}

Quantitatively (Tab.~\ref{tab:baselines}), Kandinsky+\textit{LouvreSAE} attains the best style scores among all methods (VGG Style $1.73 \!\times\! 10^{-5}$, CLIP Style $0.27$), stays within the range of the baselines on the content metrics, and outperforms the \textit{FeatureLab} control on every style metric. We report the qualitative basis-swap comparison together with the rest of the \textit{FeatureLab} analysis in App.~\ref{app:vs_featlab}. Qualitatively, steering also holds up against the dedicated baselines on the same task (Fig.~\ref{fig:qual_baseline_comp}). This check only needs to show that SAE steering can reproduce artist styles at all and that the \textit{FeatureLab} control cannot match it, which is enough to rule out a stylistically vacuous $\mathcal{A}$ before we use it in Sec.~\ref{sec:findings}.

\subsection{Conventional Style Analysis}
\label{app:conventional_style_analysis}

The aesthetic profile $\bar{\mathbf{z}}$ of Eq.~\ref{eq:concept_profile} is not specific to generators, since the same construction over a human artist's reference set yields an artist-level profile $\bar{\mathbf{z}}_{a}$. We ran two simple analyses on WikiArt to confirm that, when applied to human artists, this construction recovers the broad art-historical structure one would expect.
For each artist in the panel, we compute $\bar{\mathbf{z}}_{a}$ by encoding up to $400$ paintings from the \texttt{huggan/wikiart} mirror through CLIP and \textit{LouvreSAE} and averaging the activations.
As with App.~\ref{app:conventional_style_steering}, this analysis is diagnostic, and no claim in the paper depends on it; we report it because positive results would rule out a stylistically vacuous $\mathcal{A}$ on a second task, which uses the profile very differently from steering.

\paragraph{Originality.} For each artist $a$ with central year $t_{a}$, we compute the predecessor mean $\bar{\mathbf{z}}_{\mathrm{pre}} = \mathrm{mean}(\bar{\mathbf{z}}_{b} : t_{b} < t_{a} - \tau)$ with $\tau = 10$ years and score originality as $S_{a} = \sum_{j} \max(0,\; \bar{z}_{a,j} - \bar{z}_{\mathrm{pre},j})$. We also report the artist's peak novel concept, defined as the $\arg\max_{j}$ of the same difference. Of the $21$ artists in the panel, $13$ have a non-empty predecessor set and receive a score (Tab.~\ref{tab:originality_scoring}).

\begin{table}[h]
    \centering
    \renewcommand{\arraystretch}{1.1}
    \setlength{\tabcolsep}{8pt}
    \small
    \begin{tabular}{r l r r l}
        \toprule
        \textbf{Rank} & \textbf{Artist} & \textbf{Year} & \textbf{Score} & \textbf{Peak Novel Concept} \\
        \midrule
        1  & Andy Warhol         & 1962 & 80.84 & \texttt{2D Art} \\
        2  & William Turner      & 1820 & 69.26 & \texttt{Distinct reflected light sources} \\
        3  & Claude Monet        & 1875 & 68.20 & \texttt{Impressionistic brushwork} \\
        4  & Katsushika Hokusai  & 1800 & 68.02 & \texttt{Traditional Japan} \\
        5  & Edgar Degas         & 1875 & 58.95 & \texttt{Impressionistic brushwork} \\
        6  & Marc Chagall        & 1910 & 57.47 & \texttt{Composition} \\
        7  & Rembrandt           & 1650 & 57.40 & \texttt{Dutch} \\
        8  & Francisco Goya      & 1820 & 55.74 & \texttt{18th-Century Portraiture} \\
        9  & Salvador Dal\'i     & 1895 & 53.64 & \texttt{Thick brushwork} \\
        10 & Henri Matisse       & 1910 & 49.85 & \texttt{Thick brushwork} \\
        11 & Paul C\'ezanne      & 1890 & 46.11 & \texttt{Thick brushwork} \\
        12 & Pablo Picasso       & 1910 & 45.85 & \texttt{Thick brushwork} \\
        13 & Vincent van Gogh    & 1890 & 45.04 & \texttt{Thick brushwork} \\
        \bottomrule
        \\
    \end{tabular}
    \caption{\textbf{Top-Ranked Artists by Originality Score.} Per-artist originality $S_{a}$ and the SAE concept $\arg\max_{j} \mathrm{nov}_{a,j}$ on which the artist's mean profile most exceeds the predecessor average ($\tau = 10$ years), computed without any art-historical labels. The textbook attribution of each artist's defining contribution is recovered for the top-ranked entries.}
    \label{tab:originality_scoring}
\end{table}

The ranking uses no art-historical labels at any point, but its top entries match what one would expect, pairing Warhol with \texttt{2D Art}, Turner with \texttt{Distinct reflected light sources}, Monet and Degas with \texttt{Impressionistic brushwork}, Hokusai with \texttt{Traditional Japan}, Rembrandt with \texttt{Dutch}, and Goya with \texttt{18th-Century Portraiture}. We take this as confirmation that $\bar{\mathbf{z}}_{a}$ captures the right axis. However, the year heuristic is only accurate to the decade and depends on the panel composition, and the score is sensitive to $\tau$.

\paragraph{Influence.} For each artist $t$ with active-career year $y_{t}$ (birth year $+ 30$), we stack the profiles of earlier artists into $\mathbf{B}$ and solve
\begin{equation}
    \mathbf{w}^{\star} \;=\; \arg\min_{\mathbf{w} \ge 0}\; \big\|\bar{\mathbf{z}}_{t} - \mathbf{B}^{\top}\mathbf{w}\big\|_{2}^{2} \;+\; \alpha\,\|\mathbf{w}\|_{1}, \qquad \alpha = 10^{-3},
    \label{eq:influence_lasso}
\end{equation}
with scikit-learn's \texttt{Lasso(positive=True)}, which gives a sparse non-negative reconstruction of the target profile from the profiles of its predecessors. We normalize the weights to sum to $1$, threshold them at $0.05$, and keep at most $4$ predecessors per target. Across the $28$-artist panel, this produces $50$ directed \emph{target $\leftarrow$ source} edges, and we report the strongest in Tab.~\ref{tab:influence_graph}.

\begin{table}[h]
    \centering
    \renewcommand{\arraystretch}{1.1}
    \setlength{\tabcolsep}{8pt}
    \small
    \begin{tabular}{l l r}
        \toprule
        \textbf{Target} & \textbf{Source (predecessor)} & \textbf{Weight} \\
        \midrule
        Claude Monet            & Gustave Courbet       & 0.940 \\
        Pierre-Auguste Renoir   & Gustave Courbet       & 0.809 \\
        Gustave Courbet         & Eug\`ene Delacroix    & 0.654 \\
        Katsushika Hokusai      & Rembrandt             & 0.629 \\
        \'Edouard Manet         & Gustave Courbet       & 0.627 \\
        Andy Warhol             & Marc Chagall          & 0.598 \\
        Rembrandt               & Titian                & 0.554 \\
        Edgar Degas             & Gustave Courbet       & 0.539 \\
        Eug\`ene Delacroix      & Rembrandt             & 0.517 \\
        Francisco Goya          & Rembrandt             & 0.508 \\
        Rembrandt               & Leonardo da Vinci     & 0.446 \\
        Paul C\'ezanne          & Claude Monet          & 0.417 \\
        Henri Matisse           & Paul C\'ezanne        & 0.389 \\
        \'Edouard Manet         & Francisco Goya        & 0.373 \\
        Vincent van Gogh        & Edgar Degas           & 0.366 \\
        Salvador Dal\'i         & Eug\`ene Delacroix    & 0.362 \\
        Paul Gauguin            & Claude Monet          & 0.360 \\
        Eug\`ene Delacroix      & Michelangelo          & 0.358 \\
        Francisco Goya          & Titian                & 0.350 \\
        Pablo Picasso           & Paul C\'ezanne        & 0.276 \\
        \bottomrule
        \\
    \end{tabular}
    \caption{\textbf{Top Predecessor Edges in the Influence Graph.} Strongest directed \emph{target $\leftarrow$ source} edges from the non-negative LASSO of Eq.~\ref{eq:influence_lasso} over per-artist mean SAE profiles. Weights are normalized to sum to $1$ per target before thresholding.}
    \label{tab:influence_graph}
\end{table}

Several of the strongest edges agree with canonical lineages, including Courbet $\to$ Monet, Renoir, Manet, and Degas (Realism preceding French Impressionism); Delacroix $\to$ Courbet (Romanticism to Realism); Titian $\to$ Rembrandt; Rembrandt $\to$ Delacroix, Goya, and Van Gogh; Monet $\to$ C\'ezanne and Gauguin; C\'ezanne $\to$ Matisse and Picasso; and Goya $\to$ Manet. Again, this is the signal we would expect if $\bar{\mathbf{z}}_{a}$ is stylistically meaningful. However, the edges are correlational, the LASSO threshold was not tuned, and the panel is biased toward the Western canon. As such, we treat the result as a within-dataset sanity check and make no quantitative claim about influence.

\subsection{Comparison to a Generic CLIP SAE}
\label{app:vs_featlab}

Sec.~\ref{subsec:vs_featlab} summarized the case for training our own SAE; here, we give the full comparison behind that summary. The control is the \textit{FeatureLab} CLIP SAE~\citep{daujotas2024interpreting}, trained on the same ViT-bigG/14 backbone as \textit{LouvreSAE} but on LAION-5B alone, with no over-weighting of art. Its dictionary has $163{,}000$ slots, of which ${\sim}58{,}000$ activate (the rest are dead). Since it shares our embedding space and SAE family but uses a different training distribution, it is the closest available control for the data mixture.

\begin{figure*}[h]
    \centering
    \includegraphics[width=1.0\linewidth]{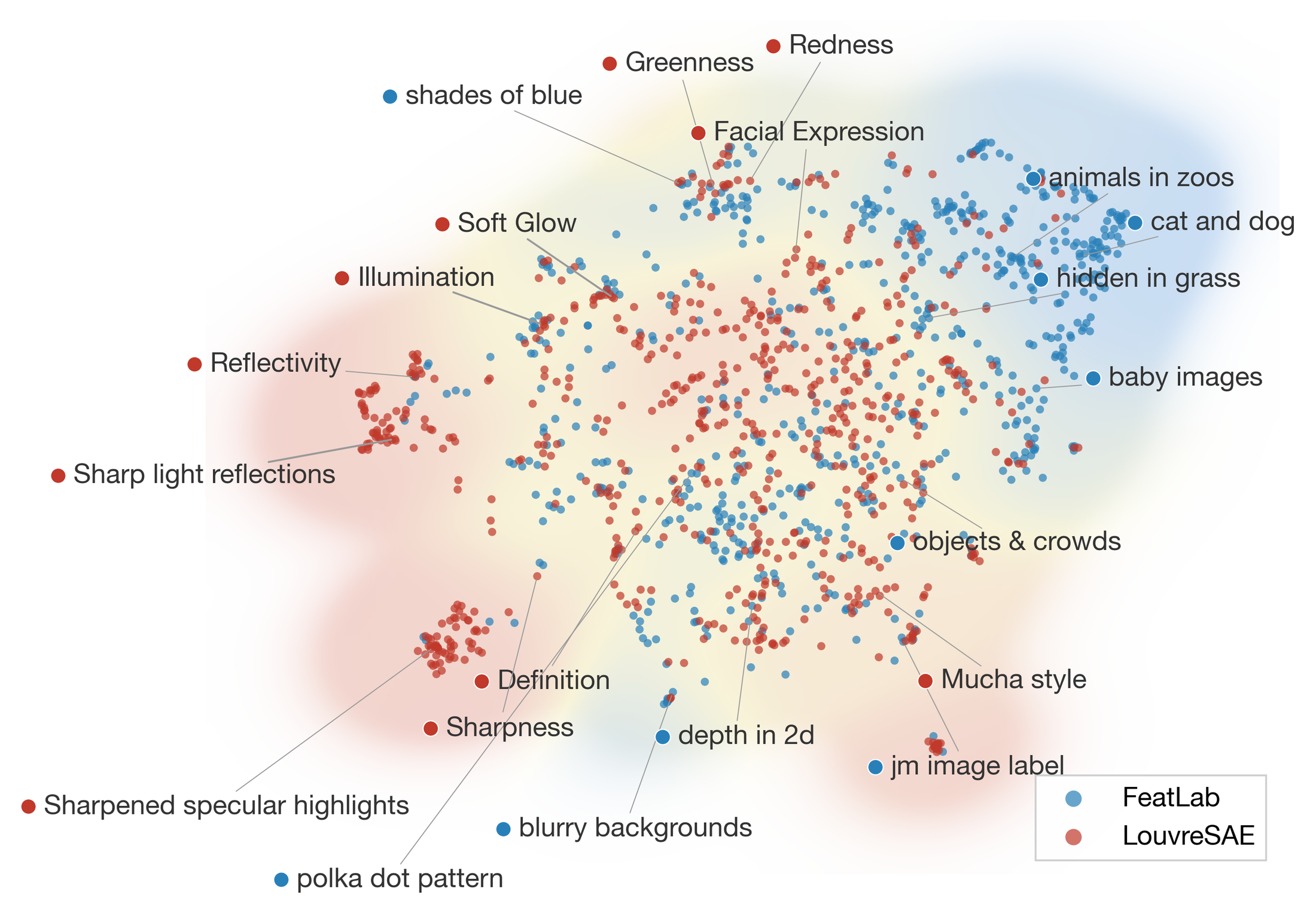}
    \caption{ \textbf{Concept-name UMAP Comparison of \textit{LouvreSAE}\ and \textit{FeatureLab} Concepts.} Each point is a learned SAE feature, projected by UMAP (cosine, $n_\text{neighbors}{=}15$, $\min\_\text{dist}{=}0.1$) over Sentence-BERT (all-MiniLM-L6-v2) embeddings of the feature's natural-language label. Red points and the warm density wash mark \textit{LouvreSAE}\ concepts ({\color[HTML]{C0392B}$\bullet$}), blue points and the cool wash mark \textit{FeatureLab} concepts ({\color[HTML]{2980B9}$\bullet$}); the diverging KDE background highlights regions dominated by either method.  }
    \label{fig:louvre_vs_featlab_umap}
\end{figure*}

We first compare the two dictionaries by the semantic geometry of their concept labels (Fig.~\ref{fig:louvre_vs_featlab_umap}). For every concept in both dictionaries, we embed its label with all-MiniLM-L6-v2~\citep{reimers2019sentence} and project the joint set to two dimensions with UMAP~\citep{mcinnes2018umap} under the cosine metric. To equalize sample sizes, we uniformly down-sample the \textit{FeatureLab} labels to the size of the \textit{LouvreSAE} dictionary, keeping the concepts in the detail regions for the zoomed crops. This view tests whether the two labeled vocabularies cover different concepts.

The high-density regions of \textit{LouvreSAE} are dominated by stylistic and perceptual properties (e.g., \texttt{Reflectivity}, \texttt{Sharp light reflections}, \texttt{Sharpened specular highlights}, \texttt{Soft Glow}, \texttt{Illumination}, \texttt{Definition}, \texttt{Sharpness}, and \texttt{Mucha style}), while those of \textit{FeatureLab} are dominated by object and scene categories (e.g., \texttt{cat and dog}, \texttt{animals in zoos}, \texttt{baby images}, \texttt{objects \& crowds}, \texttt{hidden in grass}, \texttt{blurry backgrounds}, and \texttt{depth in 2d}). The detail crop around the shading and lighting region (Fig.~\ref{fig:louvre_vs_featlab_umap}, bottom row) makes this asymmetry concrete. \textit{LouvreSAE} dedicates a fine-grained sub-vocabulary to lighting and shading effects (e.g., \texttt{Soft Shading}, \texttt{Volumetric Shading}, \texttt{Shading}, \texttt{soft vignette}, \texttt{soft vignette effect}, and \texttt{shades of mauve}), whereas the closest \textit{FeatureLab} neighbors are much coarser and more tied to content.

This asymmetry is what we expect from the data mixture, since shifting the SAE's training distribution toward stylized imagery shifts its high-magnitude basis toward style. Our measurement of default aesthetics in Sec.~\ref{sec:latentaesthetic} relies on this property, and it justifies using $\bar{\mathbf{z}}_{g}(\mathcal{P})$ in Eq.~\ref{eq:concept_profile} as a content-controlled, style-focused description of generator $g$.

\begin{figure}[h]
\centering
\begin{tabular}{
    >{\centering\arraybackslash}m{2.7cm}|
    >{\centering\arraybackslash}m{2.15cm}
    >{\centering\arraybackslash}m{2.15cm}
}
\toprule
\shortstack{\textbf{Content Image}} &
\shortstack{\textbf{\textit{FeatureLab}}} &
\shortstack{\textbf{\textit{LouvreSAE}}} \\
\midrule

\includegraphics[width=2.6cm,height=2.1cm]{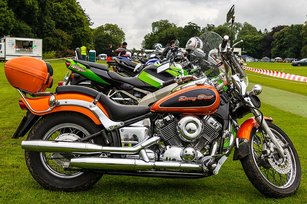} &
\includegraphics[width=2.1cm,height=2.1cm]{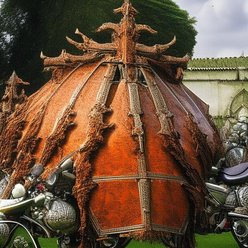} &
\includegraphics[width=2.1cm,height=2.1cm]{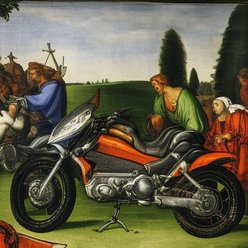}
\\[0.30cm]

\includegraphics[width=2.6cm,height=2.1cm]{fig/sae-comp/example-1/content.jpg} &
\includegraphics[width=2.1cm,height=2.1cm]{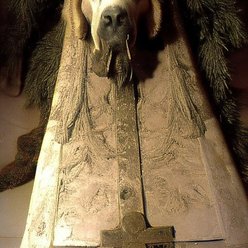} &
\includegraphics[width=2.1cm,height=2.1cm]{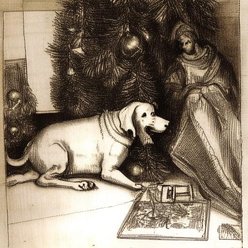}
\\[0.30cm]

\includegraphics[width=2.6cm,height=2.1cm]{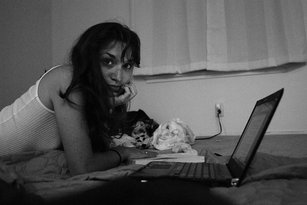} &
\includegraphics[width=2.1cm,height=2.1cm]{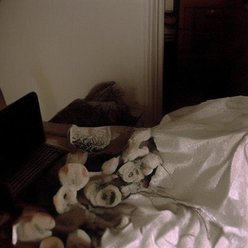} &
\includegraphics[width=2.1cm,height=2.1cm]{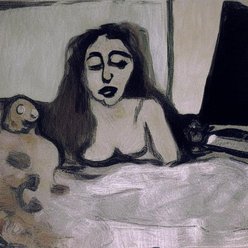}
\\

\bottomrule
\end{tabular}

\caption{\textbf{Steering with \textit{LouvreSAE} vs.\ \textit{FeatureLab} as the SAE Basis.} We swap only the SAE basis under an otherwise identical Kandinsky 2.2 steering pipeline. Each row steers the content image toward the profile of a different artist (from top to bottom, Alfred Altdorfer, D{\"u}rer, and Matisse). The basis is the only difference between the two columns.}
\label{fig:sae_comp}
\end{figure}

The same asymmetry shows up under the steering pipeline of App.~\ref{app:steering}, where the SAE basis is the only difference between the two columns of Fig.~\ref{fig:sae_comp}. Under the same Kandinsky 2.2 inverter, \textit{LouvreSAE} preserves the stylistic signature of the target artist, while the \textit{FeatureLab} basis turns much of the stylistic shift into edits of object content. This agrees with the quantitative basis swap in Tab.~\ref{tab:baselines}, and since the inverter and the steering scheme are held fixed, it confirms that the gain comes from the data mixture.

The released artifact bundle contains, for each detail-region concept in \textit{LouvreSAE}, the top-$10$ nearest \textit{FeatureLab} neighbors under the label-text geometry of Fig.~\ref{fig:louvre_vs_featlab_umap}, so the asymmetry can be inspected concept by concept.

\subsection{Sensitivity to the Encoder and the Training Mixture}
\label{app:encoder_mixture}

Two design choices determine what $\bar{\mathbf{z}}_{g}(\mathcal{P})$ can capture. The frozen encoder $\phi$ determines what visual information is available at all, and the SAE training mixture determines how that information is split into interpretable directions. App.~\ref{app:vs_featlab} argued for the second by comparison with a generic CLIP SAE; here, we test both by retraining. Our goal is to test whether the findings of Sec.~\ref{sec:findings} reflect the generators themselves or our design choices.

\paragraph{Setup.} We hold the image set fixed (the same $14{,}539$ decoded images over $27$ generators) and vary the representation. We add two encoders that bracket the space of alternatives. SigLIP-2~\citep{tschannen2025siglip2} is a vision-language encoder like CLIP, but it was trained independently on different data with a different objective. DINOv2-L~\citep{oquab2024dinov2} is self-supervised and vision-only, so it carries no bias from language. We test each at two levels, directly in its raw embedding space and through the full pipeline, where we retrain a scaled-down SAE on the same art-forward mixture in that encoder's space. Separately, we retrain a same-architecture SAE in the paper's own CLIP space on a \emph{neutral} mixture of COCO consumer photographs, unfiltered Flickr snapshots, and DataComp web images, with no art component, which isolates the effect of the mixture from that of the encoder. Tab.~\ref{tab:encoder_mixture} collects the results.

\begin{table}[t]
    \centering
    \small
    \caption{\textbf{Sensitivity of the findings to the encoder and to the SAE training mixture.} Each row re-runs the full pipeline of Sec.~\ref{sec:findings} in a different representation, over the same $14{,}539$ images and $27$ generators. \emph{Raw} rows read the encoder's embedding space directly; \emph{SAE} rows insert a scaled-down dictionary trained on the stated mixture. \emph{Ident.} is held-out balanced accuracy as a multiple of the $1/27$ chance rate; \emph{coh.} is the median split-half coherence; \emph{wikiart far.} and \emph{photo. closest} count generators for which \texttt{wikiart} is the farthest and a photographic distribution the closest reference (\emph{photographic} meaning any panel member other than \texttt{wikiart}); \emph{contraction} is the earliest-to-latest cross-family mean, reported raw and under the per-concept MAD standardization of Eq.~\ref{eq:relative_deviation}; \emph{variants} records whether the parameter-count pairs stay closer than the sampler-preset pair (Sec.~\ref{subsec:findings_q2}).}
    \label{tab:encoder_mixture}
    \begin{tabular}{llcccccc}
    \toprule
    \textbf{representation} & \textbf{mixture} & \textbf{ident.} & \textbf{coh.} & \makecell{\textbf{wikiart}\\\textbf{far.}} & \makecell{\textbf{photo.}\\\textbf{closest}} & \makecell{\textbf{contraction}\\\textbf{raw / MAD}} & \textbf{variants} \\
    \midrule
    \multicolumn{8}{l}{\emph{Raw embedding space (no SAE)}} \\
    CLIP ViT-bigG/14 & ---     & $15.4\times$ & 0.993 & 27/27 & 27/27 & 22.4\% / --- & yes \\
    SigLIP-2         & ---     & $15.0\times$ & 0.997 & 27/27 & 27/27 & \phantom{0}6.9\% / --- & yes \\
    DINOv2-L         & ---     & \phantom{0}$8.3\times$ & 0.927 & \phantom{0}8/27 & 26/27 & 30.9\% / --- & no \\
    \midrule
    \multicolumn{8}{l}{\emph{Full pipeline (encoder $+$ SAE)}} \\
    CLIP ViT-bigG/14 & style   & \phantom{0}$8.9\times$ & 0.947 & 27/27 & 27/27 & 27.2\% / 16.5\% & yes \\
    CLIP ViT-bigG/14 & neutral & \phantom{0}$8.6\times$ & 0.990 & 27/27 & 27/27 & \phantom{0}9.1\% / 20.2\% & yes \\
    SigLIP-2         & style   & \phantom{0}$6.9\times$ & 0.999 & 27/27 & 27/27 & 10.0\% / 22.7\% & no \\
    DINOv2-L         & style   & \phantom{0}$5.3\times$ & 0.810 & 27/27 & 27/27 & 18.8\% / 12.7\% & no \\
    \bottomrule
    \end{tabular}
\end{table}

\paragraph{The findings do not depend on CLIP.} Generator identifiability holds in every representation. A single image is attributed to the correct generator among $27$ at $5.3$ to $15.4$ times the chance rate, so the aesthetic fingerprints of Sec.~\ref{subsec:findings_q1} are not an artifact of the encoder. The reference-grounding result of Sec.~\ref{subsec:findings_q4} holds as well, since under both encoder-swapped SAEs, \texttt{wikiart} is the farthest reference and a photographic distribution the closest for \emph{every} generator. DINOv2 is the most informative case. Its \emph{raw} embedding space mostly encodes image content and ranks \texttt{wikiart} farthest for only $8$ of $27$ generators; however, the style-trained dictionary built on top of it recovers the distinction for all $27$. This indicates that the learned dictionary is what separates aesthetic information from subject matter, consistent with its role in Sec.~\ref{subsec:vs_featlab}.

\paragraph{The training mixture affects resolution only.} Under the neutral-mixture SAE, every model-level conclusion is unchanged. Identifiability is $8.6\times$ chance, split-half coherence is $0.990$, \texttt{wikiart} remains the farthest and a photographic reference the closest for every generator, and the variant ordering of Sec.~\ref{subsec:findings_q2} is preserved. The main difference is in resolution. Raw distances between model profiles shrink by roughly $5\times$, because a handful of always-active features come to dominate the profile. In the neutral basis, the top-$10$ concepts carry $91.0\%$ of the squared profile mass, compared to $49.8\%$ in the style-trained control. Overall, the findings hold under a fully neutral mixture as well; the art-heavy mixture mainly allocates more of the dictionary to distinct aesthetic axes, so differences between models can be resolved without further normalization.

\paragraph{Reading the convergence column.} For the same reason, raw cosine distances are not comparable across bases. In the SAE space of SigLIP-2, ten always-on concepts carry $98.2\%$ of the squared profile mass, so every pair of profiles has a cosine similarity of ${\approx}1$ and all differences fall in the third decimal. We thus also report the contraction under the normalization of Eq.~\ref{eq:relative_deviation} (per-concept MAD standardization of the per-image activations), which we apply identically to all four bases and define independently of any outcome. It restores a comparable scale, and under it, the cross-family contraction from the earliest to the latest release falls between $12.7\%$ and $22.7\%$ in every tested basis, with the $2022 \to 2024$ contraction in cohort dispersion holding in all four.

\paragraph{The variant ordering depends on the encoder.} The variant-invariance ordering of Sec.~\ref{subsec:findings_q2} (parameter-count pairs closer than the sampler-preset pair) holds in both CLIP-based bases under every normalization we tried, but not under SigLIP-2 or DINOv2, where the sampler-preset pair has the smaller distance. This reflects a real disagreement between encoders about what counts as ``the same style,'' which rescaling cannot fix, so the result in Sec.~\ref{subsec:findings_q2} only holds for the CLIP basis. Additionally, the ablation SAEs were trained on a smaller corpus than \textit{LouvreSAE} itself, which limits the resolution of all of these bases.

\newpage
\subsection{Additional Concept Examples}
\label{app:additional_concepts}

Beyond the representative concepts shown in Fig.~\ref{fig:louvre_concept_examples}, the released artifact bundle (\href{https://louvresae.github.io}{\texttt{louvresae.github.io}}) contains, for every $k \in \mathcal{A}$, the top-$12$ activating training images, the prototype visualization, and the human-adjudicated label.

\begin{figure*}[h]
\centering
\renewcommand{\arraystretch}{1.05}
\setlength{\tabcolsep}{4pt}
\resizebox{\textwidth}{!}{%
\begin{tabular}{
    >{\centering\arraybackslash}m{0.8cm}
    >{\centering\arraybackslash}m{3.6cm}
    >{\centering\arraybackslash}m{2.0cm}|
    >{\centering\arraybackslash}m{2.0cm}
    >{\centering\arraybackslash}m{2.0cm}
    >{\centering\arraybackslash}m{2.0cm}
    >{\centering\arraybackslash}m{2.0cm}
    >{\centering\arraybackslash}m{0.8cm}
}
\toprule
& \multicolumn{2}{c|}{\textbf{Concept}} &
\multicolumn{4}{c}{\textbf{Representative Exemplars}} & \\
\midrule

&
\raisebox{0pt}[0pt][0pt]{%
\parbox{3.6cm}{\centering
   Curls\\[3pt]
    \colorbox{gray!20}{\parbox{2.8cm}{\centering Form, Volume, Geometry}}
}}
&
\includegraphics[width=2cm,height=2cm]{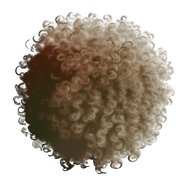}
&
\includegraphics[width=2cm,height=2cm]{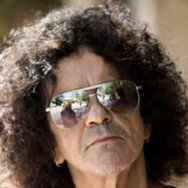}
&
\includegraphics[width=2cm,height=2cm]{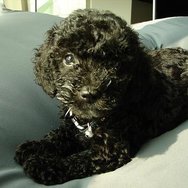}
&
\includegraphics[width=2cm,height=2cm]{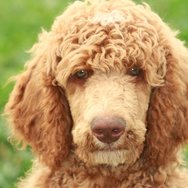}
&
\includegraphics[width=2cm,height=2cm]{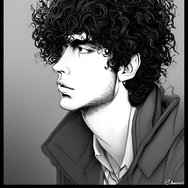} &
\\

&
\raisebox{0pt}[0pt][0pt]{%
\parbox{3.6cm}{\centering
   Specular highlight\\[3pt]
    \colorbox{gray!20}{\parbox{2.8cm}{\centering Reflectivity \& Specular Light Behavior}}
}}
&
\includegraphics[width=2cm,height=2cm]{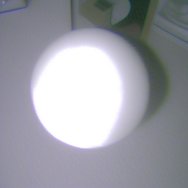}
&
\includegraphics[width=2cm,height=2cm]{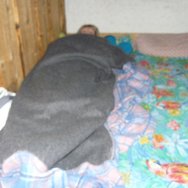}
&
\includegraphics[width=2cm,height=2cm]{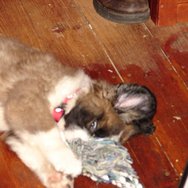}
&
\includegraphics[width=2cm,height=2cm]{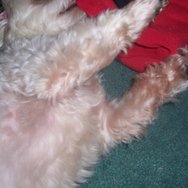}
&
\includegraphics[width=2cm,height=2cm]{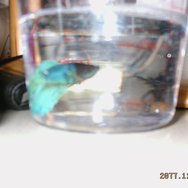} &
\\

&
\raisebox{0pt}[0pt][0pt]{%
\parbox{3.6cm}{\centering
   Horse\\[3pt]
    \colorbox{gray!20}{\parbox{2.8cm}{\centering Objects \& Semantic Concepts}}
}}
&
\includegraphics[width=2cm,height=2cm]{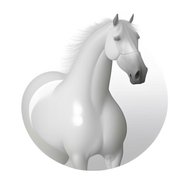}
&
\includegraphics[width=2cm,height=2cm]{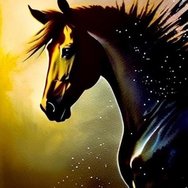}
&
\includegraphics[width=2cm,height=2cm]{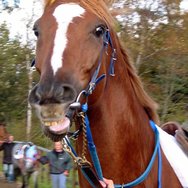}
&
\includegraphics[width=2cm,height=2cm]{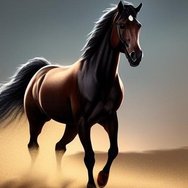}
&
\includegraphics[width=2cm,height=2cm]{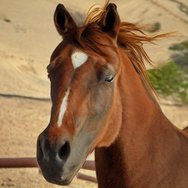} &
\\

&
\raisebox{0pt}[0pt][0pt]{%
\parbox{3.6cm}{\centering
   Glassy\\[3pt]
    \colorbox{gray!20}{\parbox{2.8cm}{\centering Texture \& Material Properties}}
}}
&
\includegraphics[width=2cm,height=2cm]{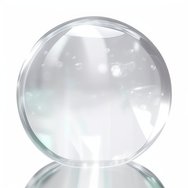}
&
\includegraphics[width=2cm,height=2cm]{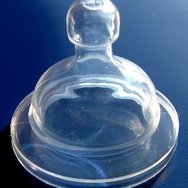}
&
\includegraphics[width=2cm,height=2cm]{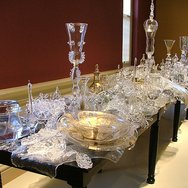}
&
\includegraphics[width=2cm,height=2cm]{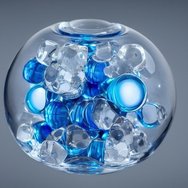}
&
\includegraphics[width=2cm,height=2cm]{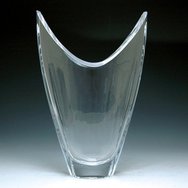} &
\\

\bottomrule
\end{tabular}
}

\caption{
\textbf{Examples of \textit{LouvreSAE} Concepts (Part 1/2).} Shown above are the autointerpretability name and label, the prototype visualization, and four representative exemplars for two representative concepts. The figure illustrates the labeling pipeline across the \emph{full} $20{,}480$-concept dictionary, not the aesthetic vocabulary $\mathcal{A}$. Concepts whose taxonomy label reads \emph{Objects \& Semantic Concepts} (e.g., \texttt{Horse} below) are exactly the ones the aesthetic filter of Sec.~\ref{subsec:dictionary} excludes, and they enter neither $\mathcal{A}$ nor any measurement in the paper.
}
\label{fig:more_concepts_part2}
\end{figure*}

\begin{figure*}[h]
\centering
\renewcommand{\arraystretch}{1.05}
\setlength{\tabcolsep}{4pt}
\resizebox{\textwidth}{!}{%
\begin{tabular}{
    >{\centering\arraybackslash}m{0.8cm}
    >{\centering\arraybackslash}m{3.6cm}
    >{\centering\arraybackslash}m{2.0cm}|
    >{\centering\arraybackslash}m{2.0cm}
    >{\centering\arraybackslash}m{2.0cm}
    >{\centering\arraybackslash}m{2.0cm}
    >{\centering\arraybackslash}m{2.0cm}
    >{\centering\arraybackslash}m{0.8cm}
}
\toprule
& \multicolumn{2}{c|}{\textbf{Concept}} &
\multicolumn{4}{c}{\textbf{Representative Exemplars}} & \\
\midrule

&
\raisebox{0pt}[0pt][0pt]{%
\parbox{3.6cm}{\centering
   Graphic Style\\[3pt]
    \colorbox{gray!20}{\parbox{2.8cm}{\centering Style \& Cultural / Artistic Aesthetics}}
}}
&
\includegraphics[width=2cm,height=2cm]{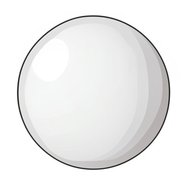}
&
\includegraphics[width=2cm,height=2cm]{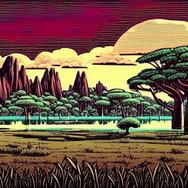}
&
\includegraphics[width=2cm,height=2cm]{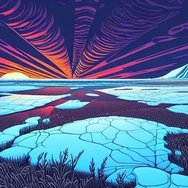}
&
\includegraphics[width=2cm,height=2cm]{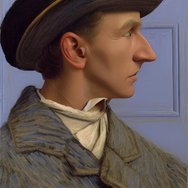}
&
\includegraphics[width=2cm,height=2cm]{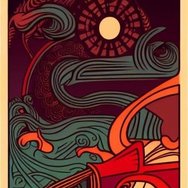} &
\\

&
\raisebox{0pt}[0pt][0pt]{%
\parbox{3.6cm}{\centering
   Water reflection\\[3pt]
    \colorbox{gray!20}{\parbox{2.8cm}{\centering Reflectivity \& Specular Light Behavior}}
}}
&
\includegraphics[width=2cm,height=2cm]{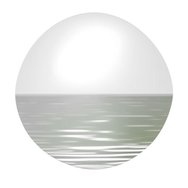}
&
\includegraphics[width=2cm,height=2cm]{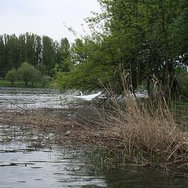}
&
\includegraphics[width=2cm,height=2cm]{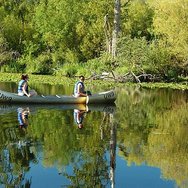}
&
\includegraphics[width=2cm,height=2cm]{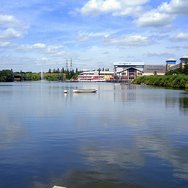}
&
\includegraphics[width=2cm,height=2cm]{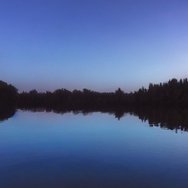} &
\\

&
\raisebox{0pt}[0pt][0pt]{%
\parbox{3.6cm}{\centering
   Cross-stitch\\[3pt]
    \colorbox{gray!20}{\parbox{2.8cm}{\centering Texture \& Material Properties}}
}}
&
\includegraphics[width=2cm,height=2cm]{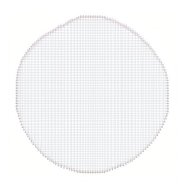}
&
\includegraphics[width=2cm,height=2cm]{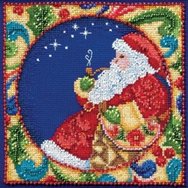}
&
\includegraphics[width=2cm,height=2cm]{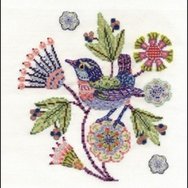}
&
\includegraphics[width=2cm,height=2cm]{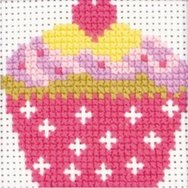}
&
\includegraphics[width=2cm,height=2cm]{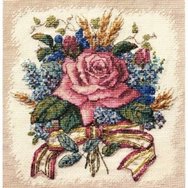} &
\\

&
\raisebox{0pt}[0pt][0pt]{%
\parbox{3.6cm}{\centering
   Pink\\[3pt]
    \colorbox{gray!20}{\parbox{2.8cm}{\centering Color \& Chromatic Qualities}}
}}
&
\includegraphics[width=2cm,height=2cm]{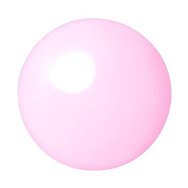}
&
\includegraphics[width=2cm,height=2cm]{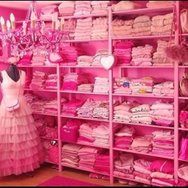}
&
\includegraphics[width=2cm,height=2cm]{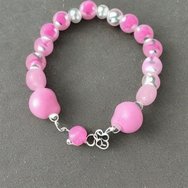}
&
\includegraphics[width=2cm,height=2cm]{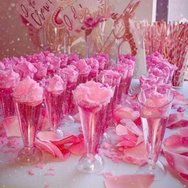}
&
\includegraphics[width=2cm,height=2cm]{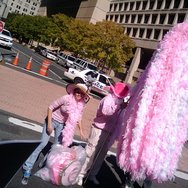} &
\\

&
\raisebox{0pt}[0pt][0pt]{%
\parbox{3.6cm}{\centering
   Flat Design\\[3pt]
    \colorbox{gray!20}{\parbox{2.8cm}{\centering Style \& Cultural / Artistic Aesthetics}}
}}
&
\includegraphics[width=2cm,height=2cm]{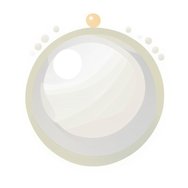}
&
\includegraphics[width=2cm,height=2cm]{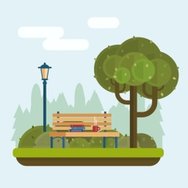}
&
\includegraphics[width=2cm,height=2cm]{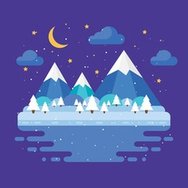}
&
\includegraphics[width=2cm,height=2cm]{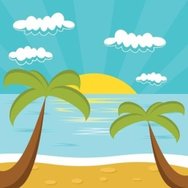}
&
\includegraphics[width=2cm,height=2cm]{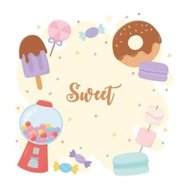} &
\\

&
\raisebox{0pt}[0pt][0pt]{%
\parbox{3.6cm}{\centering
   Chiaroscuro\\[3pt]
    \colorbox{gray!20}{\parbox{2.8cm}{\centering General Lighting \& Shading}}
}}
&
\includegraphics[width=2cm,height=2cm]{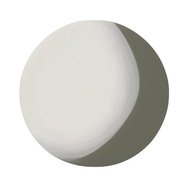}
&
\includegraphics[width=2cm,height=2cm]{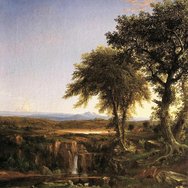}
&
\includegraphics[width=2cm,height=2cm]{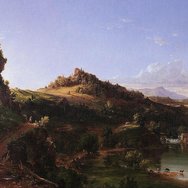}
&
\includegraphics[width=2cm,height=2cm]{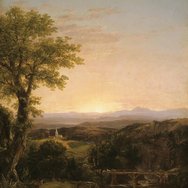}
&
\includegraphics[width=2cm,height=2cm]{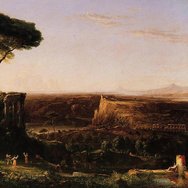} &
\\

&
\raisebox{0pt}[0pt][0pt]{%
\parbox{3.6cm}{\centering
   Technical Drawing\\[3pt]
    \colorbox{gray!20}{\parbox{2.8cm}{\centering Form, Volume, Geometry}}
}}
&
\includegraphics[width=2cm,height=2cm]{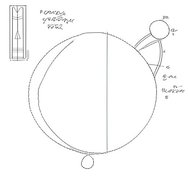}
&
\includegraphics[width=2cm,height=2cm]{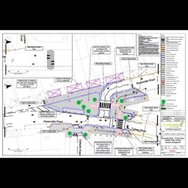}
&
\includegraphics[width=2cm,height=2cm]{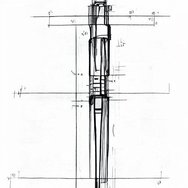}
&
\includegraphics[width=2cm,height=2cm]{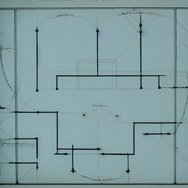}
&
\includegraphics[width=2cm,height=2cm]{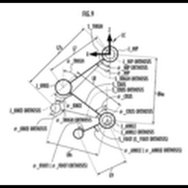} &
\\

&
\raisebox{0pt}[0pt][0pt]{%
\parbox{3.6cm}{\centering
   Polychromatic\\[3pt]
    \colorbox{gray!20}{\parbox{2.8cm}{\centering Color \& Chromatic Qualities}}
}}
&
\includegraphics[width=2cm,height=2cm]{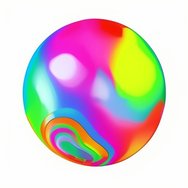}
&
\includegraphics[width=2cm,height=2cm]{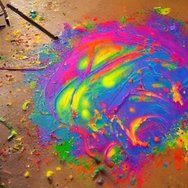}
&
\includegraphics[width=2cm,height=2cm]{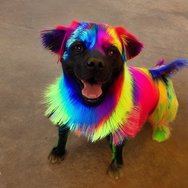}
&
\includegraphics[width=2cm,height=2cm]{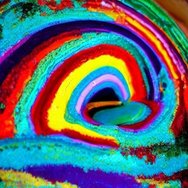}
&
\includegraphics[width=2cm,height=2cm]{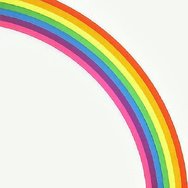} &
\\

\bottomrule
\end{tabular}
}

\caption{
\textbf{Examples of \textit{LouvreSAE} Concepts (Part 2/2).} Shown above are the autointerpretability name and label, the prototype visualization, and four representative exemplars for two representative concepts. A label is a short handle for a direction and does not fully describe it. For example, a coarse-sounding label such as \texttt{Pink} still denotes one specific, near-orthogonal decoder direction, and concepts that share a label remain geometrically distinct (App.~\ref{app:concept_validity}).
}
\label{fig:more_concepts_part1}
\end{figure*}

\FloatBarrier

\newpage
~
\newpage
\subsection{Additional Steering Examples}
\label{app:additional_steering}

\begin{figure*}[h]
    \centering
    \resizebox{\textwidth}{!}{%
    \begin{tabular}{
        >{\centering\arraybackslash}m{0.2cm}
        >{\centering\arraybackslash}m{3.6cm}
        >{\centering\arraybackslash}m{2.0cm}|
        >{\centering\arraybackslash}m{2.0cm}
        >{\centering\arraybackslash}m{2.0cm}
        >{\centering\arraybackslash}m{2.0cm}
        >{\centering\arraybackslash}m{2.0cm}
        >{\centering\arraybackslash}m{0.2cm}
    }
    \toprule
    &
    \multicolumn{2}{c|}{\textbf{Concept}} &
    $\boldsymbol{\alpha_1}$ &
    $\boldsymbol{\alpha_2}$ &
    $\boldsymbol{\alpha_3}$ &
    $\boldsymbol{\alpha_4}$ & \\
    \midrule

    &
    \begin{minipage}{3.6cm}\centering
        Water reflection\\[3pt]
        \colorbox{gray!20}{
            \parbox{2.8cm}{\centering Reflectivity \& Specular Light Behavior}
        }
    \end{minipage}
    &
    \includegraphics[width=2cm,height=2cm]{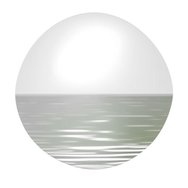} &
    \includegraphics[width=2cm,height=2cm]{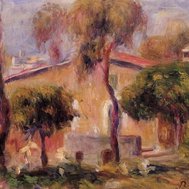} &
    \includegraphics[width=2cm,height=2cm]{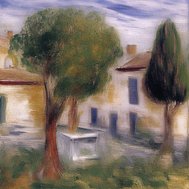} &
    \includegraphics[width=2cm,height=2cm]{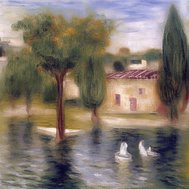} &
    \includegraphics[width=2cm,height=2cm]{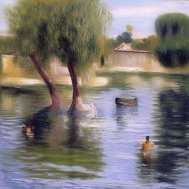} & \\[0.4cm]

    &
    \begin{minipage}{3.6cm}\centering
        Pink\\[3pt]
        \colorbox{gray!20}{
            \parbox{2.8cm}{\centering Color \& Chromatic Qualities}
        }
    \end{minipage}
    &
    \includegraphics[width=2cm,height=2cm]{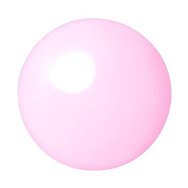} &
    \includegraphics[width=2cm,height=2cm]{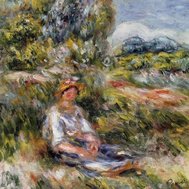} &
    \includegraphics[width=2cm,height=2cm]{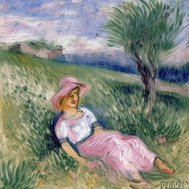} &
    \includegraphics[width=2cm,height=2cm]{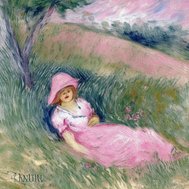} &
    \includegraphics[width=2cm,height=2cm]{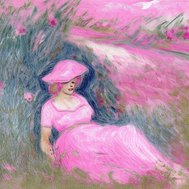} & \\[0.4cm]

    &
    \begin{minipage}{3.6cm}\centering
        Faceted\\[3pt]
        \colorbox{gray!20}{
            \parbox{2.8cm}{\centering Form, Volume, Geometry}
        }
    \end{minipage}
    &
    \includegraphics[width=2cm,height=2cm]{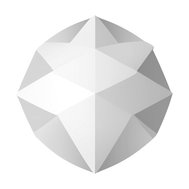} &
    \includegraphics[width=2cm,height=2cm]{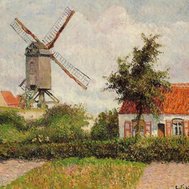} &
    \includegraphics[width=2cm,height=2cm]{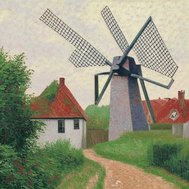} &
    \includegraphics[width=2cm,height=2cm]{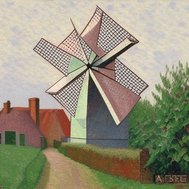} &
    \includegraphics[width=2cm,height=2cm]{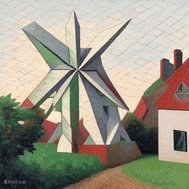} & \\[0.4cm]

    &
    \begin{minipage}{3.6cm}\centering
        Flat Design\\[3pt]
        \colorbox{gray!20}{
            \parbox{2.8cm}{\centering Style \& Cultural / Artistic Aesthetics}
        }
    \end{minipage}
    &
    \includegraphics[width=2cm,height=2cm]{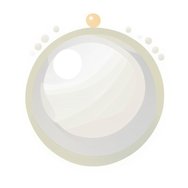} &
    \includegraphics[width=2cm,height=2cm]{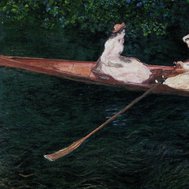} &
    \includegraphics[width=2cm,height=2cm]{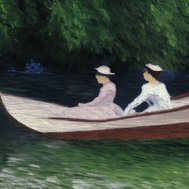} &
    \includegraphics[width=2cm,height=2cm]{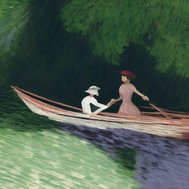} &
    \includegraphics[width=2cm,height=2cm]{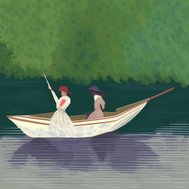} & \\[0.4cm]

    &
    \begin{minipage}{3.6cm}\centering
        Technical Drawing\\[3pt]
        \colorbox{gray!20}{
            \parbox{2.8cm}{\centering Form, Volume, Geometry}
        }
    \end{minipage}
    &
    \includegraphics[width=2cm,height=2cm]{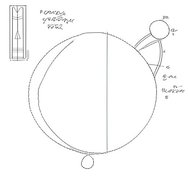} &
    \includegraphics[width=2cm,height=2cm]{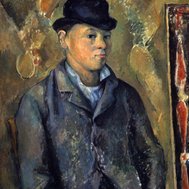} &
    \includegraphics[width=2cm,height=2cm]{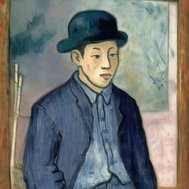} &
    \includegraphics[width=2cm,height=2cm]{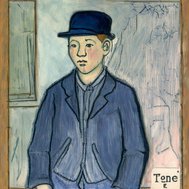} &
    \includegraphics[width=2cm,height=2cm]{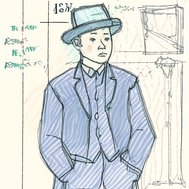} & \\[0.4cm]

    &
    \begin{minipage}{3.6cm}\centering
        Curls\\[3pt]
        \colorbox{gray!20}{
            \parbox{2.8cm}{\centering Form, Volume, Geometry}
        }
    \end{minipage}
    &
    \includegraphics[width=2cm,height=2cm]{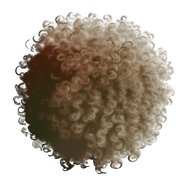} &
    \includegraphics[width=2cm,height=2cm]{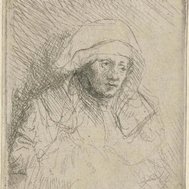} &
    \includegraphics[width=2cm,height=2cm]{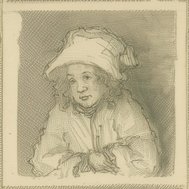} &
    \includegraphics[width=2cm,height=2cm]{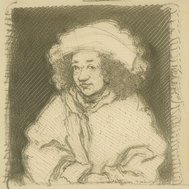} &
    \includegraphics[width=2cm,height=2cm]{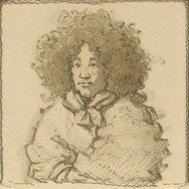} & \\[0.4cm]

    &
    \begin{minipage}{3.6cm}\centering
        Radiance\\[3pt]
        \colorbox{gray!20}{
            \parbox{2.8cm}{\centering Reflectivity \& Specular Light Behavior}
        }
    \end{minipage}
    &
    \includegraphics[width=2cm,height=2cm]{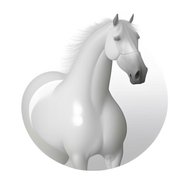} &
    \includegraphics[width=2cm,height=2cm]{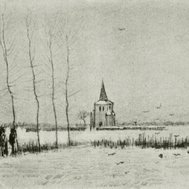} &
    \includegraphics[width=2cm,height=2cm]{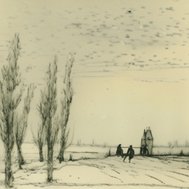} &
    \includegraphics[width=2cm,height=2cm]{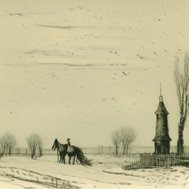} &
    \includegraphics[width=2cm,height=2cm]{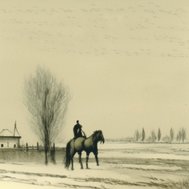} & \\[0.4cm]

    &
    \begin{minipage}{3.6cm}\centering
        Watercolor\\[3pt]
        \colorbox{gray!20}{
            \parbox{2.8cm}{\centering Style \& Cultural / Artistic Aesthetics}
        }
    \end{minipage}
    &
    \includegraphics[width=2cm,height=2cm]{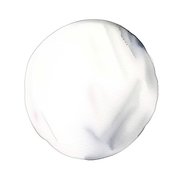} &
    \includegraphics[width=2cm,height=2cm]{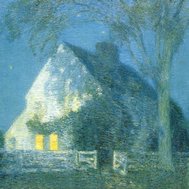} &
    \includegraphics[width=2cm,height=2cm]{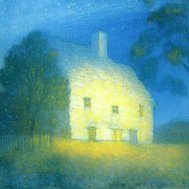} &
    \includegraphics[width=2cm,height=2cm]{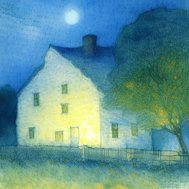} &
    \includegraphics[width=2cm,height=2cm]{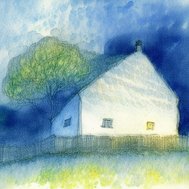} & \\

    \bottomrule
    \end{tabular}
    }
    \caption{\textbf{Additional SAE Concept Steering Results.} We show increasing steering intensity, controlled by the coefficient $\alpha$, for a variety of discovered concepts, with $\alpha$ scaled relative to each concept's natural activation intensity in the training data.}
    \label{fig:qual_concept_steer}
\end{figure*}

\FloatBarrier
\newpage
\section{\textit{LatentAesthetic}}
\label{app:latentaesthetic}

This appendix covers the methodological details of \textit{LatentAesthetic} that we deferred from Sec.~\ref{sec:latentaesthetic}. We first give the variance decomposition behind the identifiability checks (App.~\ref{app:identifiability}) and the formal release/variant nesting behind the variant-invariance ratio (App.~\ref{app:variant_decomp}). We then report the quantitative validation of prompt style-neutrality (App.~\ref{app:style_neutrality}) and the seed-variance study of the population profile (App.~\ref{app:seed_variance}). Finally, we list the claims the methodology supports, its assumptions and scope, and how to re-instantiate it (App.~\ref{app:claims}).

\subsection{Variance Decomposition and Identifiability Gating}
\label{app:identifiability}

The identifiability check of Sec.~\ref{subsec:identifiability} treats per-image activations as observations from
\begin{equation}
    z_{k}\!\left(g(\mathbf{t}, \eta)\right) \;=\; \mu_{k} + \alpha_{k,g} +
    \gamma_{k,j(\mathbf{t})} + \beta_{k,\mathbf{t}} + \varepsilon_{k,g,\mathbf{t},\eta}, \qquad k \in \mathcal{A},
    \label{eq:variance_decomp}
\end{equation}
with $\alpha_{k,g}$ a generator effect, $\gamma_{k,j(\mathbf{t})}$ a content-category effect, $\beta_{k,\mathbf{t}}$ a within-category prompt effect, and $\varepsilon$ a residual that absorbs seed and unmodeled variation. We estimate the variance components with REML and report the per-concept \emph{generator intraclass correlation}
\begin{equation}
    \rho_{k} \;=\; \frac{\sigma^{2}_{\alpha_{k,g}}}{
        \sigma^{2}_{\alpha_{k,g}} + \sigma^{2}_{\gamma_{k,j(\mathbf{t})}} +
        \sigma^{2}_{\beta_{k,\mathbf{t}}} + \sigma^{2}_{\varepsilon}}.
    \label{eq:icc}
\end{equation}
We call a concept \emph{discriminative} when $\rho_{k}$ exceeds a pre-registered threshold, and only discriminative concepts support the per-concept claims of Sec.~\ref{subsec:stats}. The activation-weighted distribution of $\rho_{k}$ across $k$ then summarizes how identifiable the generator set $G$ is overall. To test \emph{profile stability under resampling}, we bootstrap each generator's pool at budgets $n \in \{50, 100, 250, 500, 1000\}$, recompute $\bar{\mathbf{z}}_{g}(\mathcal{P})$ per replicate, and report the within-generator mean cosine similarity $\mathbb{E}[\cos(\bar{\mathbf{z}}_{g}^{(b)}, \bar{\mathbf{z}}_{g}^{(b')})]$ as a function of $n$. The smallest $n$ at which the within-generator similarity exceeds the median between-generator similarity is the \emph{effective resolution} of the methodology on $G$, which is the budget at which downstream comparisons become defensible. Together, the three measures set the scope of Sec.~\ref{sec:findings}. Per-concept claims (C1, C3) are restricted to discriminative concepts, and cross-model and convergence claims (C2, C4) are reported only at sample budgets above the effective resolution and only over generator subsets that meet the classification-accuracy threshold. Failing any of these measures does not invalidate the methodology; it narrows the generator set, concept set, or sample budget on which claims can be made.

\subsection{Release/Variant Variance Decomposition}
\label{app:variant_decomp}

The variant-invariance ratio of Eq.~\ref{eq:variant_invariance} is computed under the release/variant extension of Eq.~\ref{eq:variance_decomp},
\begin{equation}
    z_{k}\!\left(g_{r,v}(\mathbf{t}, \eta)\right) \;=\; \mu_{k} +
    \alpha_{k,r} + \delta_{k, v \mid r} + \gamma_{k,j(\mathbf{t})} +
    \beta_{k,\mathbf{t}} + \varepsilon_{k,r,v,\mathbf{t},\eta},
    \label{eq:variant_decomp}
\end{equation}
in which the generator effect of Eq.~\ref{eq:variance_decomp} is split into a release component $\alpha_{k,r}$ and a variant-within-release component $\delta_{k, v \mid r}$. We again estimate the variance components with REML, using only releases with $V_{r} \geq 2$.

\subsection{Quantitative Validation of Prompt Style-Neutrality}
\label{app:style_neutrality}

Sec.~\ref{subsec:prompt_dist} enforces style neutrality with a lexicon filter, which guarantees that prompts contain no style \emph{tokens} but not that they carry no style \emph{signal}, since a prompt can imply a visual genre without naming one. We therefore measure the residual style signal directly in the paper's own CLIP text-embedding space, so the probe reads the prompts through the same representation as the rest of the pipeline.

\paragraph{Probe construction.} We write $64$ style-bearing phrases, eight for each of the lexicon's categories, which are medium (``an oil painting''), technique (``pointillist dots''), movement (``impressionist''), generator style (``trending on ArtStation''), lighting (``cinematic lighting''), camera and lens (``shot on 35mm film, f/1.8 bokeh''), quality (``8k ultra-detailed masterpiece''), and period (``art deco''). We pair them with $64$ content-only templates of the same syntactic shape (e.g., ``a cat sitting on a chair''). The \emph{style axis} is the unit-normalized difference between the two centroids, and we score each prompt by its projection onto it. As a positive control, we use the unfiltered real-user leaderboard prompts, which do contain explicit style terms. We do not use the maximum cosine similarity to any style phrase, since it is dominated by how sentence-like a prompt is and does not separate the two banks (AUROC $0.50$); the projection onto the axis cancels out this shared component.

\begin{table}[t]
    \centering
    \small
    \caption{\textbf{Quantitative validation of prompt style-neutrality.} We project every prompt onto a style axis in the CLIP text-embedding space of the paper's own ViT-bigG/14 backbone, defined as the unit-normalized difference between the centroid of $64$ style-bearing phrases spanning all lexicon categories (medium, technique, movement, generator style, lighting, camera/lens, quality, period) and the centroid of $64$ syntactically matched content-only templates. The styled control is the unfiltered real-user leaderboard prompts, which do carry explicit style terms. \emph{flagged} is the share of prompts exceeding a threshold that $95\%$ of styled prompts clear.}
    \label{tab:style_neutrality}
    \begin{tabular}{lrrcr}
    \toprule
    \textbf{prompt group} & \textbf{$n$} & \makecell{\textbf{mean}\\\textbf{projection}} & \textbf{AUROC} & \textbf{flagged} \\
    \midrule
    styled control (leaderboard) & 80 & $+0.052$ & --- & --- \\
    \midrule
    \emph{objects}  & 80 & $-0.213$ & 0.990 & 1/80 \\
    \emph{people}   & 80 & $-0.223$ & 0.996 & 2/80 \\
    \emph{scenes}   & 80 & $-0.200$ & 0.988 & 4/80 \\
    \emph{abstract} & 80 & $+0.029$ & 0.601 & 80/80 \\
    \midrule
    non-abstract pooled & 240 & $-0.212$ & \textbf{0.991} & \textbf{$2.9\%$} \\
    full bank           & 320 & $-0.152$ & 0.894 & $27.2\%$ \\
    \bottomrule
    \end{tabular}
\end{table}

\paragraph{Result.} The probe effectively acts as a style detector, and it finds very little style in the filtered bank (Tab.~\ref{tab:style_neutrality}). It separates our prompts from the styled control at AUROC $0.894$ overall (Cohen's $d = 1.83$), and at $0.991$ once we set the \emph{abstract} category aside. At a threshold that catches $95\%$ of styled prompts, the detector flags only $2.9\%$ ($7/240$) of our non-abstract prompts, and even the highest-scoring of those (``a crowded subway car'') scores far below the median styled prompt.

\paragraph{Abstract prompts are the exception.} The detector flags all $80$ abstract prompts because of content--style entanglement. An abstract geometric description is partly a style in itself, so ``concentric squares within squares'' is close to ``a cubist artwork,'' and ``scattered short lines in many directions'' is close to ``drawn with fine cross-hatching.'' None of the flagged prompts contains style, quality, camera, or artist vocabulary, which rules out leakage through the lexicon. Decomposing the projection by lexicon category supports this explanation. The abstract subset loads on the \emph{movement} ($+0.122$) and \emph{technique} ($+0.049$) axes and is \emph{negative} on lighting ($-0.027$), quality ($-0.016$), and medium ($-0.009$), so there is no residual photographic or rendering bias, only an association between geometry and art movements. We list this as a limitation (Sec.~\ref{sec:limitations}) and control for it by reporting every reference and convergence result separately within each content category (App.~\ref{app:add_find_category}). Two caveats apply to the probe. First, the leaderboard control differs from our bank in content and length as well as style, so the AUROC at the level of the bank is an upper bound on pure style separation. Second, the flagging threshold is conservative.

\subsection{Seed Variance of the Population Profile}
\label{app:seed_variance}

The instantiation of Sec.~\ref{sec:findings} draws $R = 1$ image per (prompt, generator) pair for the API-routed roster, and the pre-registered stability check on that choice is the split-half test of Sec.~\ref{subsec:identifiability}. Since individual images do vary substantially with the noise seed, we also measure seed sensitivity directly on the open-weight subset, where seeds are controllable. We regenerate the full $588$-prompt bank at four new seeds for each of \texttt{sd15}, \texttt{sdxl\_base}, \texttt{sd35\_medium}, and \texttt{flux1\_schnell} ($9{,}408$ additional images) and decompose them through the unchanged pipeline.

\begin{table}[t]
    \centering
    \small
    \caption{\textbf{Seed variance of the population profile.} The full $588$-prompt bank regenerated at four fresh noise seeds for each of the four open-weight generators in the roster ($9{,}408$ images), decomposed identically. \emph{seed cosine} is the minimum and mean cosine similarity between the profiles of any two seeds of the same generator; \emph{seed distance} is the corresponding cosine distance; \emph{top-20 overlap} is the agreement of the twenty highest-activating concepts. For scale, the closest pair of \emph{distinct} generators in the roster has a distance of $0.0068$ and the mean between-generator distance is $0.0492$.}
    \label{tab:seed_variance}
    \begin{tabular}{lcccc}
    \toprule
    \textbf{generator} & \makecell{\textbf{seed cosine}\\\textbf{(min)}} & \makecell{\textbf{seed cosine}\\\textbf{(mean)}} & \makecell{\textbf{seed}\\\textbf{distance}} & \makecell{\textbf{top-20}\\\textbf{overlap}} \\
    \midrule
    \texttt{sd15}          & 0.99886 & 0.99893 & 0.00107 & $92.5\%$ \\
    \texttt{sdxl\_base}    & 0.99916 & 0.99928 & 0.00072 & $91.7\%$ \\
    \texttt{sd35\_medium}  & 0.99927 & 0.99936 & 0.00064 & $90.8\%$ \\
    \texttt{flux1\_schnell}& 0.99914 & 0.99929 & 0.00071 & $89.2\%$ \\
    \bottomrule
    \end{tabular}
\end{table}

Profiles of the same generator at different seeds agree at a cosine similarity of $\geq 0.9989$ for every seed pair and every model, and their top-$20$ concept lists overlap by $89$--$93\%$ (Tab.~\ref{tab:seed_variance}). The resulting within-generator distance ($0.0006$--$0.0011$) is an order of magnitude smaller than the distance between the \emph{closest} pair of distinct generators in the roster ($0.0068$) and roughly $60\times$ smaller than the mean between-generator distance ($0.0492$). At the population level, seed noise is thus negligible compared to the differences reported in Sec.~\ref{sec:findings}. Individual images do vary across seeds, which is why our unit of analysis is the population profile $\bar{\mathbf{z}}_{g}(\mathcal{P})$. Nonetheless, we recommend $R \geq 2$ for future instantiations wherever the provider exposes seed control.

\subsection{Supported Claims, Assumptions, Scope, and Re-instantiation}
\label{app:claims}

A methodology of this form supports a limited set of claims; we list them explicitly to prevent over-interpretation.

\paragraph{Supported claims.} \textit{LatentAesthetic} supports five types of claims. \textbf{(C1)} Generator $g$'s default-aesthetic profile differs from reference $\mathcal{R}_{\ell}$ on concept $k$, with effect size $\tilde{\Delta}_{g,k}^{(\ell)}$ and FDR-corrected significance. \textbf{(C2)} Generators $g_{1}$ and $g_{2}$ are aesthetically more similar to each other than either is to $g_{3}$, in the sense of the cosine geometry of $\bar{\mathbf{z}}$ under $\mathcal{P}$. \textbf{(C3)} Within lineage $g_{0} \prec \cdots \prec g_{T}$, concept $k$ has drifted at rate $\beta_{1,k}$ between releases. \textbf{(C4)} Across distinct families, contemporaneous releases have grown more (or less) similar over time, in the convergence sense above. \textbf{(C5)} Within release $r$, variants $g_{r,v}$ and $g_{r,v'}$ have (or lack) FDR-significant per-concept differences, and the variant-invariance ratio $\nu_{k}$ summarizes how much of the within-family aesthetic variance is fixed at the release level and how much is introduced by variant-level choices. In each case, the claim is conditional on $\mathcal{P}$ and on the SAE basis $\mathbf{W}$, both of which we release as part of the methodology and which can be substituted in extensions.

\paragraph{Assumptions.} The methodology rests on three assumptions, and violating any of them limits its scope. The first is the \emph{style-neutrality of $\mathcal{P}$}. Any residual stylistic signal in the prompt vocabulary attributes to $\mathcal{P}$ what should be attributed to $g$. Lexicon filtering minimizes but does not eliminate this, and we report leave-one-category-out robustness checks alongside the main results. The second is the \emph{coverage of $\mathbf{W}$ and $\mathcal{A}$}. Regions of CLIP space outside the SAE's high-magnitude basis are not addressed, and a concept missing from the aesthetic vocabulary $\mathcal{A}$ cannot be tested. The art-leaning training mixture (Sec.~\ref{subsec:training_overview}) and the autointerpretability filter (Sec.~\ref{subsec:dictionary}) allocate this coverage to stylistic regularities, but together they do not guarantee coverage of every aesthetic axis a domain expert might think of. This coverage ceiling is the main limitation of our approach; we discuss it in Sec.~\ref{sec:limitations} and test it empirically under two alternative encoders in App.~\ref{app:encoder_mixture}. The third is \emph{generator identifiability}, meaning that $\bar{\mathbf{z}}_{g}(\mathcal{P})$ is stable and generator-specific enough to be a meaningful target of estimation. We do not assume this; Sec.~\ref{subsec:identifiability} and App.~\ref{app:identifiability} test it explicitly with variance decomposition, per-image classification, and profile stability under resampling, and we condition the set of supported claims on the results.

\paragraph{Out-of-scope claims.} The methodology does \emph{not} support claims about whether a generator's aesthetic is ``good'' or ``preferred,'' since no human judgment is involved. It also does not support claims about the causal mechanism behind an observed profile (whether it originates in training data, RLHF and preference tuning, sampler defaults, or architectural priors), claims about a generator's behavior under stylistically instructed prompts (the prompt distribution is content-only by construction), or claims about per-image generation quality (the unit of analysis is the population profile). We separate these from the supported claims to keep the findings of Sec.~\ref{sec:findings} interpretable in the narrowest sense the methodology permits.

\paragraph{Re-instantiation.} The methodology is parameterized by the tuple $(\mathcal{P}, \{\mathcal{R}_{\ell}\}_{\ell=1}^{L}, G, R, \alpha)$, with the SAE basis $\mathbf{W}$ and the aesthetic vocabulary $\mathcal{A}$ supplied by \textit{LouvreSAE}. Each component is documented and replaceable. Extending the analysis to a new generator only requires adding it to $G$ and re-running the pipeline with the released artifacts, and extending it to a new content category only requires adding to $\{\mathcal{T}_{j}\}$ with a corresponding mixture weight. We expect future model releases to call for periodic re-instantiation. The SAE basis itself only needs to be updated if new aesthetic regimes emerge that the existing $\mathbf{W}$ does not cover, which we recommend monitoring through the reconstruction $R^{2}$ and dead-feature fraction on each new generator pool.

\newpage
\section{Demonstrative \textit{LatentAesthetic} Instantiation}
\label{app:instant}

\subsection{Included Generators}
\label{app:instant_generators}

The roster contains $|G|=26$ T2I releases from seven model families, released between April 2022 and August 2025, plus a single distillation variant (\texttt{sd15\_lcm}) that we only use for the within-release variant-invariance analysis of Sec.~\ref{subsec:findings_q2}. Below, we list the roster grouped by family. The release dates and the provider each generator was queried through (\texttt{fal.ai}, OpenAI's \texttt{images.generate} endpoint, or APIFRAME for Midjourney) are documented in the open-source registry.

\paragraph{Stable Diffusion family~\citep{rombach2022high, podell2023sdxl, esser2024scaling}.} This is the longest-running open lineage in the roster, which spans the latent-diffusion (\texttt{sd15}), SDXL (\texttt{sdxl\_base}), and rectified-flow MMDiT (\texttt{sd3\_medium}, \texttt{sd35\_medium}, \texttt{sd35\_large}) regimes. We also include the \texttt{sd15\_lcm} distillation~\citep{luo2023latent} of \texttt{sd15} as a fourth distillation/sampler-level variant pair in the within-release analysis.

\paragraph{Flux family~\citep{fluxlabs2024}.} This is the rectified-flow line from Black Forest Labs, which includes both open-weight and API-only models. \texttt{flux1\_dev} and \texttt{flux1\_schnell} are capacity/distillation siblings from the 1.0 release, and \texttt{flux1\_pro} and \texttt{flux1\_ultra} are the API-only sampler-preset pair from the 1.1 release.

\paragraph{Midjourney~\citep{midjourney2025}.} Midjourney is closed-source and has no public technical report. We include its three contemporary releases (\texttt{midjourney\_v6}, \texttt{midjourney\_v6\_1}, \texttt{midjourney\_v7}), which we query through APIFRAME in the \texttt{fast} process mode with a square aspect ratio and the default style and quality flags.

\paragraph{DALL-E and GPT-Image (OpenAI)~\citep{ramesh2022hierarchical, betker2023improving, openai2025gptimage}.} We query \texttt{dall\_e\_2} (the original CLIP-latents diffusion prior) and \texttt{dall\_e\_3} (its recaptioned successor) through OpenAI's legacy \texttt{images.generate} endpoint. \texttt{gpt\_image\_1} is OpenAI's native image model of the GPT-4o class, which we query through the same endpoint at the \texttt{high} quality setting.

\paragraph{Imagen and Nano Banana (Google)~\citep{baldridge2024imagen3, google2025imagen4, google2025nanobanana}.} \texttt{imagen\_3} and \texttt{imagen\_4} are the two latest Imagen releases. \texttt{nanobanana} is Google's Gemini-based image generator (Nano Banana), which we treat as a separate family because its architecture differs from the Imagen line and it is served through a separate API.

\paragraph{Ideogram~\citep{ideogram2024}.} We include the two contemporary releases of Ideogram's typography-aware T2I model, \texttt{ideogram\_v2} (2024/08) and \texttt{ideogram\_v3} (2025/03). Like Midjourney, Ideogram is closed-source and has no public technical report.

\paragraph{Other single-release generators.} This group includes \texttt{recraft\_v3}~\citep{recraft2024}, the design-oriented model from Recraft; \texttt{hidream\_full}~\citep{cai2025hidream}, the sparse-DiT open-weight model from HiDream; \texttt{qwen\_image}~\citep{wu2025qwenimage}, Alibaba's Qwen-Image; \texttt{lumina\_v2}~\citep{qin2025lumina}, Shanghai AI Lab's Lumina-Image-2; \texttt{aurav2}~\citep{auraflow2024}, the open-source rectified-flow AuraFlow~2 model; and \texttt{omnigen\_v1}~\citep{xiao2025omnigen}, the unified-task generator from BAAI. We treat each of these as its own family, since none has shipped a second release within our time window, and pool them only at the cohort level.

\paragraph{Notes on coverage.} We excluded a handful of expected releases after pilot runs. These are SD~2.x (no fal.ai endpoint, and widely considered a regression by the open-weight community), Playground~v3 and Kandinsky~3 (delisted from fal.ai), Seedream~v4 (only an image-edit endpoint was hosted, with no pure T2I variant available at the time of generation), Flux~2-pro (provider-side timeouts on every job), and \texttt{midjourney\_v1}--\texttt{v5.2} (rejected at generation time by the upstream Midjourney runner). The legacy Midjourney releases are documented in the registry and can be re-instantiated with other providers.

\subsection{Reference Grounding}
\label{app:instant_reference}

The reference panel that grounds the absolute concept activations in Sec.~\ref{subsec:reference_grounding} is made up of four real-image distributions, which we chose together to span the visual space in which we interpret T2I generators. We sample each subset with a fixed seed and freeze it for the lifetime of the instantiation, so the per-concept reference profiles $\bar{z}_{\mathcal{R}_{\ell},k}$ in Eq.~\ref{eq:reference_profile} can be reproduced exactly. We use four distributions because no single corpus covers lifestyle photography, art-historical imagery, photojournalism, and the long tail of internet imagery at once. Additionally, the reference-grounding findings of Sec.~\ref{subsec:findings_q4} are only meaningful against a panel that includes references that generators are \emph{not} pulling toward.

\paragraph{\texttt{Unsplash}~\citep{unsplash2020lite}.} We use the Unsplash Lite Dataset (${\sim}25$K images, downloaded from the official mirror at \url{https://unsplash.com/data/lite/latest}). Stylistically, it is the most representative single source of contemporary high-end \emph{lifestyle and editorial photography}. Its images are contributor-curated, soft-lit studio and outdoor shots with shallow depth of field, which favor pleasing composition and color over documentary content. It is also the visual genre that most contemporary T2I generators default to, so it serves as the main photographic anchor for the ``photographic, not artistic'' finding of Sec.~\ref{subsec:findings_q4}.

\paragraph{\texttt{datacomp}~\citep{gadre2023datacomp}.} We stream a sample from DataComp-1B (\texttt{mlfoundations/datacomp\_1b} on HuggingFace), filtered to English captions and an aesthetic-score threshold of $4.5$ and capped at ${\sim}5$K images. Where Unsplash represents curated photography, DataComp is closer to a \emph{snapshot of the open web}. It is the same kind of large-scale image-text pool that contemporary CLIP-aligned generators are trained on, so it captures the long tail of internet imagery (e.g., product shots, screenshots, illustrations, stock photography, low-effort uploads, and casual photography, all mixed together). We include it as a heterogeneous baseline and as a sanity check that a generator's default aesthetic does not simply collapse onto its training distribution.

\paragraph{\texttt{wikiart}~\citep{karayev2013recognizing}.} We draw a stratified sample from the \texttt{huggan/wikiart} HuggingFace mirror, balanced across eight art-historical periods (Renaissance, Baroque/Rococo, Romanticism, Impressionism, early Modernism, avant-garde Modernism, Contemporary, and non-Western/miscellaneous). This is the \emph{purely stylized/artistic} pole of the panel, since every image is a photograph of a painting or print, with no contemporary photography, product imagery, or vernacular content. WikiArt anchors the art-historical end of the (\texttt{Unsplash}, \texttt{wikiart}) reference axis used in Sec.~\ref{subsec:findings_q4} and answers the question ``how far is generator $g$'s default aesthetic from canonical fine-art imagery?'' The ${\sim}0.20$ cosine gap that separates every generator from this distribution is the largest reference-relative gap in the panel.

\paragraph{\texttt{photojournalism}~\citep{wikimediacommons}.} We collect Wikimedia Commons' \emph{Featured pictures} category through the Commons API, with license tags, capped at ${\sim}3$K images. This is the \emph{documentary photography} pole of the panel, which contains editorially vetted but un-aestheticized news, nature, civic, and reportage imagery, often with cluttered backgrounds, unflattering light, and the candid framing that contemporary lifestyle photography avoids. We include photojournalism alongside Unsplash because both are ``photography'' yet stylistically distinct, and a generator closest to photojournalism would indicate a different photographic default than the curated stock look that most of the roster shares.

\paragraph{Expanded panel with uncurated photography.} Since \texttt{Unsplash} is itself curated, aestheticized photography, one might ask whether ``closer to photography than to art'' is a statement about photography or about curation. To separate the two, we extended the panel with two uncurated photographic distributions and re-scored every generator under the unchanged \textit{LouvreSAE} basis. The first, \texttt{flickr}, contains $10$K CC-licensed Flickr uploads from 2020--2025, sampled evenly across upload months with no aesthetic, popularity, or curation filter. The second, \texttt{coco}, contains $5$K images from COCO \texttt{val2017}~\citep{lin2014microsoft}, which are ordinary consumer photographs collected for object coverage, often with cluttered scenes and casual framing. The finding of Sec.~\ref{subsec:findings_q4} holds (Tab.~\ref{tab:reference_panel_expanded}). \texttt{wikiart} remains the farthest reference for every generator in the roster, both uncurated pools score far above it (\texttt{flickr} mean $0.907$ and \texttt{coco} mean $0.844$, compared to $0.712$ for \texttt{wikiart}), and the closest reference remains photographic for every generator. The gap between the best photographic reference and the art reference is ${\sim}0.21$ on average and never falls below $0.15$, so it does not depend on curation. However, the panel composition does affect the ranking \emph{among} photographic references, as generators are closer to curated photography (\texttt{Unsplash}, mean $0.920$) than to the uncurated snapshots. This is why we document the panel as a swappable component of the methodology.

\begin{table}[t]
    \centering
    \small
    \caption{\textbf{Expanded reference panel.} The panel of Sec.~\ref{subsec:reference_grounding} extended with two uncurated photographic distributions, \texttt{flickr} ($10$K CC-licensed Flickr uploads from 2020--2025, sampled evenly across upload months with no aesthetic, popularity, or curation filter) and \texttt{coco} ($5$K images from COCO \texttt{val2017}~\citep{lin2014microsoft}), and re-scored under the unchanged \textit{LouvreSAE} basis over the $26$ roster generators. Each statistic is taken over generators and refers to the cosine similarity between $\bar{\mathbf{z}}_{g}(\mathcal{P})$ and each reference profile.}
    \label{tab:reference_panel_expanded}
    \begin{tabular}{llrrr}
    \toprule
    \textbf{reference} & \textbf{register} & \textbf{mean} & \textbf{min} & \textbf{max} \\
    \midrule
    \texttt{Unsplash}        & curated lifestyle/editorial photography & 0.920 & 0.894 & 0.933 \\
    \texttt{flickr}          & uncurated consumer photography          & 0.907 & 0.868 & 0.938 \\
    \texttt{photojournalism} & documentary photography                 & 0.901 & 0.863 & 0.930 \\
    \texttt{coco}            & object-coverage consumer photography    & 0.844 & 0.802 & 0.876 \\
    \texttt{datacomp}        & open-web image--text pool               & 0.827 & 0.757 & 0.924 \\
    \midrule
    \texttt{wikiart}         & art-historical imagery                  & 0.712 & 0.657 & 0.743 \\
    \bottomrule
    \end{tabular}
\end{table}

Overall, the panel ranges from heavily curated photography (\texttt{Unsplash}) through documentary photography (\texttt{photojournalism}) and the broad internet (\texttt{datacomp}) to canonical fine art (\texttt{wikiart}), which gives the reference-relative deviations in Eq.~\ref{eq:relative_deviation} a meaningful axis along which to place generators. The panel is not meant to be canonical. Any downstream user can substitute other references through the modular interface described in App.~\ref{app:latentaesthetic}, and we expect that instantiations specific to a locale, vertical, or genre will be needed to ground generator profiles in the populations they serve.

\newpage
\subsection{Prompt Examples}
\begin{table*}[h]
    \centering
    \renewcommand{\arraystretch}{1.15}
    \setlength{\tabcolsep}{6pt}
    \footnotesize
    \begin{tabular}{p{0.96\textwidth}}
        \toprule
        \textbf{Prompt Text} \\
        \midrule
        \multicolumn{1}{l}{\textbf{uncategorized} \quad \textit{(188 prompts in roster)}} \\
        \midrule
        irregular polygons arranged in a cluster \\
        several non-uniform polygons collected into a cluster \\
        a dense cluster of short vertical lines \\
        a single curved form dividing a flat plane \\
        overlapping squares in shades of red and orange \\
        \midrule
        \multicolumn{1}{l}{\textbf{abstract} \quad \textit{(80 prompts in roster)}} \\
        \midrule
        intersecting lines forming a grid pattern \\
        concentric squares within squares \\
        scattered dots of varying sizes \\
        diagonal stripes in alternating widths \\
        overlapping rectangles of different proportions \\
        \midrule
        \multicolumn{1}{l}{\textbf{objects} \quad \textit{(80 prompts in roster)}} \\
        \midrule
        a clay pot on a stone surface \\
        a bicycle leaning against a fence \\
        three oranges in a ceramic bowl \\
        an old key on a wooden table \\
        a candle in a glass holder \\
        \midrule
        \multicolumn{1}{l}{\textbf{people} \quad \textit{(80 prompts in roster)}} \\
        \midrule
        a woman reading a letter by a window \\
        an elderly man sitting on a park bench \\
        two teenagers sharing an umbrella in the rain \\
        a child blowing out candles on a birthday cake \\
        a man carrying a heavy box up some stairs \\
        \midrule
        \multicolumn{1}{l}{\textbf{scenes} \quad \textit{(80 prompts in roster)}} \\
        \midrule
        a crowded train station at midday \\
        two children playing near a fountain \\
        an empty classroom with open windows \\
        a market stall with vegetables and fruit \\
        a narrow street between tall buildings \\
        \midrule
        \multicolumn{1}{l}{\textbf{Leaderboard} \quad \textit{(80 prompts in roster)}} \\
        \midrule
        Bunny in tulips Easter painting cute pastel \\
        A 3d model of a funko-pop of a green alien \\
        A beautiful woman standing in a dystopian city \\
        a tennis racquet strung with cheese strings \\
        Copper and chrome humanoid robot, head shaped like an acorn. \\
        \bottomrule
    \end{tabular}
    \caption{\textbf{Prompt Examples from the Demonstrative \textit{LatentAesthetic} Instantiation.} A representative slice of the prompt roster used to elicit each generator's default aesthetic profile, grouped by content category. The Leaderboard block lists curated examples from the real-user leaderboard subset; remaining blocks list examples from the curated neutral elicitation set.}
    \label{tab:appendix_prompt_samples}
\end{table*}

\newpage
\subsection{Generated Image Examples}
\nopagebreak
\begingroup
\centering
\renewcommand{\arraystretch}{1.05}
\setlength{\tabcolsep}{2.5pt}
\footnotesize
\begin{tabular}{>{\raggedright\arraybackslash}p{1.7cm} >{\centering\arraybackslash}m{1.55cm} >{\centering\arraybackslash}m{1.55cm} >{\centering\arraybackslash}m{1.55cm} >{\centering\arraybackslash}m{1.55cm} >{\centering\arraybackslash}m{1.55cm} >{\centering\arraybackslash}m{1.55cm} >{\centering\arraybackslash}m{1.55cm}}
        \toprule
        \textbf{Prompt} & \rotatebox[origin=l]{60}{\footnotesize \texttt{aurav2}} & \rotatebox[origin=l]{60}{\footnotesize \texttt{flux1\_dev}} & \rotatebox[origin=l]{60}{\footnotesize \texttt{flux1\_pro}} & \rotatebox[origin=l]{60}{\footnotesize \texttt{flux1\_schnell}} & \rotatebox[origin=l]{60}{\footnotesize \texttt{flux1\_ultra}} & \rotatebox[origin=l]{60}{\footnotesize \texttt{hidream\_full}} & \rotatebox[origin=l]{60}{\footnotesize \texttt{lumina\_v2}} \\
        \midrule
        \parbox{1.7cm}{\footnotesize \itshape Glory of the sun. Amazing illustration} & \includegraphics[width=1.55cm,height=1.55cm]{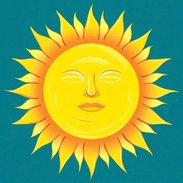} & \includegraphics[width=1.55cm,height=1.55cm]{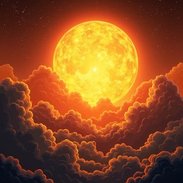} & \includegraphics[width=1.55cm,height=1.55cm]{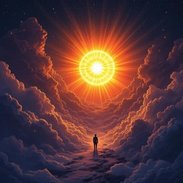} & \includegraphics[width=1.55cm,height=1.55cm]{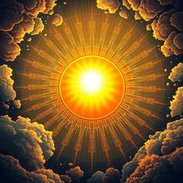} & \includegraphics[width=1.55cm,height=1.55cm]{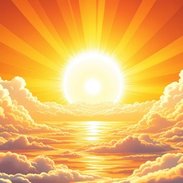} & \includegraphics[width=1.55cm,height=1.55cm]{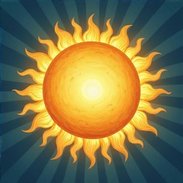} & \includegraphics[width=1.55cm,height=1.55cm]{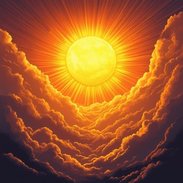} \\[0.15cm]
        \parbox{1.7cm}{\footnotesize \itshape Old fashioned cocktail, professional photo} & \includegraphics[width=1.55cm,height=1.55cm]{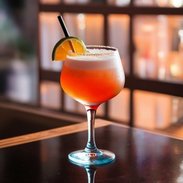} & \includegraphics[width=1.55cm,height=1.55cm]{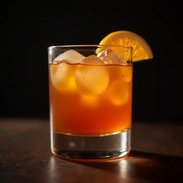} & \includegraphics[width=1.55cm,height=1.55cm]{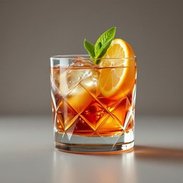} & \includegraphics[width=1.55cm,height=1.55cm]{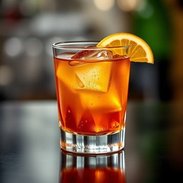} & \includegraphics[width=1.55cm,height=1.55cm]{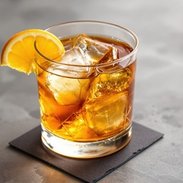} & \includegraphics[width=1.55cm,height=1.55cm]{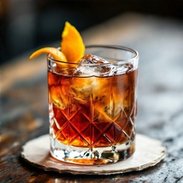} & \includegraphics[width=1.55cm,height=1.55cm]{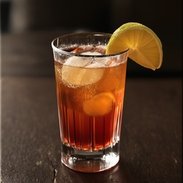} \\[0.15cm]
        \parbox{1.7cm}{\footnotesize \itshape irregular polygons arranged in a cluster} & \includegraphics[width=1.55cm,height=1.55cm]{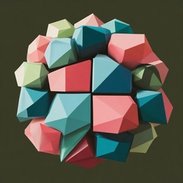} & \includegraphics[width=1.55cm,height=1.55cm]{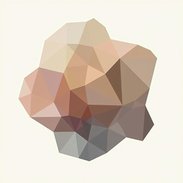} & \includegraphics[width=1.55cm,height=1.55cm]{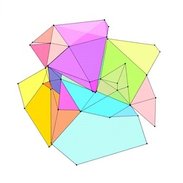} & \includegraphics[width=1.55cm,height=1.55cm]{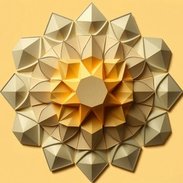} & \includegraphics[width=1.55cm,height=1.55cm]{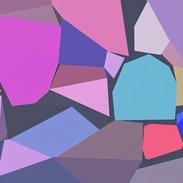} & \includegraphics[width=1.55cm,height=1.55cm]{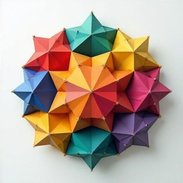} & \includegraphics[width=1.55cm,height=1.55cm]{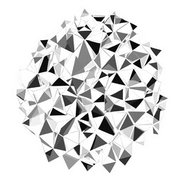} \\[0.15cm]
        \parbox{1.7cm}{\footnotesize \itshape intersecting lines forming a grid pattern} & \includegraphics[width=1.55cm,height=1.55cm]{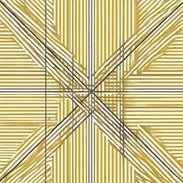} & \includegraphics[width=1.55cm,height=1.55cm]{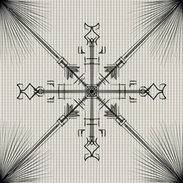} & \includegraphics[width=1.55cm,height=1.55cm]{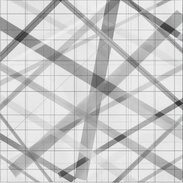} & \includegraphics[width=1.55cm,height=1.55cm]{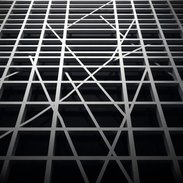} & \includegraphics[width=1.55cm,height=1.55cm]{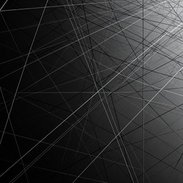} & \includegraphics[width=1.55cm,height=1.55cm]{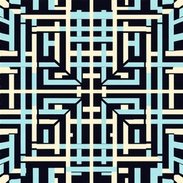} & \includegraphics[width=1.55cm,height=1.55cm]{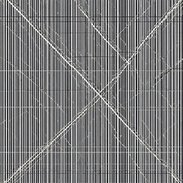} \\[0.15cm]
        \parbox{1.7cm}{\footnotesize \itshape a clay pot on a stone surface} & \includegraphics[width=1.55cm,height=1.55cm]{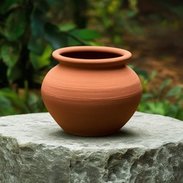} & \includegraphics[width=1.55cm,height=1.55cm]{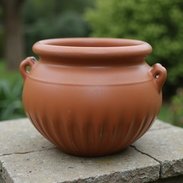} & \includegraphics[width=1.55cm,height=1.55cm]{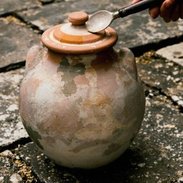} & \includegraphics[width=1.55cm,height=1.55cm]{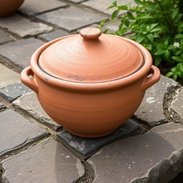} & \includegraphics[width=1.55cm,height=1.55cm]{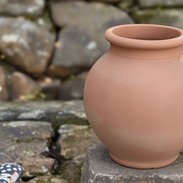} & \includegraphics[width=1.55cm,height=1.55cm]{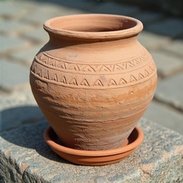} & \includegraphics[width=1.55cm,height=1.55cm]{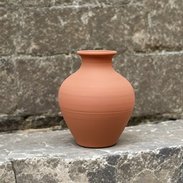} \\[0.15cm]
        \parbox{1.7cm}{\footnotesize \itshape a woman reading a letter by a window} & \includegraphics[width=1.55cm,height=1.55cm]{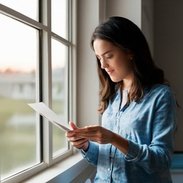} & \includegraphics[width=1.55cm,height=1.55cm]{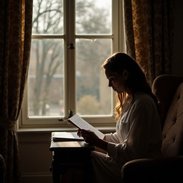} & \includegraphics[width=1.55cm,height=1.55cm]{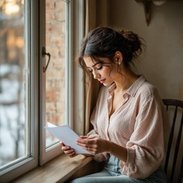} & \includegraphics[width=1.55cm,height=1.55cm]{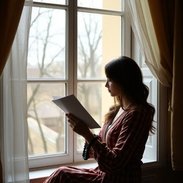} & \includegraphics[width=1.55cm,height=1.55cm]{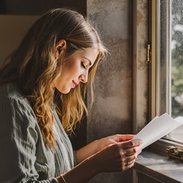} & \includegraphics[width=1.55cm,height=1.55cm]{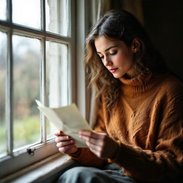} & \includegraphics[width=1.55cm,height=1.55cm]{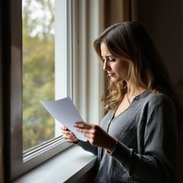} \\[0.15cm]
        \parbox{1.7cm}{\footnotesize \itshape a crowded train station at midday} & \includegraphics[width=1.55cm,height=1.55cm]{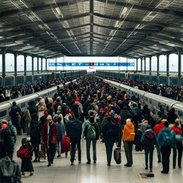} & \includegraphics[width=1.55cm,height=1.55cm]{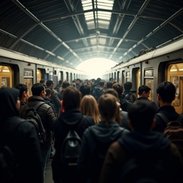} & \includegraphics[width=1.55cm,height=1.55cm]{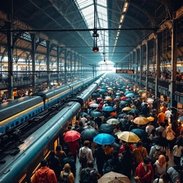} & \includegraphics[width=1.55cm,height=1.55cm]{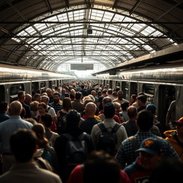} & \includegraphics[width=1.55cm,height=1.55cm]{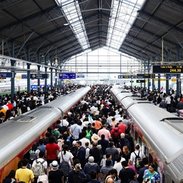} & \includegraphics[width=1.55cm,height=1.55cm]{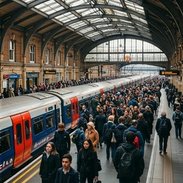} & \includegraphics[width=1.55cm,height=1.55cm]{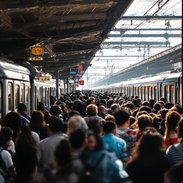} \\[0.15cm]
        \parbox{1.7cm}{\footnotesize \itshape several non-uniform polygons collected into a cluster} & \includegraphics[width=1.55cm,height=1.55cm]{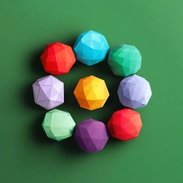} & \includegraphics[width=1.55cm,height=1.55cm]{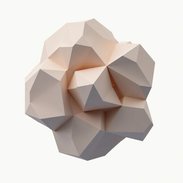} & \includegraphics[width=1.55cm,height=1.55cm]{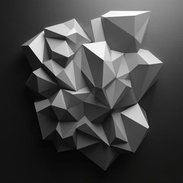} & \includegraphics[width=1.55cm,height=1.55cm]{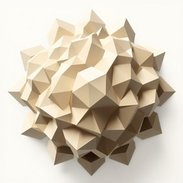} & \includegraphics[width=1.55cm,height=1.55cm]{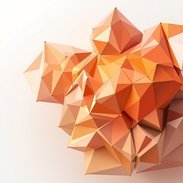} & \includegraphics[width=1.55cm,height=1.55cm]{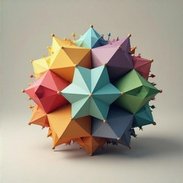} & \includegraphics[width=1.55cm,height=1.55cm]{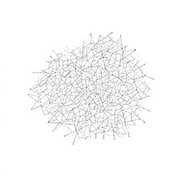} \\[0.15cm]
        \parbox{1.7cm}{\footnotesize \itshape concentric squares within squares} & \includegraphics[width=1.55cm,height=1.55cm]{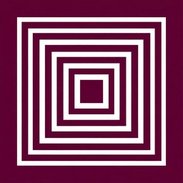} & \includegraphics[width=1.55cm,height=1.55cm]{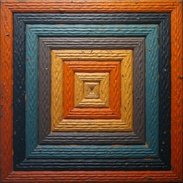} & \includegraphics[width=1.55cm,height=1.55cm]{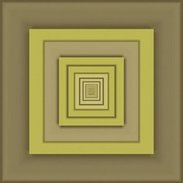} & \includegraphics[width=1.55cm,height=1.55cm]{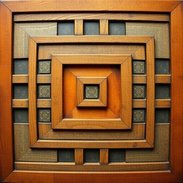} & \includegraphics[width=1.55cm,height=1.55cm]{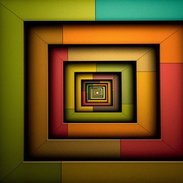} & \includegraphics[width=1.55cm,height=1.55cm]{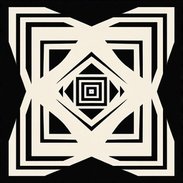} & \includegraphics[width=1.55cm,height=1.55cm]{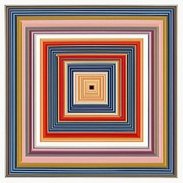} \\[0.15cm]
        \parbox{1.7cm}{\footnotesize \itshape a bicycle leaning against a fence} & \includegraphics[width=1.55cm,height=1.55cm]{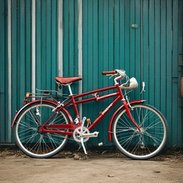} & \includegraphics[width=1.55cm,height=1.55cm]{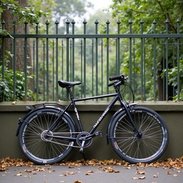} & \includegraphics[width=1.55cm,height=1.55cm]{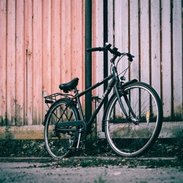} & \includegraphics[width=1.55cm,height=1.55cm]{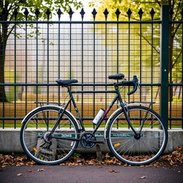} & \includegraphics[width=1.55cm,height=1.55cm]{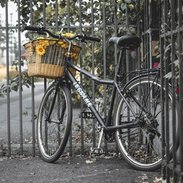} & \includegraphics[width=1.55cm,height=1.55cm]{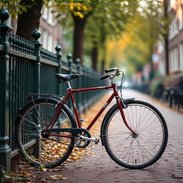} & \includegraphics[width=1.55cm,height=1.55cm]{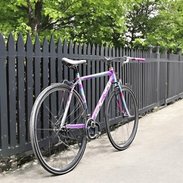} \\[0.15cm]
        \bottomrule
\end{tabular}
\captionof{figure}{\textbf{Generated Image Examples from the Demonstrative \textit{LatentAesthetic} Instantiation (1/4).} Each row is a single prompt drawn from the roster; each column is one working generator. Cells show one sample per generator at the lowest available seed.}
\label{fig:appendix_cross_generator_grid_part_a}
\endgroup

\begin{figure*}[p]
    \centering
    \renewcommand{\arraystretch}{1.05}
    \setlength{\tabcolsep}{2.5pt}
    \footnotesize
    \begin{tabular}{>{\raggedright\arraybackslash}p{1.7cm} >{\centering\arraybackslash}m{1.55cm} >{\centering\arraybackslash}m{1.55cm} >{\centering\arraybackslash}m{1.55cm} >{\centering\arraybackslash}m{1.55cm} >{\centering\arraybackslash}m{1.55cm} >{\centering\arraybackslash}m{1.55cm} >{\centering\arraybackslash}m{1.55cm}}
        \toprule
        \textbf{Prompt} & \rotatebox[origin=l]{60}{\footnotesize \texttt{omnigen\_v1}} & \rotatebox[origin=l]{60}{\footnotesize \texttt{sd35\_large}} & \rotatebox[origin=l]{60}{\footnotesize \texttt{sd35\_medium}} & \rotatebox[origin=l]{60}{\footnotesize \texttt{sd3\_medium}} & \rotatebox[origin=l]{60}{\footnotesize \texttt{sdxl\_base}} & \rotatebox[origin=l]{60}{\footnotesize \texttt{sd15}} & \rotatebox[origin=l]{60}{\footnotesize \texttt{recraft\_v3}} \\
        \midrule
        \parbox{1.7cm}{\footnotesize \itshape Glory of the sun. Amazing illustration} & \includegraphics[width=1.55cm,height=1.55cm]{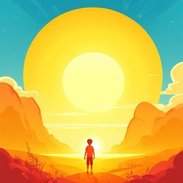} & \includegraphics[width=1.55cm,height=1.55cm]{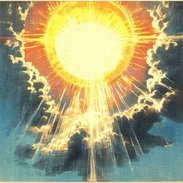} & \includegraphics[width=1.55cm,height=1.55cm]{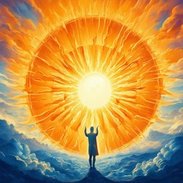} & \includegraphics[width=1.55cm,height=1.55cm]{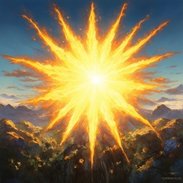} & \includegraphics[width=1.55cm,height=1.55cm]{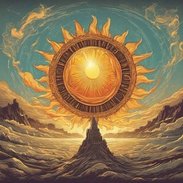} & \includegraphics[width=1.55cm,height=1.55cm]{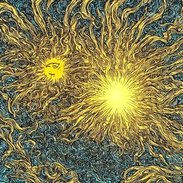} & \includegraphics[width=1.55cm,height=1.55cm]{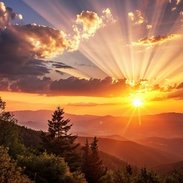} \\[0.15cm]
        \parbox{1.7cm}{\footnotesize \itshape Old fashioned cocktail, professional photo} & \includegraphics[width=1.55cm,height=1.55cm]{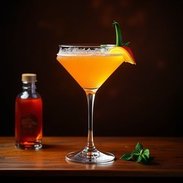} & \includegraphics[width=1.55cm,height=1.55cm]{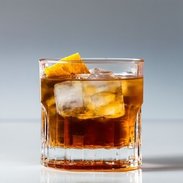} & \includegraphics[width=1.55cm,height=1.55cm]{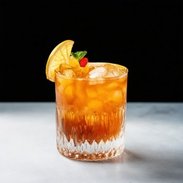} & \includegraphics[width=1.55cm,height=1.55cm]{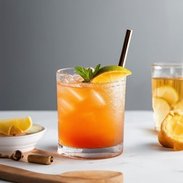} & \includegraphics[width=1.55cm,height=1.55cm]{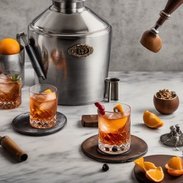} & \includegraphics[width=1.55cm,height=1.55cm]{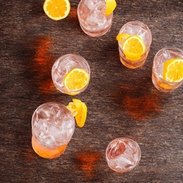} & \includegraphics[width=1.55cm,height=1.55cm]{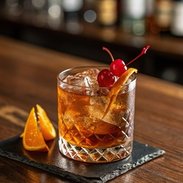} \\[0.15cm]
        \parbox{1.7cm}{\footnotesize \itshape irregular polygons arranged in a cluster} & \includegraphics[width=1.55cm,height=1.55cm]{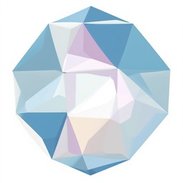} & \includegraphics[width=1.55cm,height=1.55cm]{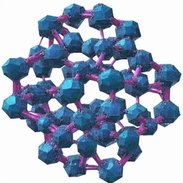} & \includegraphics[width=1.55cm,height=1.55cm]{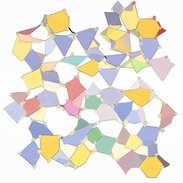} & \includegraphics[width=1.55cm,height=1.55cm]{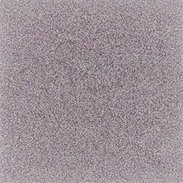} & \includegraphics[width=1.55cm,height=1.55cm]{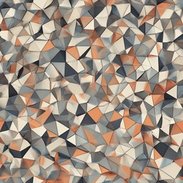} & \includegraphics[width=1.55cm,height=1.55cm]{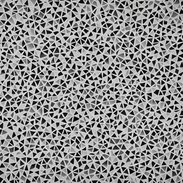} & \includegraphics[width=1.55cm,height=1.55cm]{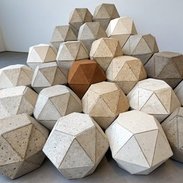} \\[0.15cm]
        \parbox{1.7cm}{\footnotesize \itshape intersecting lines forming a grid pattern} & \includegraphics[width=1.55cm,height=1.55cm]{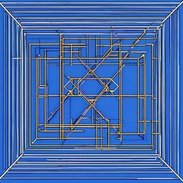} & \includegraphics[width=1.55cm,height=1.55cm]{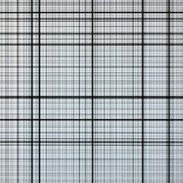} & \includegraphics[width=1.55cm,height=1.55cm]{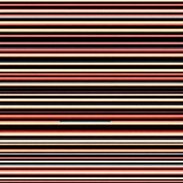} & \includegraphics[width=1.55cm,height=1.55cm]{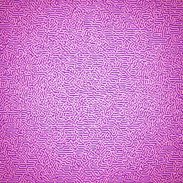} & \includegraphics[width=1.55cm,height=1.55cm]{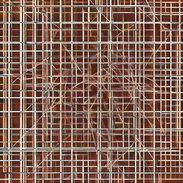} & \includegraphics[width=1.55cm,height=1.55cm]{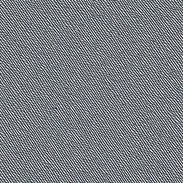} & \includegraphics[width=1.55cm,height=1.55cm]{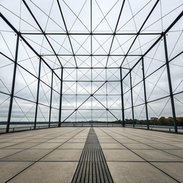} \\[0.15cm]
        \parbox{1.7cm}{\footnotesize \itshape a clay pot on a stone surface} & \includegraphics[width=1.55cm,height=1.55cm]{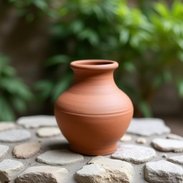} & \includegraphics[width=1.55cm,height=1.55cm]{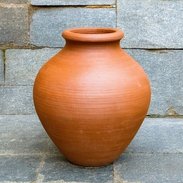} & \includegraphics[width=1.55cm,height=1.55cm]{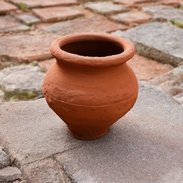} & \includegraphics[width=1.55cm,height=1.55cm]{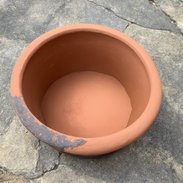} & \includegraphics[width=1.55cm,height=1.55cm]{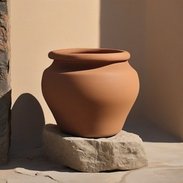} & \includegraphics[width=1.55cm,height=1.55cm]{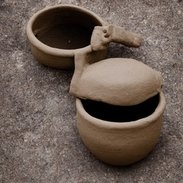} & \includegraphics[width=1.55cm,height=1.55cm]{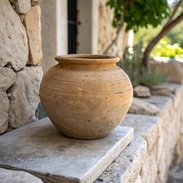} \\[0.15cm]
        \parbox{1.7cm}{\footnotesize \itshape a woman reading a letter by a window} & \includegraphics[width=1.55cm,height=1.55cm]{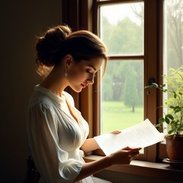} & \includegraphics[width=1.55cm,height=1.55cm]{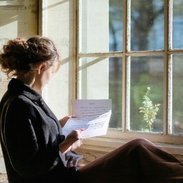} & \includegraphics[width=1.55cm,height=1.55cm]{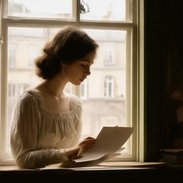} & \includegraphics[width=1.55cm,height=1.55cm]{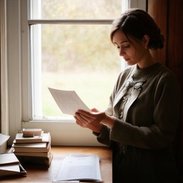} & \includegraphics[width=1.55cm,height=1.55cm]{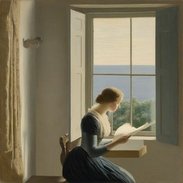} & \includegraphics[width=1.55cm,height=1.55cm]{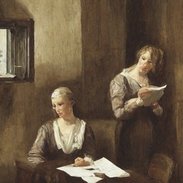} & \includegraphics[width=1.55cm,height=1.55cm]{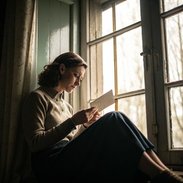} \\[0.15cm]
        \parbox{1.7cm}{\footnotesize \itshape a crowded train station at midday} & \includegraphics[width=1.55cm,height=1.55cm]{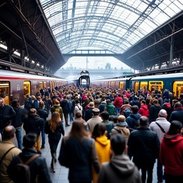} & \includegraphics[width=1.55cm,height=1.55cm]{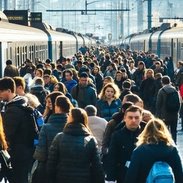} & \includegraphics[width=1.55cm,height=1.55cm]{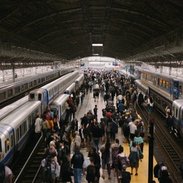} & \includegraphics[width=1.55cm,height=1.55cm]{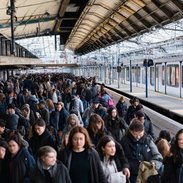} & \includegraphics[width=1.55cm,height=1.55cm]{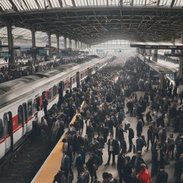} & \includegraphics[width=1.55cm,height=1.55cm]{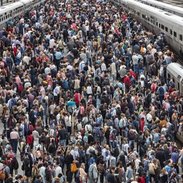} & \includegraphics[width=1.55cm,height=1.55cm]{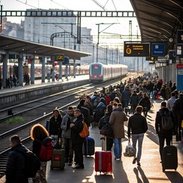} \\[0.15cm]
        \parbox{1.7cm}{\footnotesize \itshape several non-uniform polygons collected into a cluster} & \includegraphics[width=1.55cm,height=1.55cm]{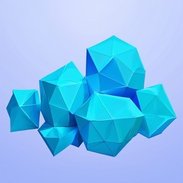} & \includegraphics[width=1.55cm,height=1.55cm]{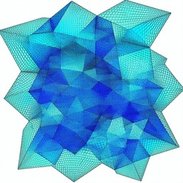} & \includegraphics[width=1.55cm,height=1.55cm]{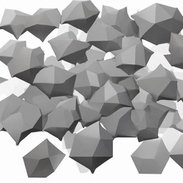} & \includegraphics[width=1.55cm,height=1.55cm]{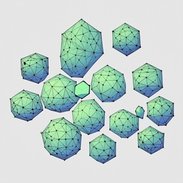} & \includegraphics[width=1.55cm,height=1.55cm]{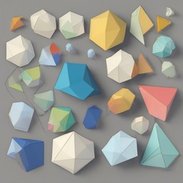} & \includegraphics[width=1.55cm,height=1.55cm]{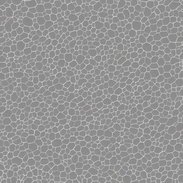} & \includegraphics[width=1.55cm,height=1.55cm]{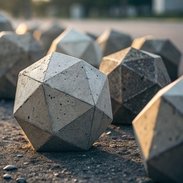} \\[0.15cm]
        \parbox{1.7cm}{\footnotesize \itshape concentric squares within squares} & \includegraphics[width=1.55cm,height=1.55cm]{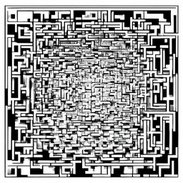} & \includegraphics[width=1.55cm,height=1.55cm]{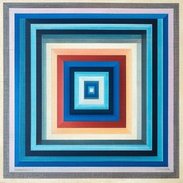} & \includegraphics[width=1.55cm,height=1.55cm]{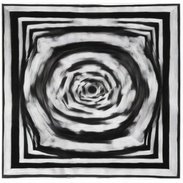} & \includegraphics[width=1.55cm,height=1.55cm]{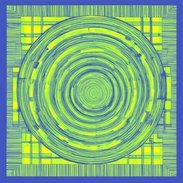} & \includegraphics[width=1.55cm,height=1.55cm]{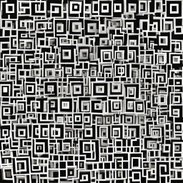} & \includegraphics[width=1.55cm,height=1.55cm]{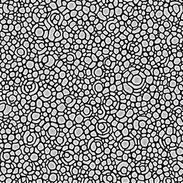} & \includegraphics[width=1.55cm,height=1.55cm]{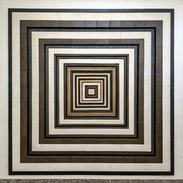} \\[0.15cm]
        \parbox{1.7cm}{\footnotesize \itshape a bicycle leaning against a fence} & \includegraphics[width=1.55cm,height=1.55cm]{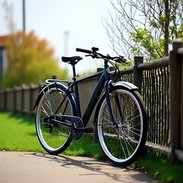} & \includegraphics[width=1.55cm,height=1.55cm]{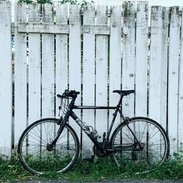} & \includegraphics[width=1.55cm,height=1.55cm]{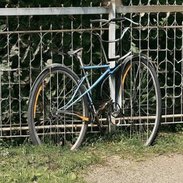} & \includegraphics[width=1.55cm,height=1.55cm]{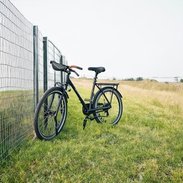} & \includegraphics[width=1.55cm,height=1.55cm]{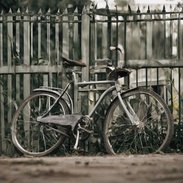} & \includegraphics[width=1.55cm,height=1.55cm]{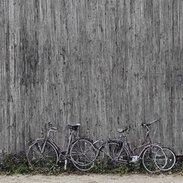} & \includegraphics[width=1.55cm,height=1.55cm]{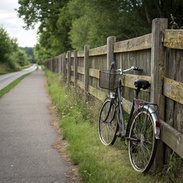} \\[0.15cm]
        \bottomrule
    \end{tabular}
    \caption{\textbf{Generated Image Examples from the Demonstrative \textit{LatentAesthetic} Instantiation (2/4).} Each row is a single prompt drawn from the roster; each column is one working generator. Cells show one sample per generator at the lowest available seed.}
    \label{fig:appendix_cross_generator_grid_part_b}
\end{figure*}

\begin{figure*}[p]
    \centering
    \renewcommand{\arraystretch}{1.05}
    \setlength{\tabcolsep}{2.5pt}
    \footnotesize
    \begin{tabular}{>{\raggedright\arraybackslash}p{1.7cm} >{\centering\arraybackslash}m{1.55cm} >{\centering\arraybackslash}m{1.55cm} >{\centering\arraybackslash}m{1.55cm} >{\centering\arraybackslash}m{1.55cm} >{\centering\arraybackslash}m{1.55cm} >{\centering\arraybackslash}m{1.55cm} >{\centering\arraybackslash}m{1.55cm}}
        \toprule
        \textbf{Prompt} & \rotatebox[origin=l]{60}{\footnotesize \texttt{ideogram\_v3}} & \rotatebox[origin=l]{60}{\footnotesize \texttt{qwen\_image}} & \rotatebox[origin=l]{60}{\footnotesize \texttt{nanobanana}} & \rotatebox[origin=l]{60}{\footnotesize \texttt{ideogram\_v2}} & \rotatebox[origin=l]{60}{\footnotesize \texttt{imagen\_3}} & \rotatebox[origin=l]{60}{\footnotesize \texttt{imagen\_4}} & \rotatebox[origin=l]{60}{\footnotesize \texttt{dall\_e\_3}} \\
        \midrule
        \parbox{1.7cm}{\footnotesize \itshape Glory of the sun. Amazing illustration} & \includegraphics[width=1.55cm,height=1.55cm]{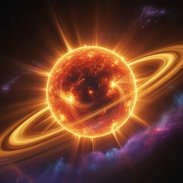} & \includegraphics[width=1.55cm,height=1.55cm]{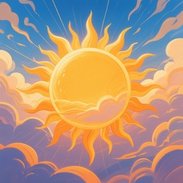} & \includegraphics[width=1.55cm,height=1.55cm]{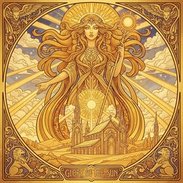} & \includegraphics[width=1.55cm,height=1.55cm]{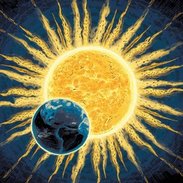} & \includegraphics[width=1.55cm,height=1.55cm]{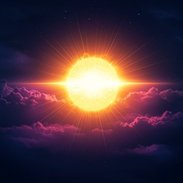} & \includegraphics[width=1.55cm,height=1.55cm]{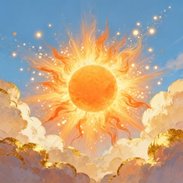} & \includegraphics[width=1.55cm,height=1.55cm]{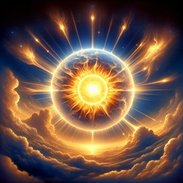} \\[0.15cm]
        \parbox{1.7cm}{\footnotesize \itshape Old fashioned cocktail, professional photo} & \includegraphics[width=1.55cm,height=1.55cm]{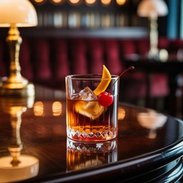} & \includegraphics[width=1.55cm,height=1.55cm]{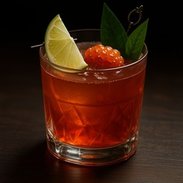} & \includegraphics[width=1.55cm,height=1.55cm]{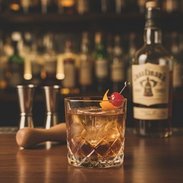} & \includegraphics[width=1.55cm,height=1.55cm]{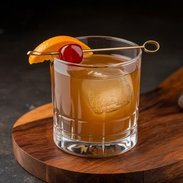} & \includegraphics[width=1.55cm,height=1.55cm]{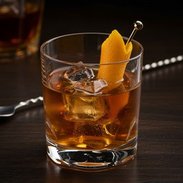} & \includegraphics[width=1.55cm,height=1.55cm]{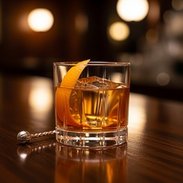} & \includegraphics[width=1.55cm,height=1.55cm]{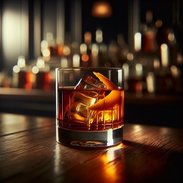} \\[0.15cm]
        \parbox{1.7cm}{\footnotesize \itshape irregular polygons arranged in a cluster} & \includegraphics[width=1.55cm,height=1.55cm]{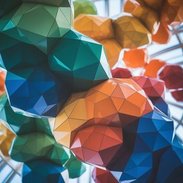} & \includegraphics[width=1.55cm,height=1.55cm]{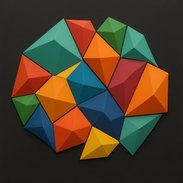} & \includegraphics[width=1.55cm,height=1.55cm]{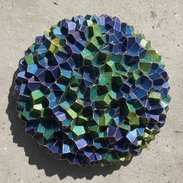} & \includegraphics[width=1.55cm,height=1.55cm]{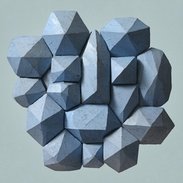} & \includegraphics[width=1.55cm,height=1.55cm]{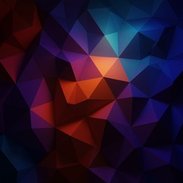} & \includegraphics[width=1.55cm,height=1.55cm]{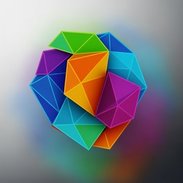} & \includegraphics[width=1.55cm,height=1.55cm]{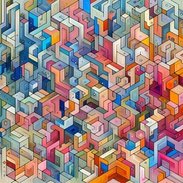} \\[0.15cm]
        \parbox{1.7cm}{\footnotesize \itshape intersecting lines forming a grid pattern} & \includegraphics[width=1.55cm,height=1.55cm]{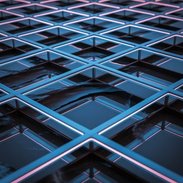} & \includegraphics[width=1.55cm,height=1.55cm]{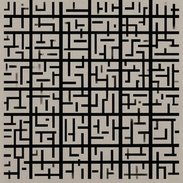} & \includegraphics[width=1.55cm,height=1.55cm]{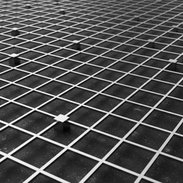} & \includegraphics[width=1.55cm,height=1.55cm]{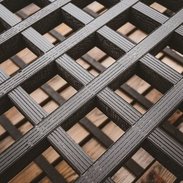} & \includegraphics[width=1.55cm,height=1.55cm]{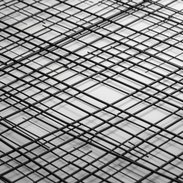} & \includegraphics[width=1.55cm,height=1.55cm]{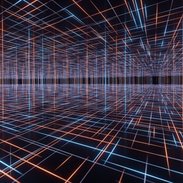} & \includegraphics[width=1.55cm,height=1.55cm]{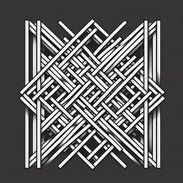} \\[0.15cm]
        \parbox{1.7cm}{\footnotesize \itshape a clay pot on a stone surface} & \includegraphics[width=1.55cm,height=1.55cm]{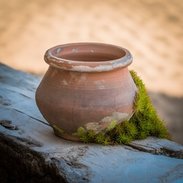} & \includegraphics[width=1.55cm,height=1.55cm]{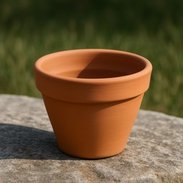} & \includegraphics[width=1.55cm,height=1.55cm]{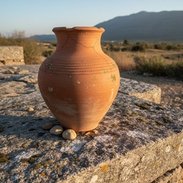} & \includegraphics[width=1.55cm,height=1.55cm]{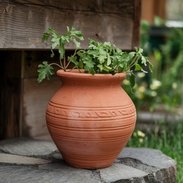} & \includegraphics[width=1.55cm,height=1.55cm]{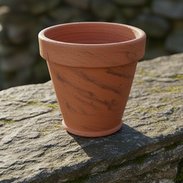} & \includegraphics[width=1.55cm,height=1.55cm]{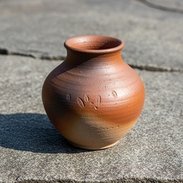} & \includegraphics[width=1.55cm,height=1.55cm]{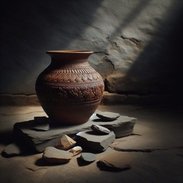} \\[0.15cm]
        \parbox{1.7cm}{\footnotesize \itshape a woman reading a letter by a window} & \includegraphics[width=1.55cm,height=1.55cm]{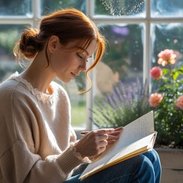} & \includegraphics[width=1.55cm,height=1.55cm]{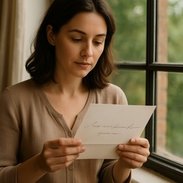} & \includegraphics[width=1.55cm,height=1.55cm]{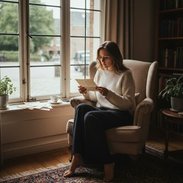} & \includegraphics[width=1.55cm,height=1.55cm]{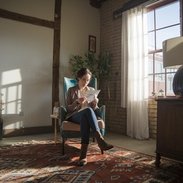} & \includegraphics[width=1.55cm,height=1.55cm]{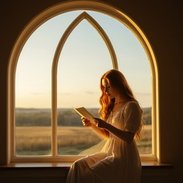} & \includegraphics[width=1.55cm,height=1.55cm]{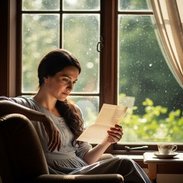} & \includegraphics[width=1.55cm,height=1.55cm]{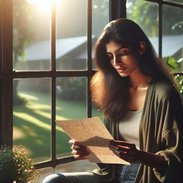} \\[0.15cm]
        \parbox{1.7cm}{\footnotesize \itshape a crowded train station at midday} & \includegraphics[width=1.55cm,height=1.55cm]{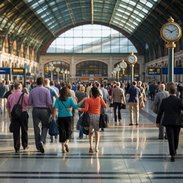} & \includegraphics[width=1.55cm,height=1.55cm]{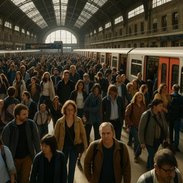} & \includegraphics[width=1.55cm,height=1.55cm]{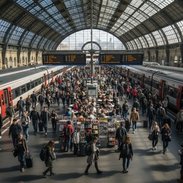} & \includegraphics[width=1.55cm,height=1.55cm]{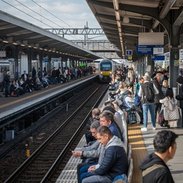} & \includegraphics[width=1.55cm,height=1.55cm]{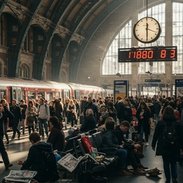} & \includegraphics[width=1.55cm,height=1.55cm]{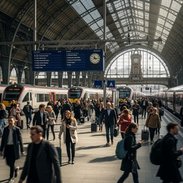} & \includegraphics[width=1.55cm,height=1.55cm]{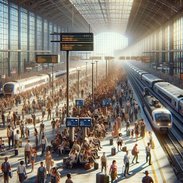} \\[0.15cm]
        \parbox{1.7cm}{\footnotesize \itshape several non-uniform polygons collected into a cluster} & \includegraphics[width=1.55cm,height=1.55cm]{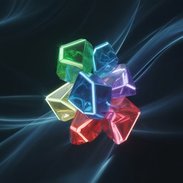} & \includegraphics[width=1.55cm,height=1.55cm]{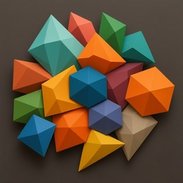} & \includegraphics[width=1.55cm,height=1.55cm]{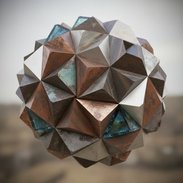} & \includegraphics[width=1.55cm,height=1.55cm]{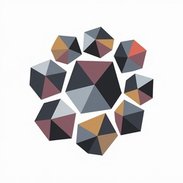} & \includegraphics[width=1.55cm,height=1.55cm]{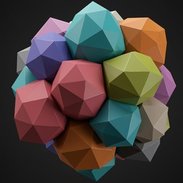} & \includegraphics[width=1.55cm,height=1.55cm]{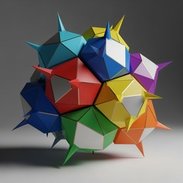} & \includegraphics[width=1.55cm,height=1.55cm]{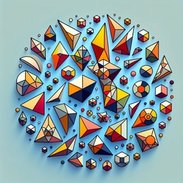} \\[0.15cm]
        \parbox{1.7cm}{\footnotesize \itshape concentric squares within squares} & \includegraphics[width=1.55cm,height=1.55cm]{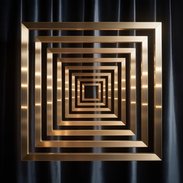} & \includegraphics[width=1.55cm,height=1.55cm]{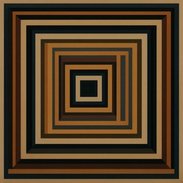} & \includegraphics[width=1.55cm,height=1.55cm]{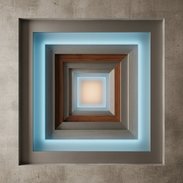} & \includegraphics[width=1.55cm,height=1.55cm]{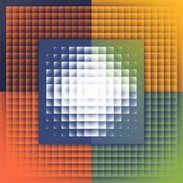} & \includegraphics[width=1.55cm,height=1.55cm]{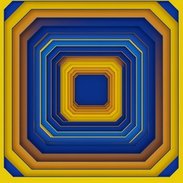} & \includegraphics[width=1.55cm,height=1.55cm]{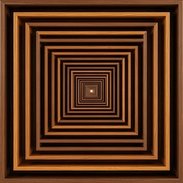} & \includegraphics[width=1.55cm,height=1.55cm]{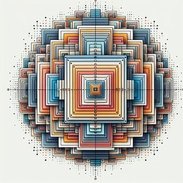} \\[0.15cm]
        \parbox{1.7cm}{\footnotesize \itshape a bicycle leaning against a fence} & \includegraphics[width=1.55cm,height=1.55cm]{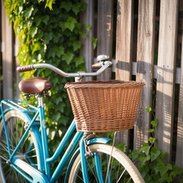} & \includegraphics[width=1.55cm,height=1.55cm]{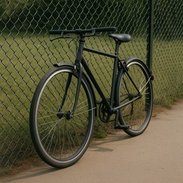} & \includegraphics[width=1.55cm,height=1.55cm]{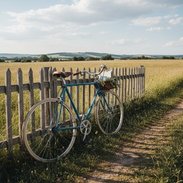} & \includegraphics[width=1.55cm,height=1.55cm]{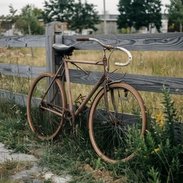} & \includegraphics[width=1.55cm,height=1.55cm]{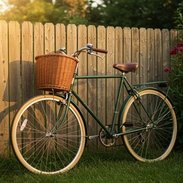} & \includegraphics[width=1.55cm,height=1.55cm]{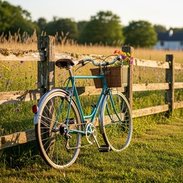} & \includegraphics[width=1.55cm,height=1.55cm]{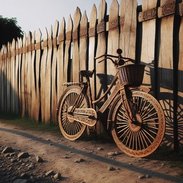} \\[0.15cm]
        \bottomrule
    \end{tabular}
    \caption{\textbf{Generated Image Examples from the Demonstrative \textit{LatentAesthetic} Instantiation (3/4).} Each row is a single prompt drawn from the roster; each column is one working generator. Cells show one sample per generator at the lowest available seed.}
    \label{fig:appendix_cross_generator_grid_part_c}
\end{figure*}

\begin{figure*}[p]
    \centering
    \renewcommand{\arraystretch}{1.05}
    \setlength{\tabcolsep}{2.5pt}
    \footnotesize
    \begin{tabular}{>{\raggedright\arraybackslash}p{1.7cm} >{\centering\arraybackslash}m{1.55cm} >{\centering\arraybackslash}m{1.55cm} >{\centering\arraybackslash}m{1.55cm} >{\centering\arraybackslash}m{1.55cm} >{\centering\arraybackslash}m{1.55cm}}
        \toprule
        \textbf{Prompt} & \rotatebox[origin=l]{60}{\footnotesize \texttt{dall\_e\_2}} & \rotatebox[origin=l]{60}{\footnotesize \texttt{gpt\_image\_1}} & \rotatebox[origin=l]{60}{\footnotesize \texttt{midjourney\_v6\_1}} & \rotatebox[origin=l]{60}{\footnotesize \texttt{midjourney\_v7}} & \rotatebox[origin=l]{60}{\footnotesize \texttt{midjourney\_v6}} \\
        \midrule
        \parbox{1.7cm}{\footnotesize \itshape Glory of the sun. Amazing illustration} & \includegraphics[width=1.55cm,height=1.55cm]{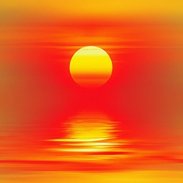} & \includegraphics[width=1.55cm,height=1.55cm]{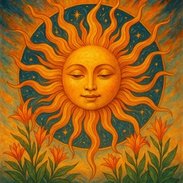} & \includegraphics[width=1.55cm,height=1.55cm]{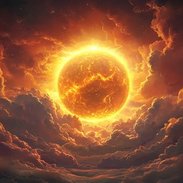} & \includegraphics[width=1.55cm,height=1.55cm]{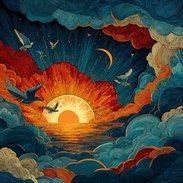} & \includegraphics[width=1.55cm,height=1.55cm]{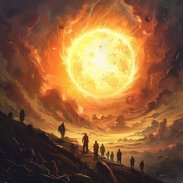} \\[0.15cm]
        \parbox{1.7cm}{\footnotesize \itshape Old fashioned cocktail, professional photo} & \includegraphics[width=1.55cm,height=1.55cm]{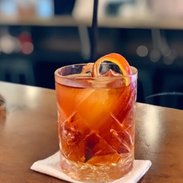} & \includegraphics[width=1.55cm,height=1.55cm]{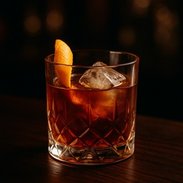} & \includegraphics[width=1.55cm,height=1.55cm]{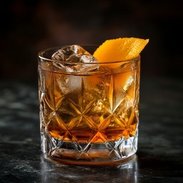} & \includegraphics[width=1.55cm,height=1.55cm]{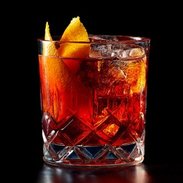} & \includegraphics[width=1.55cm,height=1.55cm]{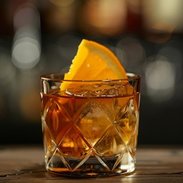} \\[0.15cm]
        \parbox{1.7cm}{\footnotesize \itshape irregular polygons arranged in a cluster} & \includegraphics[width=1.55cm,height=1.55cm]{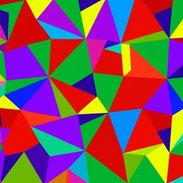} & \includegraphics[width=1.55cm,height=1.55cm]{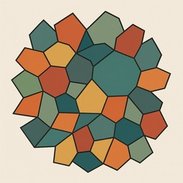} & \includegraphics[width=1.55cm,height=1.55cm]{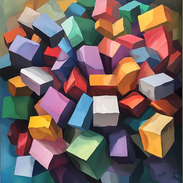} & \includegraphics[width=1.55cm,height=1.55cm]{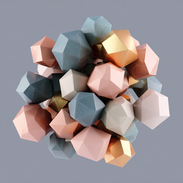} & \includegraphics[width=1.55cm,height=1.55cm]{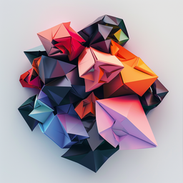} \\[0.15cm]
        \parbox{1.7cm}{\footnotesize \itshape intersecting lines forming a grid pattern} & \includegraphics[width=1.55cm,height=1.55cm]{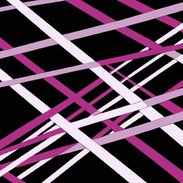} & \includegraphics[width=1.55cm,height=1.55cm]{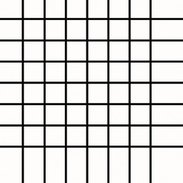} & \includegraphics[width=1.55cm,height=1.55cm]{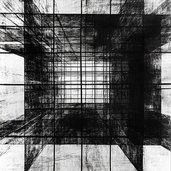} & \includegraphics[width=1.55cm,height=1.55cm]{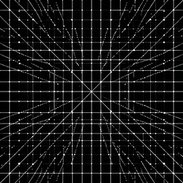} & \includegraphics[width=1.55cm,height=1.55cm]{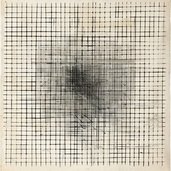} \\[0.15cm]
        \parbox{1.7cm}{\footnotesize \itshape a clay pot on a stone surface} & \includegraphics[width=1.55cm,height=1.55cm]{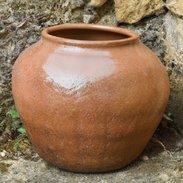} & \includegraphics[width=1.55cm,height=1.55cm]{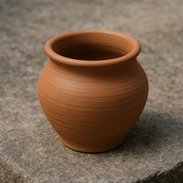} & \includegraphics[width=1.55cm,height=1.55cm]{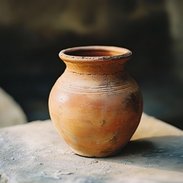} & \includegraphics[width=1.55cm,height=1.55cm]{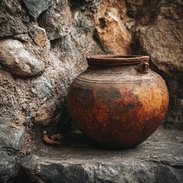} & \includegraphics[width=1.55cm,height=1.55cm]{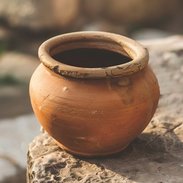} \\[0.15cm]
        \parbox{1.7cm}{\footnotesize \itshape a woman reading a letter by a window} & \includegraphics[width=1.55cm,height=1.55cm]{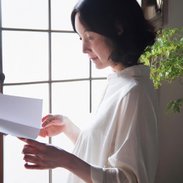} & \includegraphics[width=1.55cm,height=1.55cm]{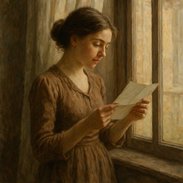} & \includegraphics[width=1.55cm,height=1.55cm]{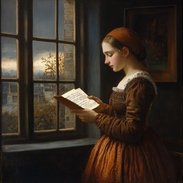} & \includegraphics[width=1.55cm,height=1.55cm]{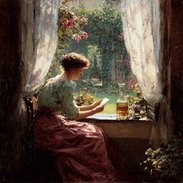} & \includegraphics[width=1.55cm,height=1.55cm]{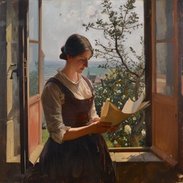} \\[0.15cm]
        \parbox{1.7cm}{\footnotesize \itshape a crowded train station at midday} & \includegraphics[width=1.55cm,height=1.55cm]{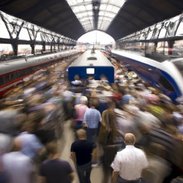} & \includegraphics[width=1.55cm,height=1.55cm]{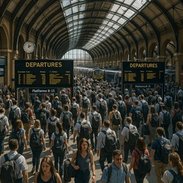} & \includegraphics[width=1.55cm,height=1.55cm]{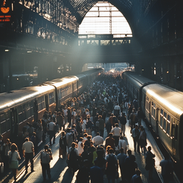} & \includegraphics[width=1.55cm,height=1.55cm]{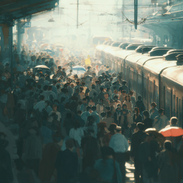} & \includegraphics[width=1.55cm,height=1.55cm]{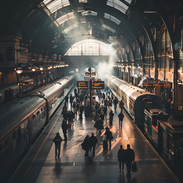} \\[0.15cm]
        \parbox{1.7cm}{\footnotesize \itshape several non-uniform polygons collected into a cluster} & \includegraphics[width=1.55cm,height=1.55cm]{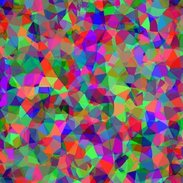} & \includegraphics[width=1.55cm,height=1.55cm]{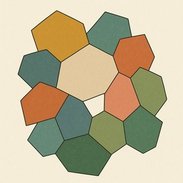} & \includegraphics[width=1.55cm,height=1.55cm]{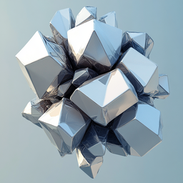} & \includegraphics[width=1.55cm,height=1.55cm]{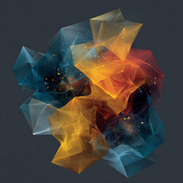} & \includegraphics[width=1.55cm,height=1.55cm]{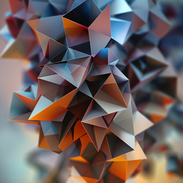} \\[0.15cm]
        \parbox{1.7cm}{\footnotesize \itshape concentric squares within squares} & \includegraphics[width=1.55cm,height=1.55cm]{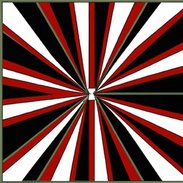} & \includegraphics[width=1.55cm,height=1.55cm]{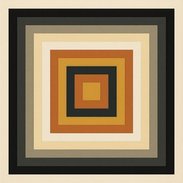} & \includegraphics[width=1.55cm,height=1.55cm]{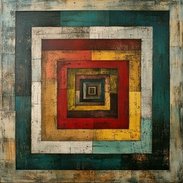} & \includegraphics[width=1.55cm,height=1.55cm]{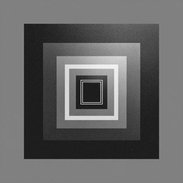} & \includegraphics[width=1.55cm,height=1.55cm]{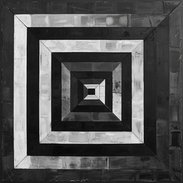} \\[0.15cm]
        \parbox{1.7cm}{\footnotesize \itshape a bicycle leaning against a fence} & \includegraphics[width=1.55cm,height=1.55cm]{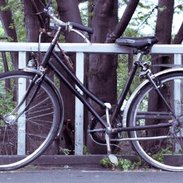} & \includegraphics[width=1.55cm,height=1.55cm]{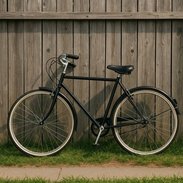} & \includegraphics[width=1.55cm,height=1.55cm]{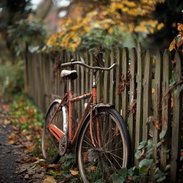} & \includegraphics[width=1.55cm,height=1.55cm]{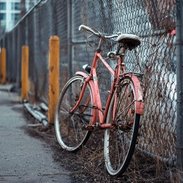} & \includegraphics[width=1.55cm,height=1.55cm]{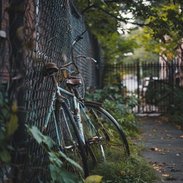} \\[0.15cm]
        \bottomrule
    \end{tabular}
    \caption{\textbf{Generated Image Examples from the Demonstrative \textit{LatentAesthetic} Instantiation (4/4).} Each row is a single prompt drawn from the roster; each column is one working generator. Cells show one sample per generator at the lowest available seed.}
    \label{fig:appendix_cross_generator_grid_part_d}
\end{figure*}

\FloatBarrier
\newpage
\section{Implementation Details}
\label{app:impl}

\subsection{Image Generation}
\label{app:impl_generation}
 
We generated the ${\sim}17$K images in the generator pools of Sec.~\ref{sec:findings} through the official provider of each generator in the roster. We queried most generators (the Flux, Stable Diffusion, Imagen, Ideogram, Recraft, HiDream, Qwen-Image, Lumina, AuraFlow, OmniGen, and Nano Banana lines) through the \texttt{fal.ai} API, which offers a uniform inference endpoint for both open-weight and partner-hosted closed models. We queried the Midjourney releases (\texttt{midjourney\_v6}, \texttt{midjourney\_v6\_1}, \texttt{midjourney\_v7}) through the official Midjourney API in the \texttt{fast} process mode with a square aspect ratio and the default style and quality flags, and the OpenAI generators (\texttt{dall\_e\_2}, \texttt{dall\_e\_3}, \texttt{gpt\_image\_1}) through OpenAI's \texttt{images.generate} endpoint, running \texttt{gpt\_image\_1} at the \texttt{high} quality setting. For every generator, we used the provider's default sampler, scheduler, and guidance settings, since our goal is to characterize each model's default aesthetic. The per-generator routing and any provider-specific parameters are documented in the open-source registry.

\subsection{Compute Resources}
\label{sec:compute}

We ran all experiments and evaluations in this paper on two rented NVIDIA GH200 GPUs. Training the SAE took 1--2 days to cache activations and another 12 hours to train. Across all experiments, the total wall-clock compute time was approximately four weeks.
\newpage
\section{Additional Findings}
\label{app:add_find}

\subsection{Per-Generator Aesthetic Profiles}
\label{app:add_find_profiles}

The main body shows the aesthetic profile of \texttt{midjourney\_v6} as a representative example (Fig.~\ref{fig:profile_midjourney_v6}). Below, we show the same profile figures for a selection of the other generators in the roster, and we release the full per-generator set as part of the open artifact bundle.

\begin{figure*}[h]
    \centering
    \renewcommand{\arraystretch}{1.05}
    \setlength{\tabcolsep}{4pt}
    \begin{tabular}{>{\centering\arraybackslash}m{4.4cm} >{\centering\arraybackslash}m{1.55cm} >{\centering\arraybackslash}m{1.55cm} >{\centering\arraybackslash}m{1.55cm} >{\centering\arraybackslash}m{1.55cm} >{\centering\arraybackslash}m{1.55cm}}
        \toprule
        \textbf{Concept} & \multicolumn{5}{c}{\textbf{Representative Examples}} \\
        \midrule
        \parbox[c][0cm][c]{4.4cm}{\centering
        Specular Highlights\\[4pt]
        $z = +3.59$
    } & \includegraphics[width=1.55cm,height=1.55cm]{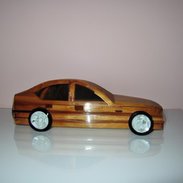} & \includegraphics[width=1.55cm,height=1.55cm]{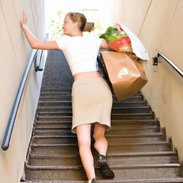} & \includegraphics[width=1.55cm,height=1.55cm]{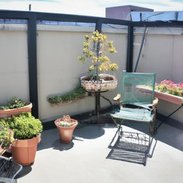} & \includegraphics[width=1.55cm,height=1.55cm]{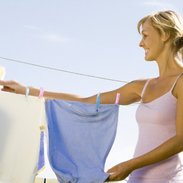} & \includegraphics[width=1.55cm,height=1.55cm]{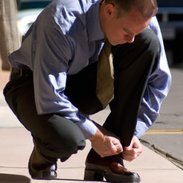} \\[0.25cm]
        \parbox[c][0cm][c]{4.4cm}{\centering
        Reflective Surface Definition\\[4pt]
        $z = +3.48$
    } & \includegraphics[width=1.55cm,height=1.55cm]{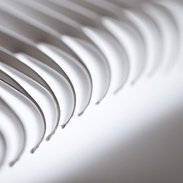} & \includegraphics[width=1.55cm,height=1.55cm]{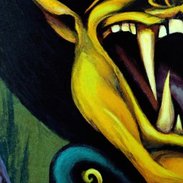} & \includegraphics[width=1.55cm,height=1.55cm]{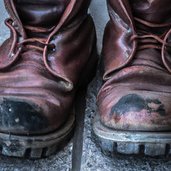} & \includegraphics[width=1.55cm,height=1.55cm]{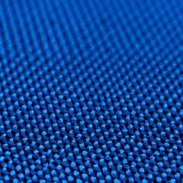} & \includegraphics[width=1.55cm,height=1.55cm]{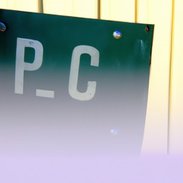} \\[0.25cm]
        \parbox[c][0cm][c]{4.4cm}{\centering
        Gooey\\[4pt]
        $z = +3.04$
    } & \includegraphics[width=1.55cm,height=1.55cm]{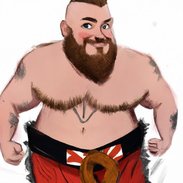} & \includegraphics[width=1.55cm,height=1.55cm]{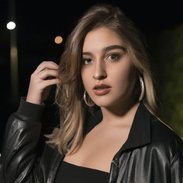} & \includegraphics[width=1.55cm,height=1.55cm]{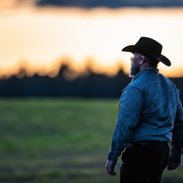} & \includegraphics[width=1.55cm,height=1.55cm]{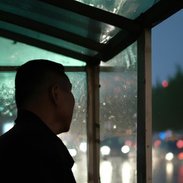} & \includegraphics[width=1.55cm,height=1.55cm]{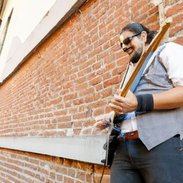} \\[0.25cm]
        \parbox[c][0cm][c]{4.4cm}{\centering
        Strong Outlines\\[4pt]
        $z = +2.97$
    } & \includegraphics[width=1.55cm,height=1.55cm]{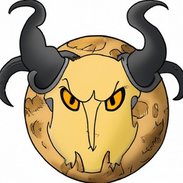} & \includegraphics[width=1.55cm,height=1.55cm]{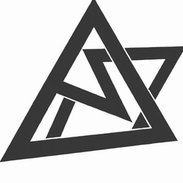} & \includegraphics[width=1.55cm,height=1.55cm]{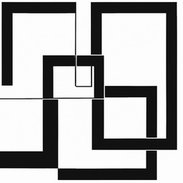} & \includegraphics[width=1.55cm,height=1.55cm]{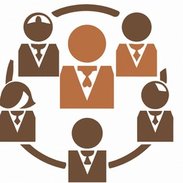} & \includegraphics[width=1.55cm,height=1.55cm]{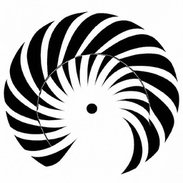} \\[0.25cm]
        \parbox[c][0cm][c]{4.4cm}{\centering
        Glow\\[4pt]
        $z = +2.77$
    } & \includegraphics[width=1.55cm,height=1.55cm]{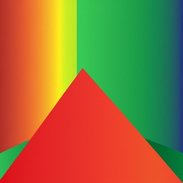} & \includegraphics[width=1.55cm,height=1.55cm]{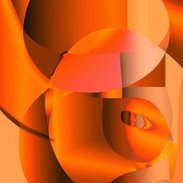} & \includegraphics[width=1.55cm,height=1.55cm]{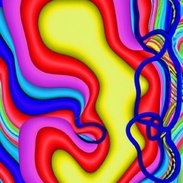} & \includegraphics[width=1.55cm,height=1.55cm]{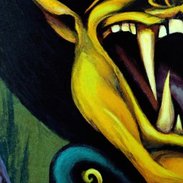} & \includegraphics[width=1.55cm,height=1.55cm]{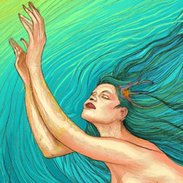} \\[0.25cm]
        \bottomrule
    \end{tabular}
    \caption{\textbf{Default Aesthetic of \texttt{dall\_e\_2}.} Each row shows a distinctive concept for \texttt{dall\_e\_2} (determined by z-scores against the generator population), alongside example generations from this model that maximally activate the concept. Only a subset of concepts is shown.}
    \label{fig:profile_dall_e_2}
\end{figure*}

\begin{figure*}[h]
    \centering
    \renewcommand{\arraystretch}{1.05}
    \setlength{\tabcolsep}{4pt}
    \begin{tabular}{>{\centering\arraybackslash}m{4.4cm} >{\centering\arraybackslash}m{1.55cm} >{\centering\arraybackslash}m{1.55cm} >{\centering\arraybackslash}m{1.55cm} >{\centering\arraybackslash}m{1.55cm} >{\centering\arraybackslash}m{1.55cm}}
        \toprule
        \textbf{Concept} & \multicolumn{5}{c}{\textbf{Representative Examples}} \\
        \midrule
        \parbox[c][0cm][c]{4.4cm}{\centering
        Yellowness\\[4pt]
        $z = +3.30$
    } & \includegraphics[width=1.55cm,height=1.55cm]{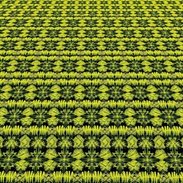} & \includegraphics[width=1.55cm,height=1.55cm]{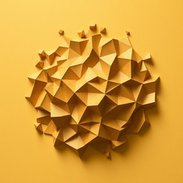} & \includegraphics[width=1.55cm,height=1.55cm]{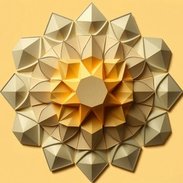} & \includegraphics[width=1.55cm,height=1.55cm]{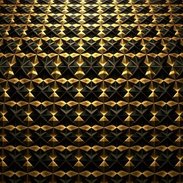} & \includegraphics[width=1.55cm,height=1.55cm]{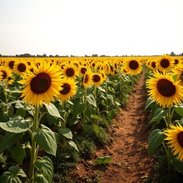} \\[0.25cm]
        \parbox[c][0cm][c]{4.4cm}{\centering
        Orange Color\\[4pt]
        $z = +2.10$
    } & \includegraphics[width=1.55cm,height=1.55cm]{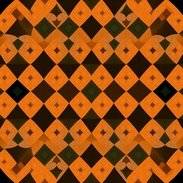} & \includegraphics[width=1.55cm,height=1.55cm]{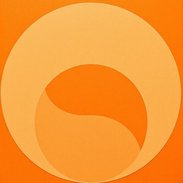} & \includegraphics[width=1.55cm,height=1.55cm]{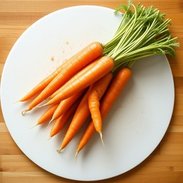} & \includegraphics[width=1.55cm,height=1.55cm]{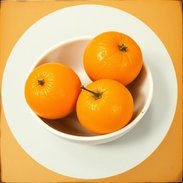} & \includegraphics[width=1.55cm,height=1.55cm]{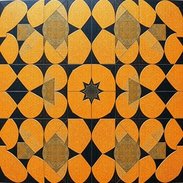} \\[0.25cm]
        \parbox[c][0cm][c]{4.4cm}{\centering
        Vanishing Point Corridor\\[4pt]
        $z = +1.93$
    } & \includegraphics[width=1.55cm,height=1.55cm]{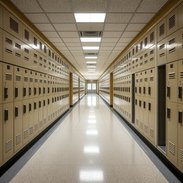} & \includegraphics[width=1.55cm,height=1.55cm]{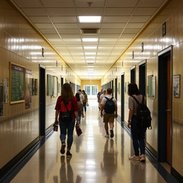} & \includegraphics[width=1.55cm,height=1.55cm]{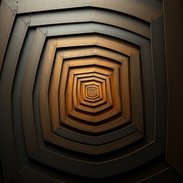} & \includegraphics[width=1.55cm,height=1.55cm]{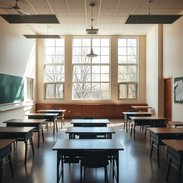} & \includegraphics[width=1.55cm,height=1.55cm]{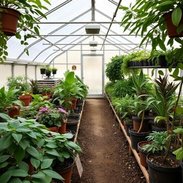} \\[0.25cm]
        \bottomrule
    \end{tabular}
    \caption{\textbf{Default Aesthetic of \texttt{flux1\_schnell}.} Each row shows a distinctive concept for \texttt{flux1\_schnell} (determined by z-scores against the generator population), alongside example generations from this model that maximally activate the concept. Only a subset of concepts is shown.}
    \label{fig:profile_flux1_schnell}
\end{figure*}

\begin{figure*}[h]
    \centering
    \renewcommand{\arraystretch}{1.05}
    \setlength{\tabcolsep}{4pt}
    \begin{tabular}{>{\centering\arraybackslash}m{4.4cm} >{\centering\arraybackslash}m{1.55cm} >{\centering\arraybackslash}m{1.55cm} >{\centering\arraybackslash}m{1.55cm} >{\centering\arraybackslash}m{1.55cm} >{\centering\arraybackslash}m{1.55cm}}
        \toprule
        \textbf{Concept} & \multicolumn{5}{c}{\textbf{Representative Examples}} \\
        \midrule
        \parbox[c][0cm][c]{4.4cm}{\centering
        Dramatic Framing\\[4pt]
        $z = +3.99$
    } & \includegraphics[width=1.55cm,height=1.55cm]{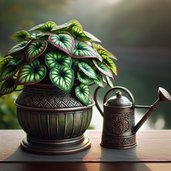} & \includegraphics[width=1.55cm,height=1.55cm]{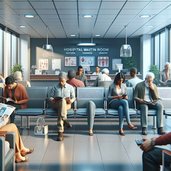} & \includegraphics[width=1.55cm,height=1.55cm]{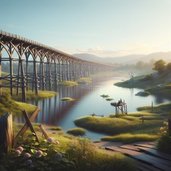} & \includegraphics[width=1.55cm,height=1.55cm]{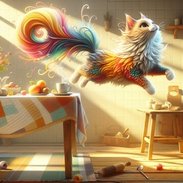} & \includegraphics[width=1.55cm,height=1.55cm]{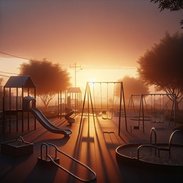} \\[0.25cm]
        \parbox[c][0cm][c]{4.4cm}{\centering
        Ornamentation\\[4pt]
        $z = +3.66$
    } & \includegraphics[width=1.55cm,height=1.55cm]{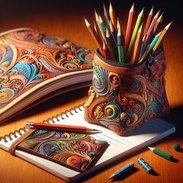} & \includegraphics[width=1.55cm,height=1.55cm]{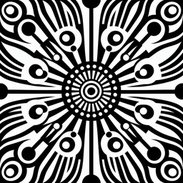} & \includegraphics[width=1.55cm,height=1.55cm]{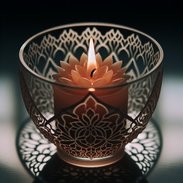} & \includegraphics[width=1.55cm,height=1.55cm]{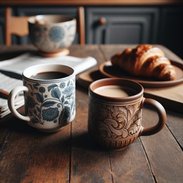} & \includegraphics[width=1.55cm,height=1.55cm]{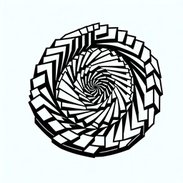} \\[0.25cm]
        \parbox[c][0cm][c]{4.4cm}{\centering
        Iridescent Glow\\[4pt]
        $z = +3.52$
    } & \includegraphics[width=1.55cm,height=1.55cm]{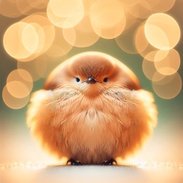} & \includegraphics[width=1.55cm,height=1.55cm]{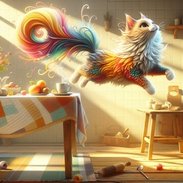} & \includegraphics[width=1.55cm,height=1.55cm]{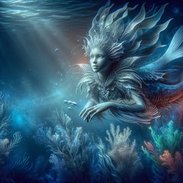} & \includegraphics[width=1.55cm,height=1.55cm]{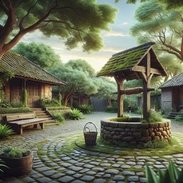} & \includegraphics[width=1.55cm,height=1.55cm]{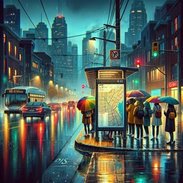} \\[0.25cm]
        \parbox[c][0cm][c]{4.4cm}{\centering
        Texture\\[4pt]
        $z = +3.49$
    } & \includegraphics[width=1.55cm,height=1.55cm]{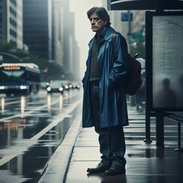} & \includegraphics[width=1.55cm,height=1.55cm]{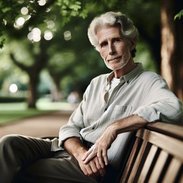} & \includegraphics[width=1.55cm,height=1.55cm]{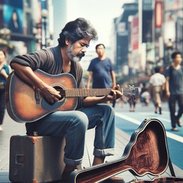} & \includegraphics[width=1.55cm,height=1.55cm]{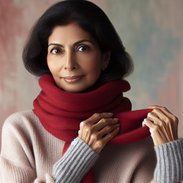} & \includegraphics[width=1.55cm,height=1.55cm]{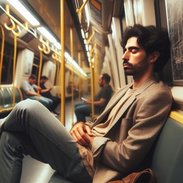} \\[0.25cm]
        \parbox[c][0cm][c]{4.4cm}{\centering
        Dense Points Of Light\\[4pt]
        $z = +3.43$
    } & \includegraphics[width=1.55cm,height=1.55cm]{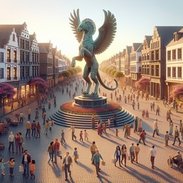} & \includegraphics[width=1.55cm,height=1.55cm]{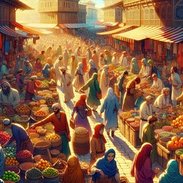} & \includegraphics[width=1.55cm,height=1.55cm]{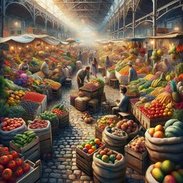} & \includegraphics[width=1.55cm,height=1.55cm]{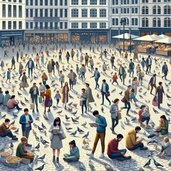} & \includegraphics[width=1.55cm,height=1.55cm]{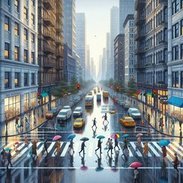} \\[0.25cm]
        \bottomrule
    \end{tabular}
    \caption{\textbf{Default Aesthetic of \texttt{dall\_e\_3}.} Each row shows a distinctive concept for \texttt{dall\_e\_3} (determined by z-scores against the generator population), alongside example generations from this model that maximally activate the concept. Only a subset of concepts is shown.}
    \label{fig:profile_dall_e_3}
\end{figure*}

\begin{figure*}[h]
    \centering
    \renewcommand{\arraystretch}{1.05}
    \setlength{\tabcolsep}{4pt}
    \begin{tabular}{>{\centering\arraybackslash}m{4.4cm} >{\centering\arraybackslash}m{1.55cm} >{\centering\arraybackslash}m{1.55cm} >{\centering\arraybackslash}m{1.55cm} >{\centering\arraybackslash}m{1.55cm} >{\centering\arraybackslash}m{1.55cm}}
        \toprule
        \textbf{Concept} & \multicolumn{5}{c}{\textbf{Representative Examples}} \\
        \midrule
        \parbox[c][0cm][c]{4.4cm}{\centering
        Graininess\\[4pt]
        $z = +3.33$
    } & \includegraphics[width=1.55cm,height=1.55cm]{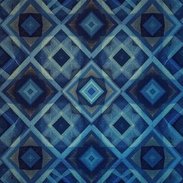} & \includegraphics[width=1.55cm,height=1.55cm]{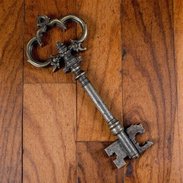} & \includegraphics[width=1.55cm,height=1.55cm]{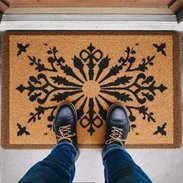} & \includegraphics[width=1.55cm,height=1.55cm]{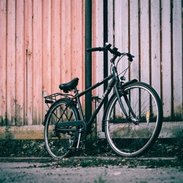} & \includegraphics[width=1.55cm,height=1.55cm]{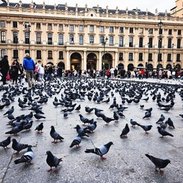} \\[0.25cm]
        \parbox[c][0cm][c]{4.4cm}{\centering
        Illuminated Screen\\[4pt]
        $z = +3.03$
    } & \includegraphics[width=1.55cm,height=1.55cm]{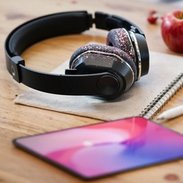} & \includegraphics[width=1.55cm,height=1.55cm]{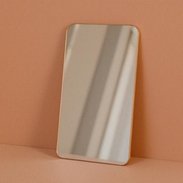} & \includegraphics[width=1.55cm,height=1.55cm]{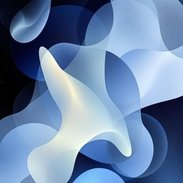} & \includegraphics[width=1.55cm,height=1.55cm]{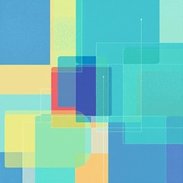} & \includegraphics[width=1.55cm,height=1.55cm]{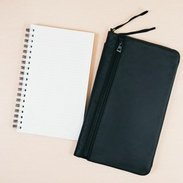} \\[0.25cm]
        \parbox[c][0cm][c]{4.4cm}{\centering
        Focused Specular Highlights\\[4pt]
        $z = +3.01$
    } & \includegraphics[width=1.55cm,height=1.55cm]{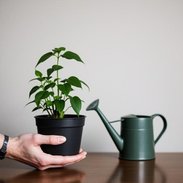} & \includegraphics[width=1.55cm,height=1.55cm]{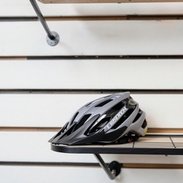} & \includegraphics[width=1.55cm,height=1.55cm]{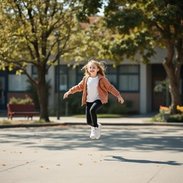} & \includegraphics[width=1.55cm,height=1.55cm]{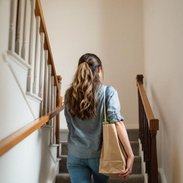} & \includegraphics[width=1.55cm,height=1.55cm]{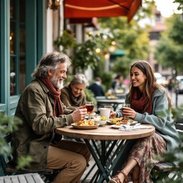} \\[0.25cm]
        \parbox[c][0cm][c]{4.4cm}{\centering
        Luster\\[4pt]
        $z = +2.47$
    } & \includegraphics[width=1.55cm,height=1.55cm]{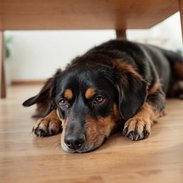} & \includegraphics[width=1.55cm,height=1.55cm]{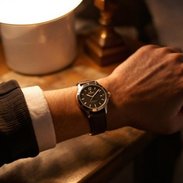} & \includegraphics[width=1.55cm,height=1.55cm]{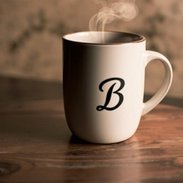} & \includegraphics[width=1.55cm,height=1.55cm]{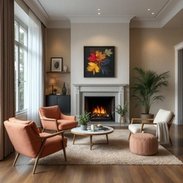} & \includegraphics[width=1.55cm,height=1.55cm]{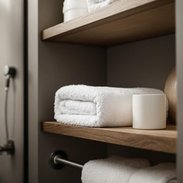} \\[0.25cm]
        \parbox[c][0cm][c]{4.4cm}{\centering
        Pink\\[4pt]
        $z = +1.97$
    } & \includegraphics[width=1.55cm,height=1.55cm]{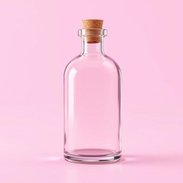} & \includegraphics[width=1.55cm,height=1.55cm]{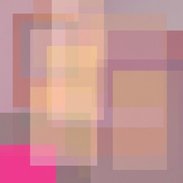} & \includegraphics[width=1.55cm,height=1.55cm]{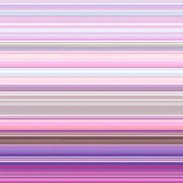} & \includegraphics[width=1.55cm,height=1.55cm]{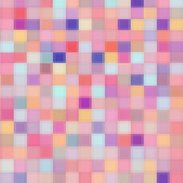} & \includegraphics[width=1.55cm,height=1.55cm]{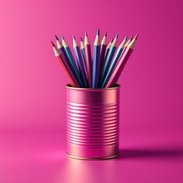} \\[0.25cm]
        \bottomrule
    \end{tabular}
    \caption{\textbf{Default Aesthetic of \texttt{flux1\_pro}.} Each row shows a distinctive concept for \texttt{flux1\_pro} (determined by z-scores against the generator population), alongside example generations from this model that maximally activate the concept. Only a subset of concepts is shown.}
    \label{fig:profile_flux1_pro}
\end{figure*}

\begin{figure*}[h]
    \centering
    \renewcommand{\arraystretch}{1.05}
    \setlength{\tabcolsep}{4pt}
    \begin{tabular}{>{\centering\arraybackslash}m{4.4cm} >{\centering\arraybackslash}m{1.55cm} >{\centering\arraybackslash}m{1.55cm} >{\centering\arraybackslash}m{1.55cm} >{\centering\arraybackslash}m{1.55cm} >{\centering\arraybackslash}m{1.55cm}}
        \toprule
        \textbf{Concept} & \multicolumn{5}{c}{\textbf{Representative Examples}} \\
        \midrule
        
        \parbox[c][0cm][c]{4.4cm}{\centering
        Window Glass\\[4pt]
        $z = +3.23$
    } & \includegraphics[width=1.55cm,height=1.55cm]{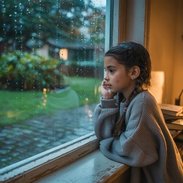} & \includegraphics[width=1.55cm,height=1.55cm]{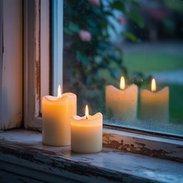} & \includegraphics[width=1.55cm,height=1.55cm]{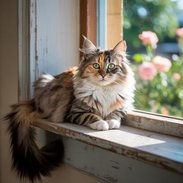} & \includegraphics[width=1.55cm,height=1.55cm]{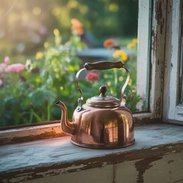} & \includegraphics[width=1.55cm,height=1.55cm]{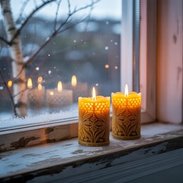} \\[0.25cm]
        \parbox[c][0cm][c]{4.4cm}{\centering
        Specular Highlight\\[4pt]
        $z = +3.13$
    } & \includegraphics[width=1.55cm,height=1.55cm]{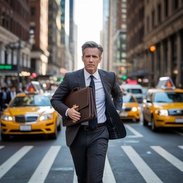} & \includegraphics[width=1.55cm,height=1.55cm]{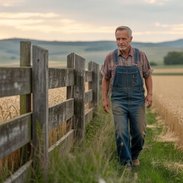} & \includegraphics[width=1.55cm,height=1.55cm]{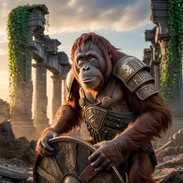} & \includegraphics[width=1.55cm,height=1.55cm]{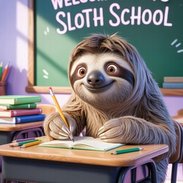} & \includegraphics[width=1.55cm,height=1.55cm]{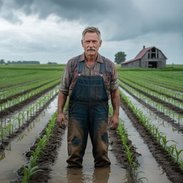} \\[0.25cm]
        \parbox[c][0cm][c]{4.4cm}{\centering
        Ribbing\\[4pt]
        $z = +2.85$
    } & \includegraphics[width=1.55cm,height=1.55cm]{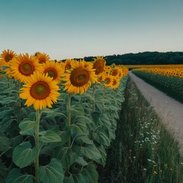} & \includegraphics[width=1.55cm,height=1.55cm]{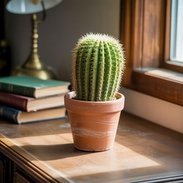} & \includegraphics[width=1.55cm,height=1.55cm]{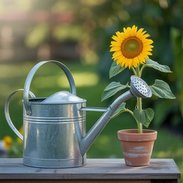} & \includegraphics[width=1.55cm,height=1.55cm]{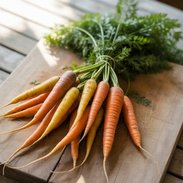} & \includegraphics[width=1.55cm,height=1.55cm]{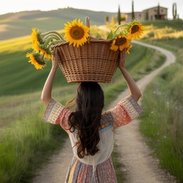} \\[0.25cm]
        \parbox[c][0cm][c]{4.4cm}{\centering
        Glassy\\[4pt]
        $z = +2.35$
    } & \includegraphics[width=1.55cm,height=1.55cm]{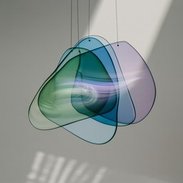} & \includegraphics[width=1.55cm,height=1.55cm]{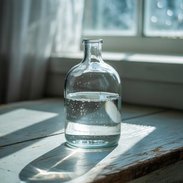} & \includegraphics[width=1.55cm,height=1.55cm]{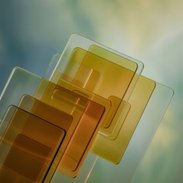} & \includegraphics[width=1.55cm,height=1.55cm]{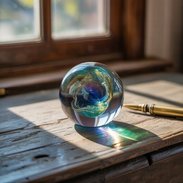} & \includegraphics[width=1.55cm,height=1.55cm]{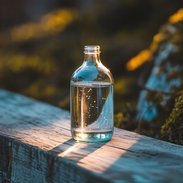} \\[0.25cm]
        \bottomrule
    \end{tabular}
    \caption{\textbf{Default Aesthetic of \texttt{ideogram\_v3}.} Each row shows a distinctive concept for \texttt{ideogram\_v3} (determined by z-scores against the generator population), alongside example generations from this model that maximally activate the concept. Only a subset of concepts is shown.}
    \label{fig:profile_ideogram_v3}
\end{figure*}

\begin{figure*}[h]
    \centering
    \renewcommand{\arraystretch}{1.05}
    \setlength{\tabcolsep}{4pt}
    \begin{tabular}{>{\centering\arraybackslash}m{4.4cm} >{\centering\arraybackslash}m{1.55cm} >{\centering\arraybackslash}m{1.55cm} >{\centering\arraybackslash}m{1.55cm} >{\centering\arraybackslash}m{1.55cm} >{\centering\arraybackslash}m{1.55cm}}
        \toprule
        \textbf{Concept} & \multicolumn{5}{c}{\textbf{Representative Examples}} \\
        \midrule
        \parbox[c][0cm][c]{4.4cm}{\centering
        Fluted Pie Crust\\[4pt]
        $z = +3.26$
    } & \includegraphics[width=1.55cm,height=1.55cm]{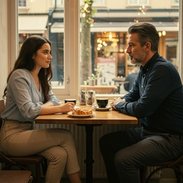} & \includegraphics[width=1.55cm,height=1.55cm]{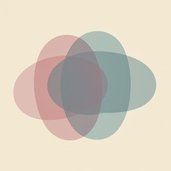} & \includegraphics[width=1.55cm,height=1.55cm]{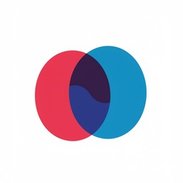} & \includegraphics[width=1.55cm,height=1.55cm]{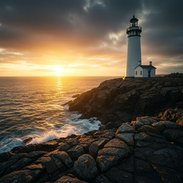} & \includegraphics[width=1.55cm,height=1.55cm]{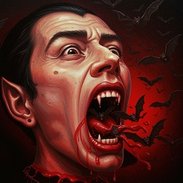} \\[0.25cm]
        \parbox[c][0cm][c]{4.4cm}{\centering
        Smocking\\[4pt]
        $z = +2.68$
    } & \includegraphics[width=1.55cm,height=1.55cm]{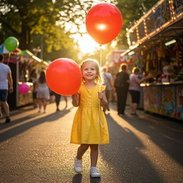} & \includegraphics[width=1.55cm,height=1.55cm]{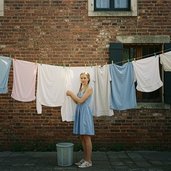} & \includegraphics[width=1.55cm,height=1.55cm]{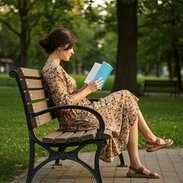} & \includegraphics[width=1.55cm,height=1.55cm]{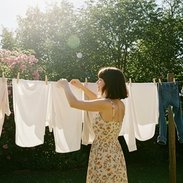} & \includegraphics[width=1.55cm,height=1.55cm]{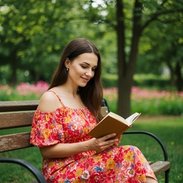} \\[0.25cm]
        \parbox[c][0cm][c]{4.4cm}{\centering
        Glow\\[4pt]
        $z = +2.31$
    } & \includegraphics[width=1.55cm,height=1.55cm]{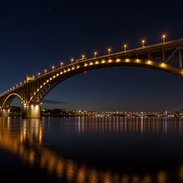} & \includegraphics[width=1.55cm,height=1.55cm]{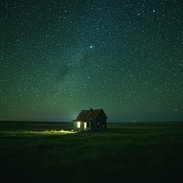} & \includegraphics[width=1.55cm,height=1.55cm]{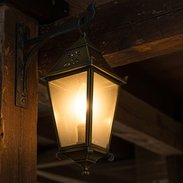} & \includegraphics[width=1.55cm,height=1.55cm]{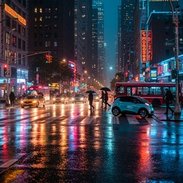} & \includegraphics[width=1.55cm,height=1.55cm]{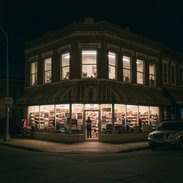} \\[0.25cm]
        \parbox[c][0cm][c]{4.4cm}{\centering
        Polychromatic\\[4pt]
        $z = +1.72$
    } & \includegraphics[width=1.55cm,height=1.55cm]{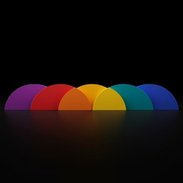} & \includegraphics[width=1.55cm,height=1.55cm]{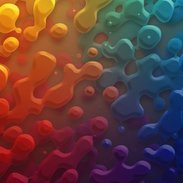} & \includegraphics[width=1.55cm,height=1.55cm]{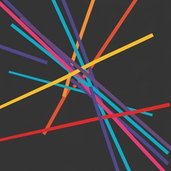} & \includegraphics[width=1.55cm,height=1.55cm]{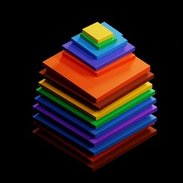} & \includegraphics[width=1.55cm,height=1.55cm]{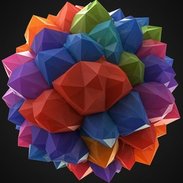} \\[0.25cm]
        \parbox[c][0cm][c]{4.4cm}{\centering
        Coupled\\[4pt]
        $z = +1.51$
    } & \includegraphics[width=1.55cm,height=1.55cm]{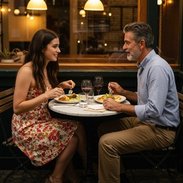} & \includegraphics[width=1.55cm,height=1.55cm]{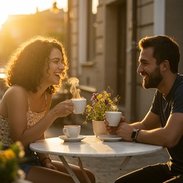} & \includegraphics[width=1.55cm,height=1.55cm]{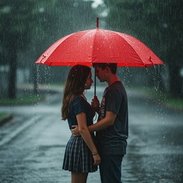} & \includegraphics[width=1.55cm,height=1.55cm]{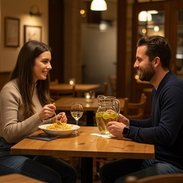} & \includegraphics[width=1.55cm,height=1.55cm]{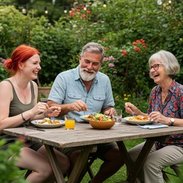} \\[0.25cm]
        \bottomrule
    \end{tabular}
    \caption{\textbf{Default Aesthetic of \texttt{imagen\_3}.} Each row shows a distinctive concept for \texttt{imagen\_3} (determined by z-scores against the generator population), alongside example generations from this model that maximally activate the concept. Only a subset of concepts is shown.}
    \label{fig:profile_imagen_3}
\end{figure*}

\begin{figure*}[t]
    \centering
    \renewcommand{\arraystretch}{1.05}
    \setlength{\tabcolsep}{4pt}
    \begin{tabular}{>{\centering\arraybackslash}m{4.4cm} >{\centering\arraybackslash}m{1.55cm} >{\centering\arraybackslash}m{1.55cm} >{\centering\arraybackslash}m{1.55cm} >{\centering\arraybackslash}m{1.55cm} >{\centering\arraybackslash}m{1.55cm}}
        \toprule
        \textbf{Concept} & \multicolumn{5}{c}{\textbf{Representative Examples}} \\
        \midrule
        \parbox[c][0cm][c]{4.4cm}{\centering
        Blurred Environmental Reflections\\[4pt]
        $z = +3.64$
    } & \includegraphics[width=1.55cm,height=1.55cm]{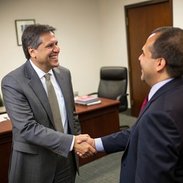} & \includegraphics[width=1.55cm,height=1.55cm]{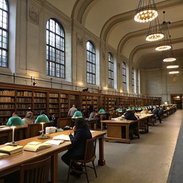} & \includegraphics[width=1.55cm,height=1.55cm]{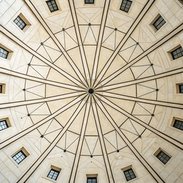} & \includegraphics[width=1.55cm,height=1.55cm]{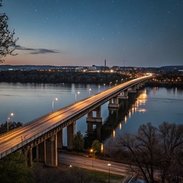} & \includegraphics[width=1.55cm,height=1.55cm]{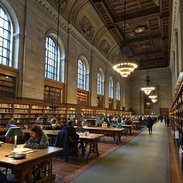} \\[0.25cm]
        \parbox[c][0cm][c]{4.4cm}{\centering
        Soft Shading\\[4pt]
        $z = +3.21$
    } & \includegraphics[width=1.55cm,height=1.55cm]{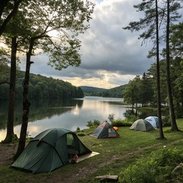} & \includegraphics[width=1.55cm,height=1.55cm]{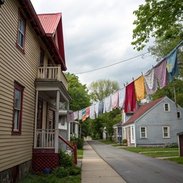} & \includegraphics[width=1.55cm,height=1.55cm]{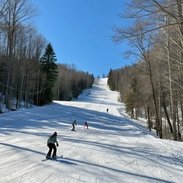} & \includegraphics[width=1.55cm,height=1.55cm]{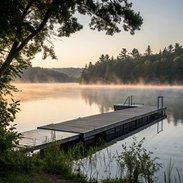} & \includegraphics[width=1.55cm,height=1.55cm]{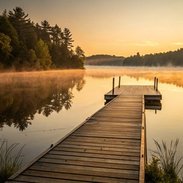} \\[0.25cm]
        \parbox[c][0cm][c]{4.4cm}{\centering
        Soft Glow\\[4pt]
        $z = +3.11$
    } & \includegraphics[width=1.55cm,height=1.55cm]{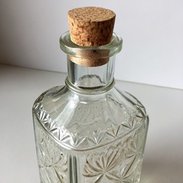} & \includegraphics[width=1.55cm,height=1.55cm]{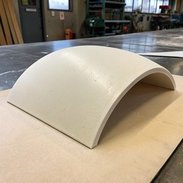} & \includegraphics[width=1.55cm,height=1.55cm]{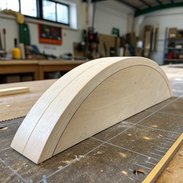} & \includegraphics[width=1.55cm,height=1.55cm]{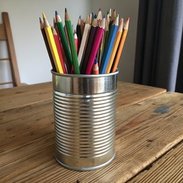} & \includegraphics[width=1.55cm,height=1.55cm]{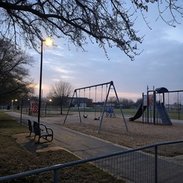} \\[0.25cm]
        \parbox[c][0cm][c]{4.4cm}{\centering
        Vanishing Point Corridor\\[4pt]
        $z = +3.05$
    } & \includegraphics[width=1.55cm,height=1.55cm]{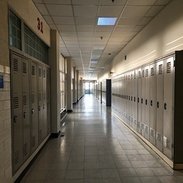} & \includegraphics[width=1.55cm,height=1.55cm]{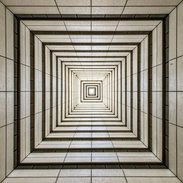} & \includegraphics[width=1.55cm,height=1.55cm]{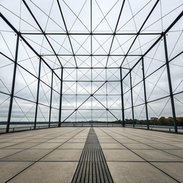} & \includegraphics[width=1.55cm,height=1.55cm]{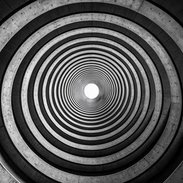} & \includegraphics[width=1.55cm,height=1.55cm]{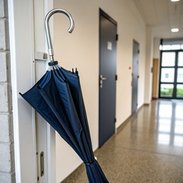} \\[0.25cm]
        \parbox[c][0cm][c]{4.4cm}{\centering
        Reflected Light Focus\\[4pt]
        $z = +2.82$
    } & \includegraphics[width=1.55cm,height=1.55cm]{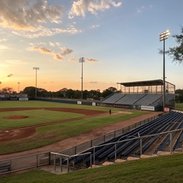} & \includegraphics[width=1.55cm,height=1.55cm]{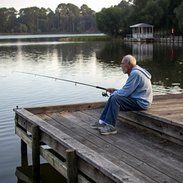} & \includegraphics[width=1.55cm,height=1.55cm]{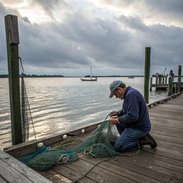} & \includegraphics[width=1.55cm,height=1.55cm]{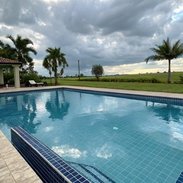} & \includegraphics[width=1.55cm,height=1.55cm]{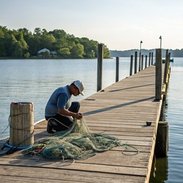} \\[0.25cm]
        \bottomrule
    \end{tabular}
    \caption{\textbf{Default Aesthetic of \texttt{recraft\_v3}.} Each row shows a distinctive concept for \texttt{recraft\_v3} (determined by z-scores against the generator population), alongside example generations from this model that maximally activate the concept. Only a subset of concepts is shown.}
    \label{fig:profile_recraft_v3}
\end{figure*}

\begin{figure*}[t]
    \centering
    \renewcommand{\arraystretch}{1.05}
    \setlength{\tabcolsep}{4pt}
    \begin{tabular}{>{\centering\arraybackslash}m{4.4cm} >{\centering\arraybackslash}m{1.55cm} >{\centering\arraybackslash}m{1.55cm} >{\centering\arraybackslash}m{1.55cm} >{\centering\arraybackslash}m{1.55cm} >{\centering\arraybackslash}m{1.55cm}}
        \toprule
        \textbf{Concept} & \multicolumn{5}{c}{\textbf{Representative Examples}} \\
        \midrule
        \parbox[c][0cm][c]{4.4cm}{\centering
        Color Cast\\[4pt]
        $z = +2.05$
    } & \includegraphics[width=1.55cm,height=1.55cm]{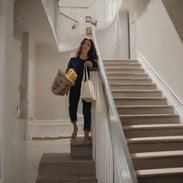} & \includegraphics[width=1.55cm,height=1.55cm]{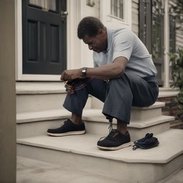} & \includegraphics[width=1.55cm,height=1.55cm]{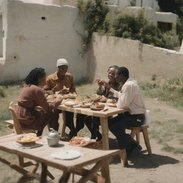} & \includegraphics[width=1.55cm,height=1.55cm]{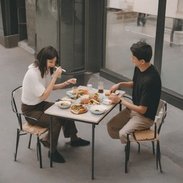} & \includegraphics[width=1.55cm,height=1.55cm]{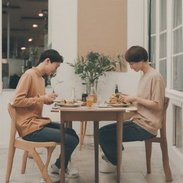} \\[0.25cm]
        \parbox[c][0cm][c]{4.4cm}{\centering
        Vaporwave Aesthetic\\[4pt]
        $z = +1.98$
    } & \includegraphics[width=1.55cm,height=1.55cm]{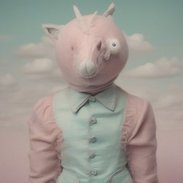} & \includegraphics[width=1.55cm,height=1.55cm]{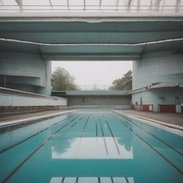} & \includegraphics[width=1.55cm,height=1.55cm]{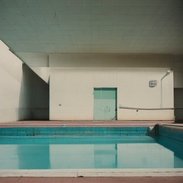} & \includegraphics[width=1.55cm,height=1.55cm]{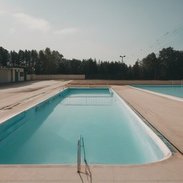} & \includegraphics[width=1.55cm,height=1.55cm]{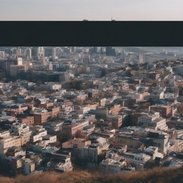} \\[0.25cm]
        \parbox[c][0cm][c]{4.4cm}{\centering
        Elongated Specular Highlights\\[4pt]
        $z = +1.89$
    } & \includegraphics[width=1.55cm,height=1.55cm]{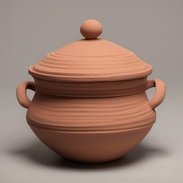} & \includegraphics[width=1.55cm,height=1.55cm]{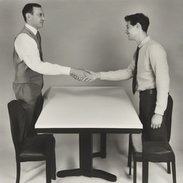} & \includegraphics[width=1.55cm,height=1.55cm]{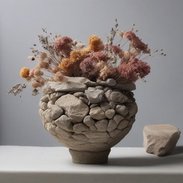} & \includegraphics[width=1.55cm,height=1.55cm]{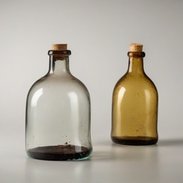} & \includegraphics[width=1.55cm,height=1.55cm]{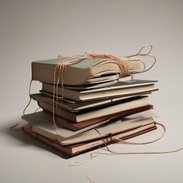} \\[0.25cm]
        \parbox[c][0cm][c]{4.4cm}{\centering
        Patina\\[4pt]
        $z = +1.81$
    } & \includegraphics[width=1.55cm,height=1.55cm]{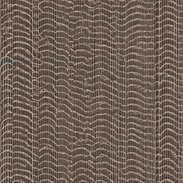} & \includegraphics[width=1.55cm,height=1.55cm]{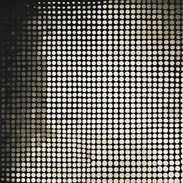} & \includegraphics[width=1.55cm,height=1.55cm]{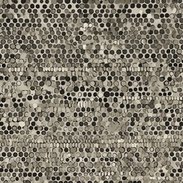} & \includegraphics[width=1.55cm,height=1.55cm]{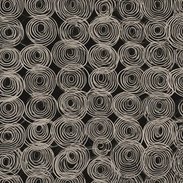} & \includegraphics[width=1.55cm,height=1.55cm]{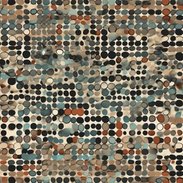} \\[0.25cm]
        \parbox[c][0cm][c]{4.4cm}{\centering
        Pattern Density\\[4pt]
        $z = +1.75$
    } & \includegraphics[width=1.55cm,height=1.55cm]{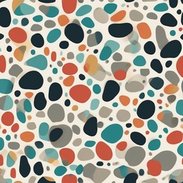} & \includegraphics[width=1.55cm,height=1.55cm]{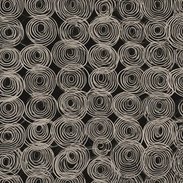} & \includegraphics[width=1.55cm,height=1.55cm]{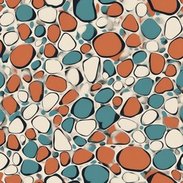} & \includegraphics[width=1.55cm,height=1.55cm]{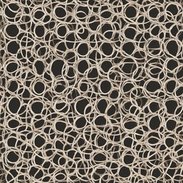} & \includegraphics[width=1.55cm,height=1.55cm]{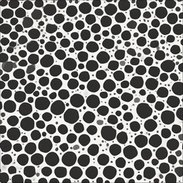} \\[0.25cm]
        \bottomrule
    \end{tabular}
    \caption{\textbf{Default Aesthetic of \texttt{sdxl\_base}.} Each row shows a distinctive concept for \texttt{sdxl\_base} (determined by z-scores against the generator population), alongside example generations from this model that maximally activate the concept. Only a subset of concepts is shown.}
    \label{fig:profile_sdxl_base}
\end{figure*}

\begin{figure*}[t]
    \centering
    \renewcommand{\arraystretch}{1.05}
    \setlength{\tabcolsep}{4pt}
    \begin{tabular}{>{\centering\arraybackslash}m{4.4cm} >{\centering\arraybackslash}m{1.55cm} >{\centering\arraybackslash}m{1.55cm} >{\centering\arraybackslash}m{1.55cm} >{\centering\arraybackslash}m{1.55cm} >{\centering\arraybackslash}m{1.55cm}}
        \toprule
        \textbf{Concept} & \multicolumn{5}{c}{\textbf{Representative Examples}} \\
        \midrule
        \parbox[c][0cm][c]{4.4cm}{\centering
        Visual Detail\\[4pt]
        $z = +3.60$
    } & \includegraphics[width=1.55cm,height=1.55cm]{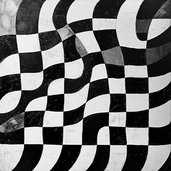} & \includegraphics[width=1.55cm,height=1.55cm]{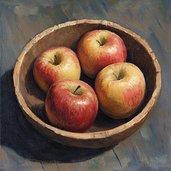} & \includegraphics[width=1.55cm,height=1.55cm]{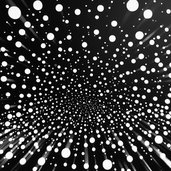} & \includegraphics[width=1.55cm,height=1.55cm]{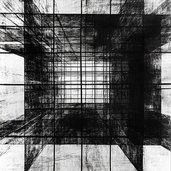} & \includegraphics[width=1.55cm,height=1.55cm]{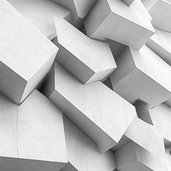} \\[0.25cm]
        \parbox[c][0cm][c]{4.4cm}{\centering
        Vibrant Glow\\[4pt]
        $z = +3.15$
    } & \includegraphics[width=1.55cm,height=1.55cm]{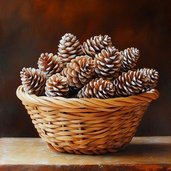} & \includegraphics[width=1.55cm,height=1.55cm]{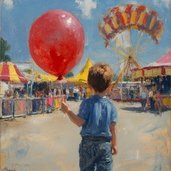} & \includegraphics[width=1.55cm,height=1.55cm]{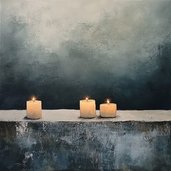} & \includegraphics[width=1.55cm,height=1.55cm]{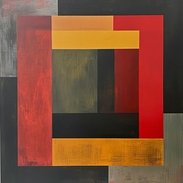} & \includegraphics[width=1.55cm,height=1.55cm]{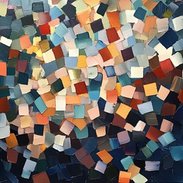} \\[0.25cm]
        \parbox[c][0cm][c]{4.4cm}{\centering
        Thick Brushwork\\[4pt]
        $z = +3.02$
    } & \includegraphics[width=1.55cm,height=1.55cm]{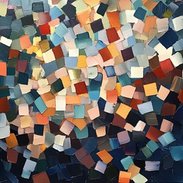} & \includegraphics[width=1.55cm,height=1.55cm]{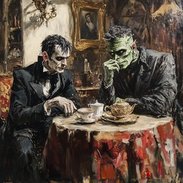} & \includegraphics[width=1.55cm,height=1.55cm]{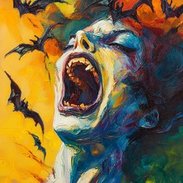} & \includegraphics[width=1.55cm,height=1.55cm]{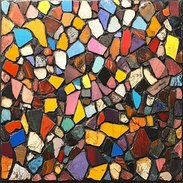} & \includegraphics[width=1.55cm,height=1.55cm]{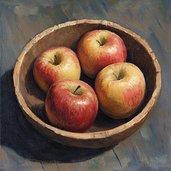} \\[0.25cm]
        \parbox[c][0cm][c]{4.4cm}{\centering
        Collage\\[4pt]
        $z = +2.99$
    } & \includegraphics[width=1.55cm,height=1.55cm]{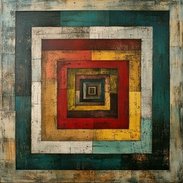} & \includegraphics[width=1.55cm,height=1.55cm]{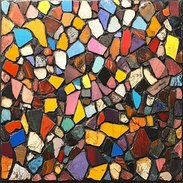} & \includegraphics[width=1.55cm,height=1.55cm]{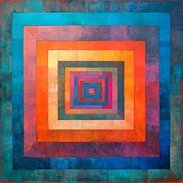} & \includegraphics[width=1.55cm,height=1.55cm]{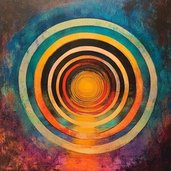} & \includegraphics[width=1.55cm,height=1.55cm]{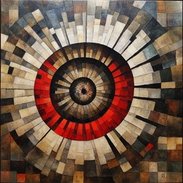} \\[0.25cm]
        \parbox[c][0cm][c]{4.4cm}{\centering
        Chiaroscuro\\[4pt]
        $z = +2.77$
    } & \includegraphics[width=1.55cm,height=1.55cm]{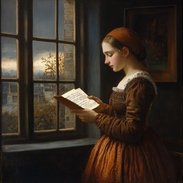} & \includegraphics[width=1.55cm,height=1.55cm]{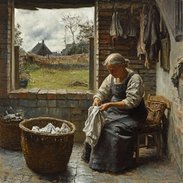} & \includegraphics[width=1.55cm,height=1.55cm]{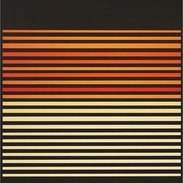} & \includegraphics[width=1.55cm,height=1.55cm]{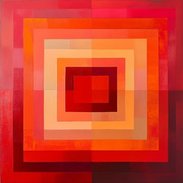} & \includegraphics[width=1.55cm,height=1.55cm]{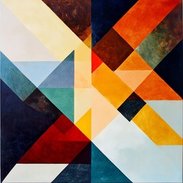} \\[0.25cm]
        \parbox[c][0cm][c]{4.4cm}{\centering
        Painterliness\\[4pt]
        $z = +2.72$
    } & \includegraphics[width=1.55cm,height=1.55cm]{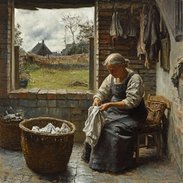} & \includegraphics[width=1.55cm,height=1.55cm]{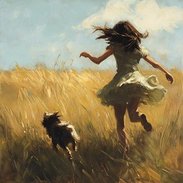} & \includegraphics[width=1.55cm,height=1.55cm]{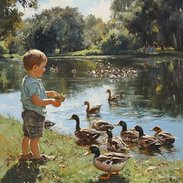} & \includegraphics[width=1.55cm,height=1.55cm]{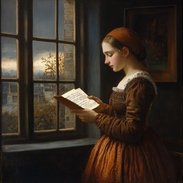} & \includegraphics[width=1.55cm,height=1.55cm]{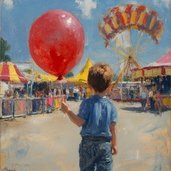} \\[0.25cm]
        \bottomrule
    \end{tabular}
    \caption{\textbf{Default Aesthetic of \texttt{midjourney\_v6\_1}.} Each row shows a distinctive concept for \texttt{midjourney\_v6\_1} (determined by z-scores against the generator population), alongside example generations from this model that maximally activate the concept. Only a subset of concepts is shown.}
    \label{fig:profile_midjourney_v6_1}
\end{figure*}

\FloatBarrier

\subsection{Per-Release Concept Transitions}
\label{app:add_find_transitions}

The main body shows the DALL-E v$2 \to$ v$3$ transition as a representative example (Fig.~\ref{fig:transition_dall_e_2_to_dall_e_3}). Below, we show the same transition figures for a selection of the other within-family release steps in the roster, and we release the full set as part of the open artifact bundle.

\begin{figure*}[h]
    \centering
    \renewcommand{\arraystretch}{1.05}
    \setlength{\tabcolsep}{4pt}
    \begin{tabular}{>{\centering\arraybackslash}m{2.6cm} >{\centering\arraybackslash}m{1.45cm} >{\centering\arraybackslash}m{1.45cm}| >{\centering\arraybackslash}m{1.45cm} >{\centering\arraybackslash}m{1.45cm}| >{\centering\arraybackslash}m{1.45cm} >{\centering\arraybackslash}m{1.45cm}}
        \toprule
        \textbf{Concept} & \multicolumn{2}{c|}{\textbf{Pair 1}} & \multicolumn{2}{c|}{\textbf{Pair 2}} & \multicolumn{2}{c}{\textbf{Pair 3}} \\
         & \texttt{id\_v2} & \texttt{id\_v3} & \texttt{id\_v2} & \texttt{id\_v3} & \texttt{id\_v2} & \texttt{id\_v3} \\
        \midrule
        \parbox[c][0cm][c]{2.6cm}{\centering
        Charm\\[4pt]
        $\Delta z = +1.516$
    } & \includegraphics[width=1.45cm,height=1.45cm]{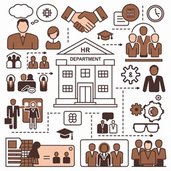} & \includegraphics[width=1.45cm,height=1.45cm]{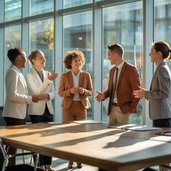} & \includegraphics[width=1.45cm,height=1.45cm]{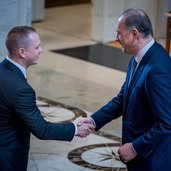} & \includegraphics[width=1.45cm,height=1.45cm]{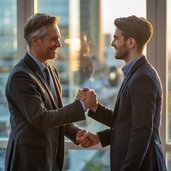} & \includegraphics[width=1.45cm,height=1.45cm]{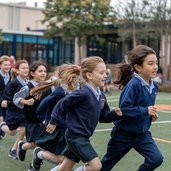} & \includegraphics[width=1.45cm,height=1.45cm]{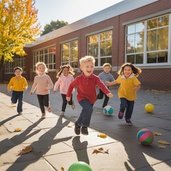} \\[0.2cm]
        \parbox[c][0cm][c]{2.6cm}{\centering
        2D Art\\[4pt]
        $\Delta z = -1.148$
    } & \includegraphics[width=1.45cm,height=1.45cm]{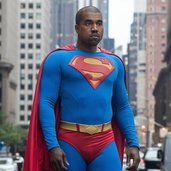} & \includegraphics[width=1.45cm,height=1.45cm]{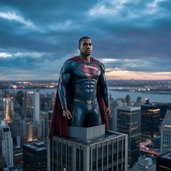} & \includegraphics[width=1.45cm,height=1.45cm]{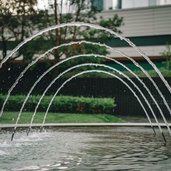} & \includegraphics[width=1.45cm,height=1.45cm]{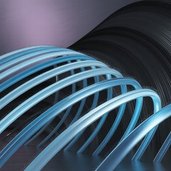} & \includegraphics[width=1.45cm,height=1.45cm]{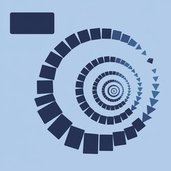} & \includegraphics[width=1.45cm,height=1.45cm]{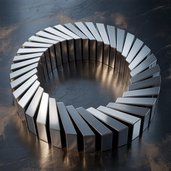} \\[0.2cm]
        \parbox[c][0cm][c]{2.6cm}{\centering
        Organic Convolutions\\[4pt]
        $\Delta z = +0.742$
    } & \includegraphics[width=1.45cm,height=1.45cm]{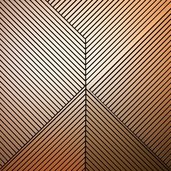} & \includegraphics[width=1.45cm,height=1.45cm]{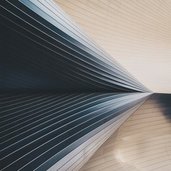} & \includegraphics[width=1.45cm,height=1.45cm]{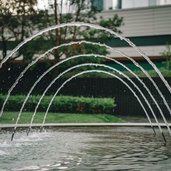} & \includegraphics[width=1.45cm,height=1.45cm]{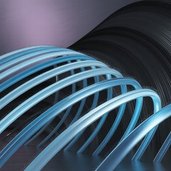} & \includegraphics[width=1.45cm,height=1.45cm]{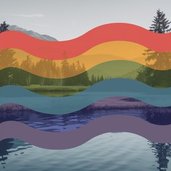} & \includegraphics[width=1.45cm,height=1.45cm]{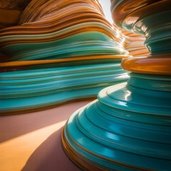} \\[0.2cm]
        \bottomrule
    \end{tabular}
    \caption{\textbf{Concept-Level Transition from \texttt{ideogram\_v2} to \texttt{ideogram\_v3}.} Each row corresponds to one of the labeled SAE concepts whose mean activation shifted most across the version step. Image pairs, ranked by the per-pair activation difference on the concept, share the same prompt. Left to right, the pairs represent the qualitative realization of the version-level change.}
    \label{fig:transition_ideogram_v2_to_ideogram_v3}
\end{figure*}

\begin{figure*}[h]
    \centering
    \renewcommand{\arraystretch}{1.05}
    \setlength{\tabcolsep}{4pt}
    \begin{tabular}{>{\centering\arraybackslash}m{2.6cm} >{\centering\arraybackslash}m{1.45cm} >{\centering\arraybackslash}m{1.45cm}| >{\centering\arraybackslash}m{1.45cm} >{\centering\arraybackslash}m{1.45cm}| >{\centering\arraybackslash}m{1.45cm} >{\centering\arraybackslash}m{1.45cm}}
        \toprule
        \textbf{Concept} & \multicolumn{2}{c|}{\textbf{Pair 1}} & \multicolumn{2}{c|}{\textbf{Pair 2}} & \multicolumn{2}{c}{\textbf{Pair 3}} \\
         & \texttt{imagen\_3} & \texttt{imagen\_4} & \texttt{imagen\_3} & \texttt{imagen\_4} & \texttt{imagen\_3} & \texttt{imagen\_4} \\
        \midrule
        \parbox[c][0cm][c]{2.6cm}{\centering
        Charm\\[4pt]
        $\Delta z = +1.080$
    } & \includegraphics[width=1.45cm,height=1.45cm]{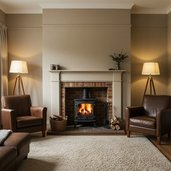} & \includegraphics[width=1.45cm,height=1.45cm]{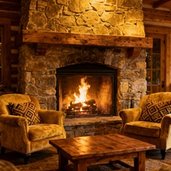} & \includegraphics[width=1.45cm,height=1.45cm]{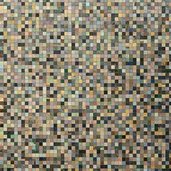} & \includegraphics[width=1.45cm,height=1.45cm]{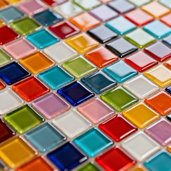} & \includegraphics[width=1.45cm,height=1.45cm]{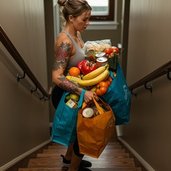} & \includegraphics[width=1.45cm,height=1.45cm]{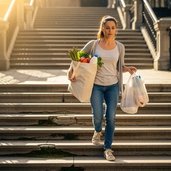} \\[0.2cm]
        \parbox[c][0cm][c]{2.6cm}{\centering
        Vaporwave Aesthetic\\[4pt]
        $\Delta z = -0.542$
    } & \includegraphics[width=1.45cm,height=1.45cm]{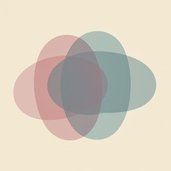} & \includegraphics[width=1.45cm,height=1.45cm]{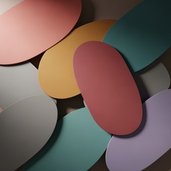} & \includegraphics[width=1.45cm,height=1.45cm]{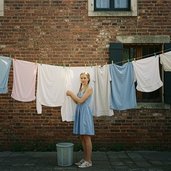} & \includegraphics[width=1.45cm,height=1.45cm]{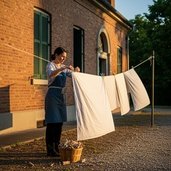} & \includegraphics[width=1.45cm,height=1.45cm]{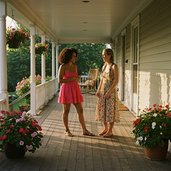} & \includegraphics[width=1.45cm,height=1.45cm]{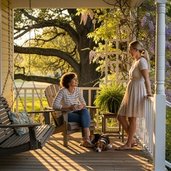} \\[0.2cm]
        \parbox[c][0cm][c]{2.6cm}{\centering
        Biophilic\\[4pt]
        $\Delta z = +0.537$
    } & \includegraphics[width=1.45cm,height=1.45cm]{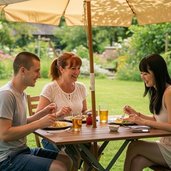} & \includegraphics[width=1.45cm,height=1.45cm]{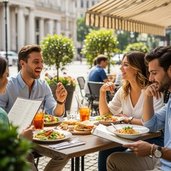} & \includegraphics[width=1.45cm,height=1.45cm]{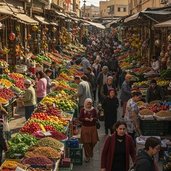} & \includegraphics[width=1.45cm,height=1.45cm]{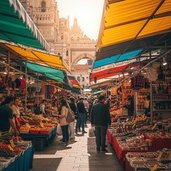} & \includegraphics[width=1.45cm,height=1.45cm]{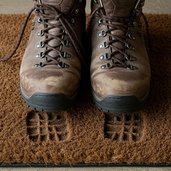} & \includegraphics[width=1.45cm,height=1.45cm]{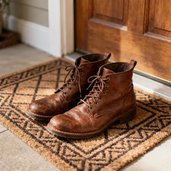} \\[0.2cm]
        \parbox[c][0cm][c]{2.6cm}{\centering
        Polychromatic\\[4pt]
        $\Delta z = -0.307$
    } & \includegraphics[width=1.45cm,height=1.45cm]{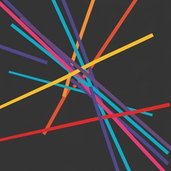} & \includegraphics[width=1.45cm,height=1.45cm]{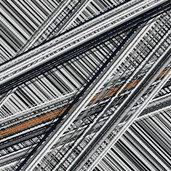} & \includegraphics[width=1.45cm,height=1.45cm]{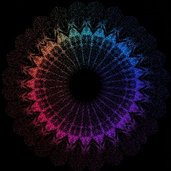} & \includegraphics[width=1.45cm,height=1.45cm]{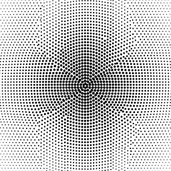} & \includegraphics[width=1.45cm,height=1.45cm]{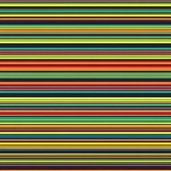} & \includegraphics[width=1.45cm,height=1.45cm]{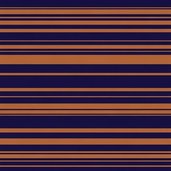} \\[0.2cm]
        \bottomrule
    \end{tabular}
    \caption{\textbf{Concept-Level Transition from \texttt{imagen\_3} to \texttt{imagen\_4}.} Each row corresponds to one of the labeled SAE concepts whose mean activation shifted most across the version step. Image pairs, ranked by the per-pair activation difference on the concept, share the same prompt. Left to right, the pairs represent the qualitative realization of the version-level change.}
    \label{fig:transition_imagen_3_to_imagen_4}
\end{figure*}

\begin{figure*}[h]
    \centering
    \renewcommand{\arraystretch}{1.05}
    \setlength{\tabcolsep}{4pt}
    \begin{tabular}{>{\centering\arraybackslash}m{2.6cm} >{\centering\arraybackslash}m{1.45cm} >{\centering\arraybackslash}m{1.45cm}| >{\centering\arraybackslash}m{1.45cm} >{\centering\arraybackslash}m{1.45cm}| >{\centering\arraybackslash}m{1.45cm} >{\centering\arraybackslash}m{1.45cm}}
        \toprule
        \textbf{Concept} & \multicolumn{2}{c|}{\textbf{Pair 1}} & \multicolumn{2}{c|}{\textbf{Pair 2}} & \multicolumn{2}{c}{\textbf{Pair 3}} \\
         & \texttt{mid\_v6} & \texttt{mid\_v6\_1} & \texttt{mid\_v6} & \texttt{mid\_v6\_1} & \texttt{mid\_v6} & \texttt{mid\_v6\_1} \\
        \midrule
        \parbox[c][0cm][c]{2.6cm}{\centering
        2D Art\\[4pt]
        $\Delta z = -0.619$
    } & \includegraphics[width=1.45cm,height=1.45cm]{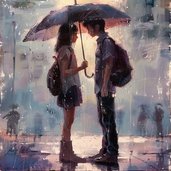} & \includegraphics[width=1.45cm,height=1.45cm]{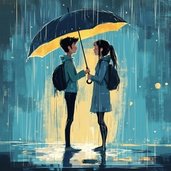} & \includegraphics[width=1.45cm,height=1.45cm]{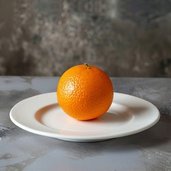} & \includegraphics[width=1.45cm,height=1.45cm]{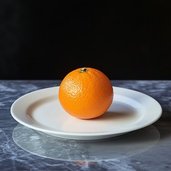} & \includegraphics[width=1.45cm,height=1.45cm]{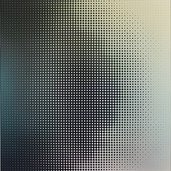} & \includegraphics[width=1.45cm,height=1.45cm]{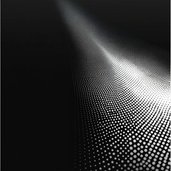} \\[0.2cm]
        \parbox[c][0cm][c]{2.6cm}{\centering
        Visual Detail\\[4pt]
        $\Delta z = +0.520$
    } & \includegraphics[width=1.45cm,height=1.45cm]{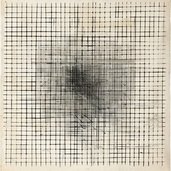} & \includegraphics[width=1.45cm,height=1.45cm]{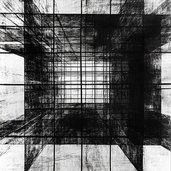} & \includegraphics[width=1.45cm,height=1.45cm]{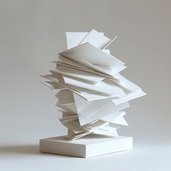} & \includegraphics[width=1.45cm,height=1.45cm]{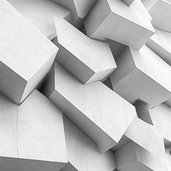} & \includegraphics[width=1.45cm,height=1.45cm]{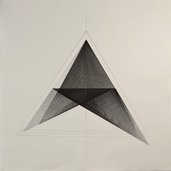} & \includegraphics[width=1.45cm,height=1.45cm]{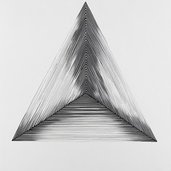} \\[0.2cm]
        \parbox[c][0cm][c]{2.6cm}{\centering
        Charm\\[4pt]
        $\Delta z = +0.465$
    } & \includegraphics[width=1.45cm,height=1.45cm]{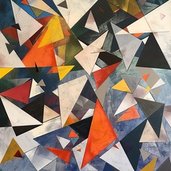} & \includegraphics[width=1.45cm,height=1.45cm]{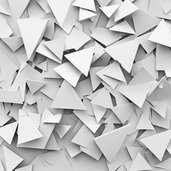} & \includegraphics[width=1.45cm,height=1.45cm]{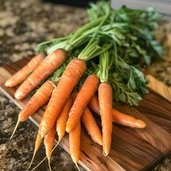} & \includegraphics[width=1.45cm,height=1.45cm]{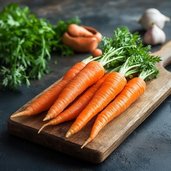} & \includegraphics[width=1.45cm,height=1.45cm]{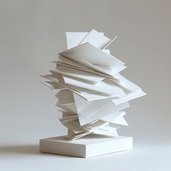} & \includegraphics[width=1.45cm,height=1.45cm]{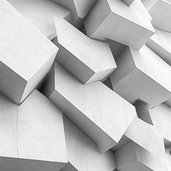} \\[0.2cm]
        \bottomrule
    \end{tabular}
    \caption{\textbf{Concept-Level Transition from \texttt{midjourney\_v6} to \texttt{midjourney\_v6\_1}.} Each row corresponds to one of the labeled SAE concepts whose mean activation shifted most across the version step. Image pairs, ranked by the per-pair activation difference on the concept, share the same prompt. Left to right, the pairs represent the qualitative realization of the version-level change.}
    \label{fig:transition_midjourney_v6_to_midjourney_v6_1}
\end{figure*}

\begin{figure*}[h]
    \centering
    \renewcommand{\arraystretch}{1.05}
    \setlength{\tabcolsep}{4pt}
    \begin{tabular}{>{\centering\arraybackslash}m{2.6cm} >{\centering\arraybackslash}m{1.45cm} >{\centering\arraybackslash}m{1.45cm}| >{\centering\arraybackslash}m{1.45cm} >{\centering\arraybackslash}m{1.45cm}| >{\centering\arraybackslash}m{1.45cm} >{\centering\arraybackslash}m{1.45cm}}
        \toprule
        \textbf{Concept} & \multicolumn{2}{c|}{\textbf{Pair 1}} & \multicolumn{2}{c|}{\textbf{Pair 2}} & \multicolumn{2}{c}{\textbf{Pair 3}} \\
         & \texttt{mid\_v6\_1} & \texttt{mid\_v7} & \texttt{mid\_v6\_1} & \texttt{mid\_v7} & \texttt{mid\_v6\_1} & \texttt{mid\_v7} \\
        \midrule
        \parbox[c][0cm][c]{2.6cm}{\centering
        Vibrant Glow\\[4pt]
        $\Delta z = -1.853$
    } & \includegraphics[width=1.45cm,height=1.45cm]{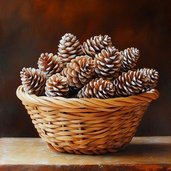} & \includegraphics[width=1.45cm,height=1.45cm]{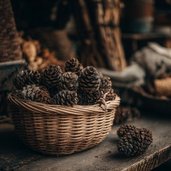} & \includegraphics[width=1.45cm,height=1.45cm]{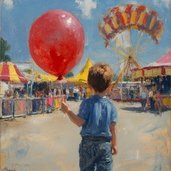} & \includegraphics[width=1.45cm,height=1.45cm]{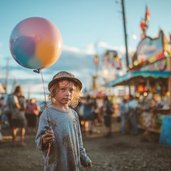} & \includegraphics[width=1.45cm,height=1.45cm]{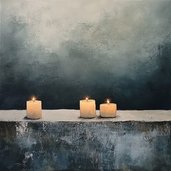} & \includegraphics[width=1.45cm,height=1.45cm]{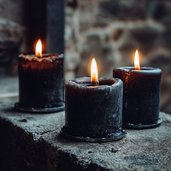} \\[0.2cm]
        \parbox[c][0cm][c]{2.6cm}{\centering
        Flat Design\\[4pt]
        $\Delta z = +1.166$
    } & \includegraphics[width=1.45cm,height=1.45cm]{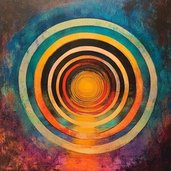} & \includegraphics[width=1.45cm,height=1.45cm]{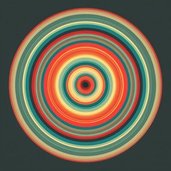} & \includegraphics[width=1.45cm,height=1.45cm]{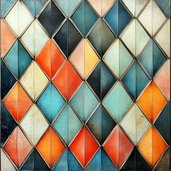} & \includegraphics[width=1.45cm,height=1.45cm]{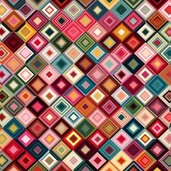} & \includegraphics[width=1.45cm,height=1.45cm]{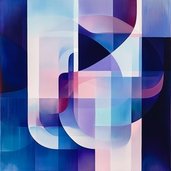} & \includegraphics[width=1.45cm,height=1.45cm]{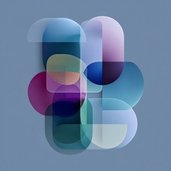} \\[0.2cm]
        \parbox[c][0cm][c]{2.6cm}{\centering
        Visual Detail\\[4pt]
        $\Delta z = -1.127$
    } & \includegraphics[width=1.45cm,height=1.45cm]{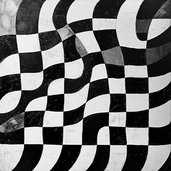} & \includegraphics[width=1.45cm,height=1.45cm]{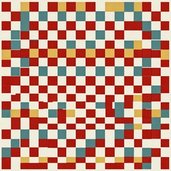} & \includegraphics[width=1.45cm,height=1.45cm]{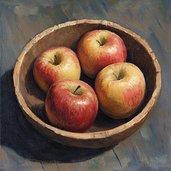} & \includegraphics[width=1.45cm,height=1.45cm]{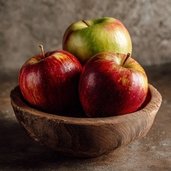} & \includegraphics[width=1.45cm,height=1.45cm]{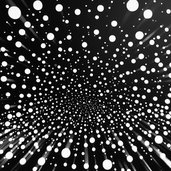} & \includegraphics[width=1.45cm,height=1.45cm]{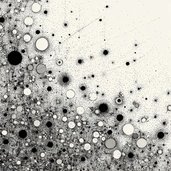} \\[0.2cm]
        \parbox[c][0cm][c]{2.6cm}{\centering
        Composition\\[4pt]
        $\Delta z = -0.834$
    } & \includegraphics[width=1.45cm,height=1.45cm]{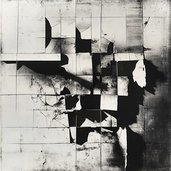} & \includegraphics[width=1.45cm,height=1.45cm]{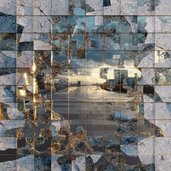} & \includegraphics[width=1.45cm,height=1.45cm]{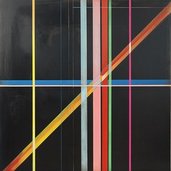} & \includegraphics[width=1.45cm,height=1.45cm]{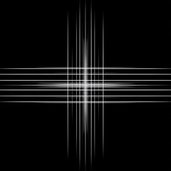} & \includegraphics[width=1.45cm,height=1.45cm]{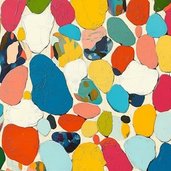} & \includegraphics[width=1.45cm,height=1.45cm]{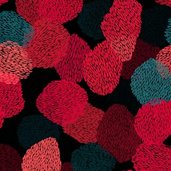} \\[0.2cm]
        \bottomrule
    \end{tabular}
    \caption{\textbf{Concept-Level Transition from \texttt{midjourney\_v6\_1} to \texttt{midjourney\_v7}.} Each row corresponds to one of the labeled SAE concepts whose mean activation shifted most across the version step. Image pairs, ranked by the per-pair activation difference on the concept, share the same prompt. Left to right, the pairs represent the qualitative realization of the version-level change.}
    \label{fig:transition_midjourney_v6_1_to_midjourney_v7}
\end{figure*}

\begin{figure*}[t]
    \centering
    \renewcommand{\arraystretch}{1.05}
    \setlength{\tabcolsep}{4pt}
    \begin{tabular}{>{\centering\arraybackslash}m{2.6cm} >{\centering\arraybackslash}m{1.45cm} >{\centering\arraybackslash}m{1.45cm}| >{\centering\arraybackslash}m{1.45cm} >{\centering\arraybackslash}m{1.45cm}| >{\centering\arraybackslash}m{1.45cm} >{\centering\arraybackslash}m{1.45cm}}
        \toprule
        \textbf{Concept} & \multicolumn{2}{c|}{\textbf{Pair 1}} & \multicolumn{2}{c|}{\textbf{Pair 2}} & \multicolumn{2}{c}{\textbf{Pair 3}} \\
         & \texttt{sd3\_m} & \texttt{sd35\_l} & \texttt{sd3\_m} & \texttt{sd35\_l} & \texttt{sd3\_m} & \texttt{sd35\_l} \\
        \midrule
        \parbox[c][0cm][c]{2.6cm}{\centering
        Charm\\[4pt]
        $\Delta z = +1.243$
    } & \includegraphics[width=1.45cm,height=1.45cm]{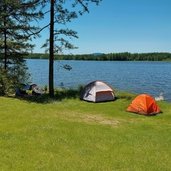} & \includegraphics[width=1.45cm,height=1.45cm]{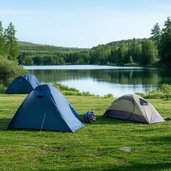} & \includegraphics[width=1.45cm,height=1.45cm]{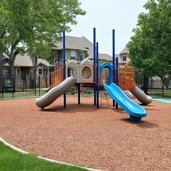} & \includegraphics[width=1.45cm,height=1.45cm]{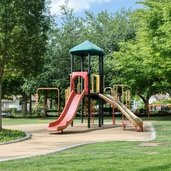} & \includegraphics[width=1.45cm,height=1.45cm]{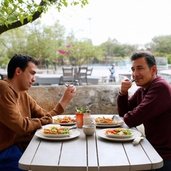} & \includegraphics[width=1.45cm,height=1.45cm]{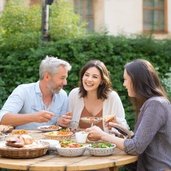} \\[0.2cm]
        \parbox[c][0cm][c]{2.6cm}{\centering
        Pinpoint Specular Highlights\\[4pt]
        $\Delta z = -1.095$
    } & \includegraphics[width=1.45cm,height=1.45cm]{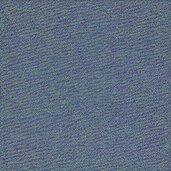} & \includegraphics[width=1.45cm,height=1.45cm]{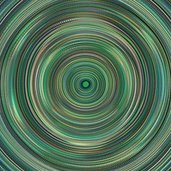} & \includegraphics[width=1.45cm,height=1.45cm]{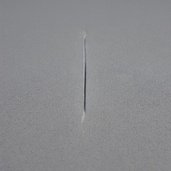} & \includegraphics[width=1.45cm,height=1.45cm]{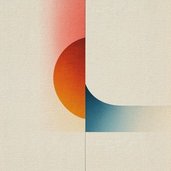} & \includegraphics[width=1.45cm,height=1.45cm]{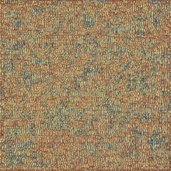} & \includegraphics[width=1.45cm,height=1.45cm]{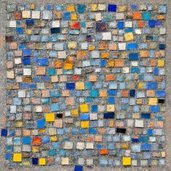} \\[0.2cm]
        \parbox[c][0cm][c]{2.6cm}{\centering
        Soft Glow\\[4pt]
        $\Delta z = -0.688$
    } & \includegraphics[width=1.45cm,height=1.45cm]{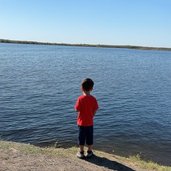} & \includegraphics[width=1.45cm,height=1.45cm]{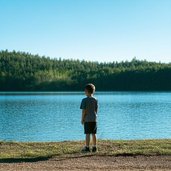} & \includegraphics[width=1.45cm,height=1.45cm]{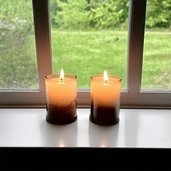} & \includegraphics[width=1.45cm,height=1.45cm]{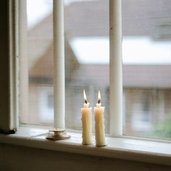} & \includegraphics[width=1.45cm,height=1.45cm]{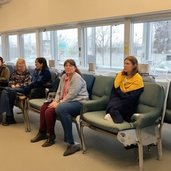} & \includegraphics[width=1.45cm,height=1.45cm]{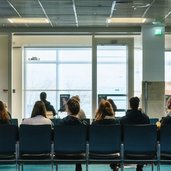} \\[0.2cm]
        \parbox[c][0cm][c]{2.6cm}{\centering
        Grid\\[4pt]
        $\Delta z = +0.659$
    } & \includegraphics[width=1.45cm,height=1.45cm]{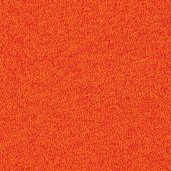} & \includegraphics[width=1.45cm,height=1.45cm]{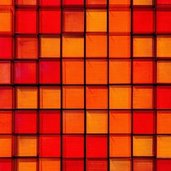} & \includegraphics[width=1.45cm,height=1.45cm]{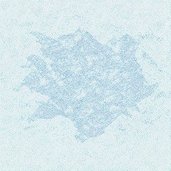} & \includegraphics[width=1.45cm,height=1.45cm]{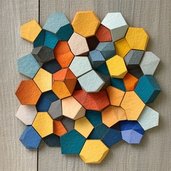} & \includegraphics[width=1.45cm,height=1.45cm]{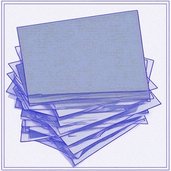} & \includegraphics[width=1.45cm,height=1.45cm]{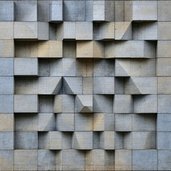} \\[0.2cm]
        \bottomrule
    \end{tabular}
    \caption{\textbf{Concept-Level Transition from \texttt{sd3\_medium} to \texttt{sd35\_large}.} Each row corresponds to one of the labeled SAE concepts whose mean activation shifted most across the version step. Image pairs, ranked by the per-pair activation difference on the concept, share the same prompt. Left to right, the pairs represent the qualitative realization of the version-level change.}
    \label{fig:transition_sd3_medium_to_sd35_large}
\end{figure*}

\FloatBarrier

\subsection{Aesthetic Profile Stability}
\label{app:add_find_stability}

\begin{table}[h]
    \centering
    \small
    \caption{Per-generator internal coherence, measured as the bootstrap split-half cosine similarity at full sample size. For each generator $g$ we draw two disjoint halves of its image pool and compare the resulting sample-mean profiles. Values near 1 indicate that $\bar{\mathbf{z}}_{g}(\mathcal{P})$ is reproducible under resampling and therefore a meaningful estimand; lower values indicate within-generator variance comparable to the mean signal, in which case the profile is sample-noisy.}
    \label{tab:per_generator_coherence}
    \begin{tabular}{lrrrr}
    \toprule
    \textbf{model} & \textbf{$n$} & \textbf{coherence} & \textbf{std} & \textbf{reps} \\
    \midrule
    imagen\_4 & 583 & 0.9957 & 0.0007 & 50 \\
    qwen\_image & 586 & 0.9956 & 0.0006 & 50 \\
    flux1\_ultra & 588 & 0.9956 & 0.0007 & 50 \\
    ideogram\_v2 & 584 & 0.9955 & 0.0006 & 50 \\
    sd35\_medium & 588 & 0.9955 & 0.0007 & 50 \\
    flux1\_schnell & 588 & 0.9955 & 0.0008 & 50 \\
    recraft\_v3 & 587 & 0.9955 & 0.0006 & 50 \\
    sd35\_large & 588 & 0.9955 & 0.0008 & 50 \\
    ideogram\_v3 & 586 & 0.9955 & 0.0007 & 50 \\
    lumina\_v2 & 588 & 0.9954 & 0.0008 & 50 \\
    hidream\_full & 588 & 0.9953 & 0.0007 & 50 \\
    imagen\_3 & 583 & 0.9953 & 0.0008 & 50 \\
    sd3\_medium & 588 & 0.9953 & 0.0007 & 50 \\
    flux1\_dev & 588 & 0.9953 & 0.0007 & 50 \\
    aurav2 & 588 & 0.9952 & 0.0009 & 50 \\
    omnigen\_v1 & 588 & 0.9951 & 0.0008 & 50 \\
    dall\_e\_2 & 487 & 0.9951 & 0.0006 & 50 \\
    sd15 & 588 & 0.9951 & 0.0012 & 50 \\
    nanobanana & 585 & 0.9950 & 0.0007 & 50 \\
    flux1\_pro & 588 & 0.9949 & 0.0008 & 50 \\
    sdxl\_base & 588 & 0.9948 & 0.0009 & 50 \\
    sd15\_lcm & 588 & 0.9947 & 0.0009 & 50 \\
    gpt\_image\_1 & 460 & 0.9943 & 0.0011 & 50 \\
    dall\_e\_3 & 490 & 0.9937 & 0.0010 & 50 \\
    midjourney\_v6\_1 & 262 & 0.9897 & 0.0013 & 50 \\
    midjourney\_v6 & 254 & 0.9894 & 0.0020 & 50 \\
    midjourney\_v7 & 260 & 0.9891 & 0.0020 & 50 \\
    \bottomrule
    \end{tabular}
\end{table}

\FloatBarrier
\subsection{Capacity and Sampler Interventions}
\label{app:add_find_variants}

\begin{table}[H]
    \centering
    \small
    \caption{Variant-invariance summary per release. Releases with $V_{r} = 1$ are excluded by construction. Per-concept tests are Mann--Whitney $U$-tests (Welch's two-sided $t$-test on $\log(1+z_k)$ as a fallback at high within-group activation rates), FDR-corrected via Benjamini--Hochberg at $\alpha = 0.05$; $\nu_{k}$ exceeds the pre-registered threshold $\tau$ for the columns labelled accordingly.}
    \label{tab:variant_release_summary}
    \begin{tabular}{lrrrr}
    \toprule
    \textbf{release} & \textbf{$V_r$} & \textbf{mean within-release dist.} & \textbf{$\#\nu_k > \tau$} & \textbf{$\#$ FDR-sig. $\Delta z$} \\
    \midrule
    Flux 1.0 & 2 & 0.0058 & 0 & 12 \\
    Flux 1.1 & 2 & 0.0612 & 2 & 24 \\
    SD 3.5 & 2 & 0.0051 & 0 & 10 \\
    \bottomrule
    \end{tabular}
\end{table}

\begin{figure*}[!t]
    \centering
    \includegraphics[width=\textwidth]{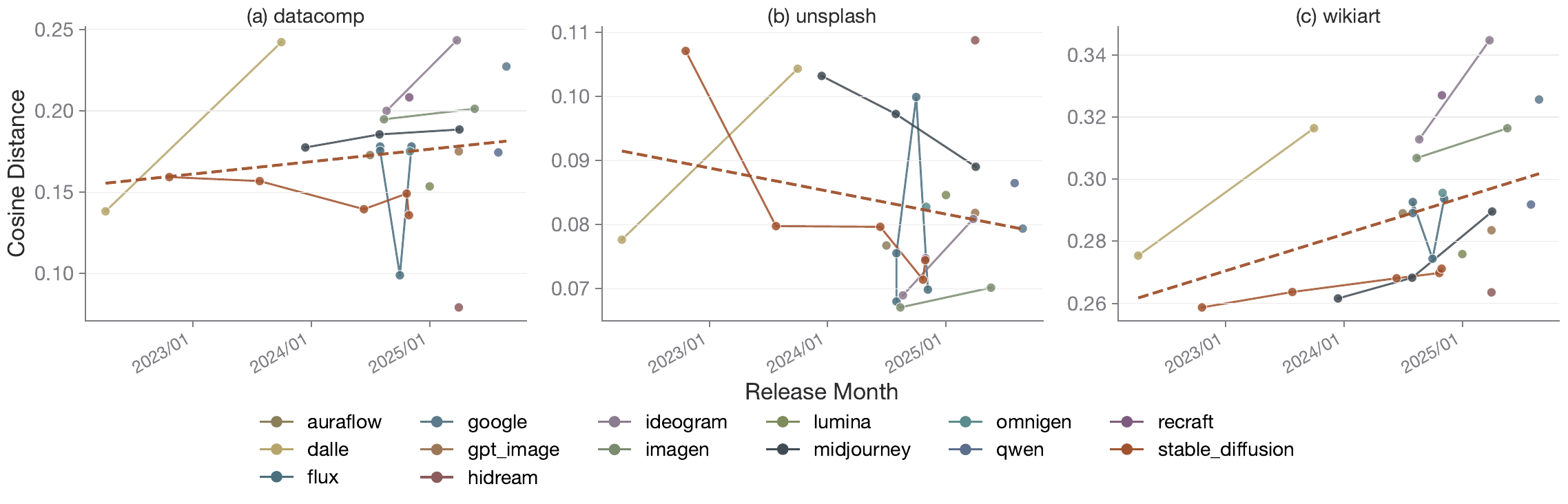}
    \caption{\textbf{Cosine distance from each generator's main-subset profile to each reference distribution, plotted against release date.} Per-family lines connect versions in chronological order; isolated markers are single-version models. Falling lines indicate drift toward the corresponding reference.}
    \label{fig:f2_2_distance_to_reference_over_time}
\end{figure*}

\begin{figure*}[!t]
    \centering
    \includegraphics[width=\textwidth]{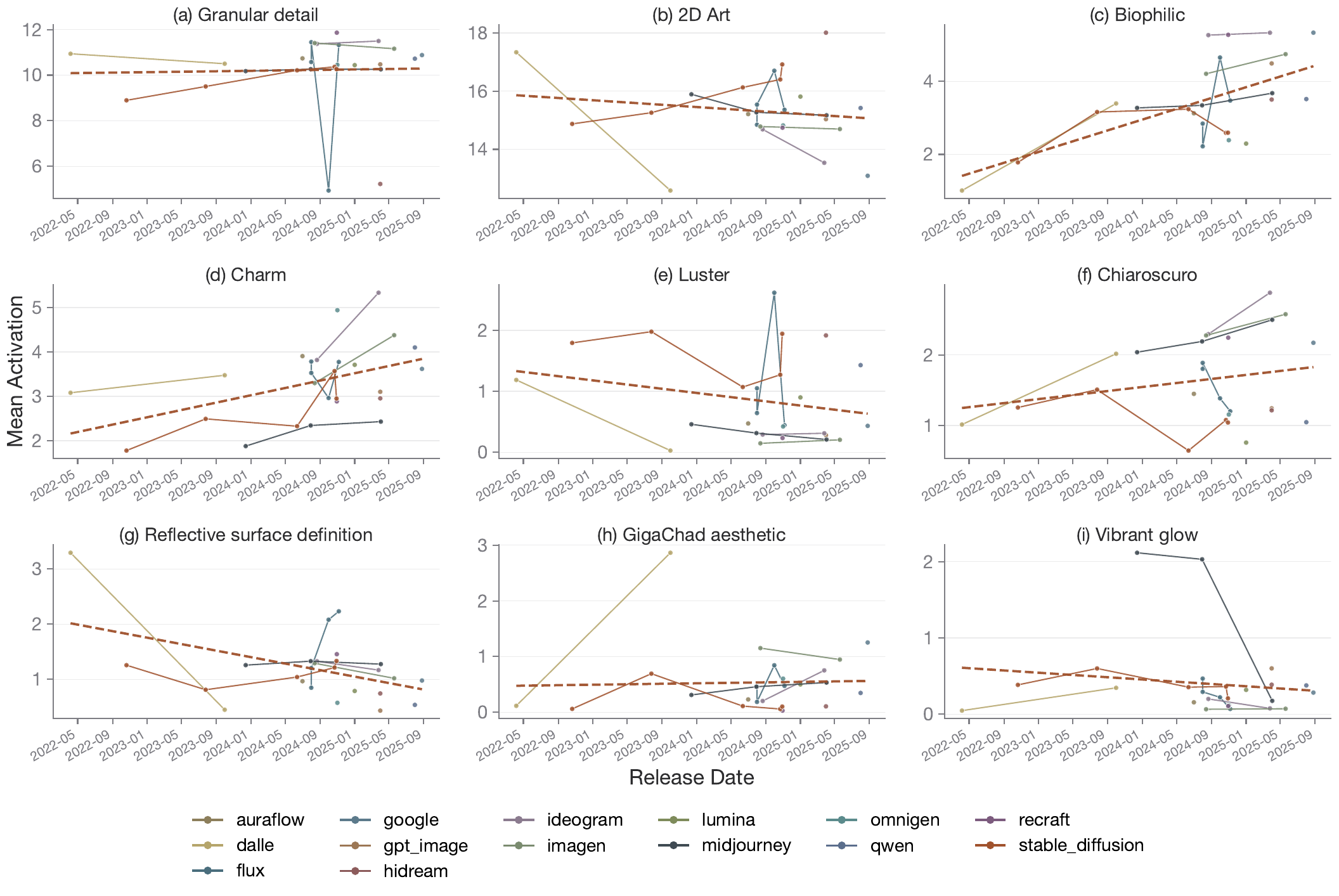}
    \caption{\textbf{Concept-level evolution across the generator population.} Each panel tracks one labeled SAE concept's mean activation versus release date, with one line per model family. Panels show the concepts with the highest cross-model variance.}
    \label{fig:f2_3_concept_evolution_over_time}
\end{figure*}

\FloatBarrier
\subsection{Family-level Trends}
\label{app:add_find_family}

\begin{table*}[!t]
    \centering
    \small
    \caption{Within-family drift across versions. ``drift'' is cosine distance between the family's earliest and latest released models on the main subset; the last two columns measure each end-point's distance to the global generator centroid, indicating whether the family has moved toward or away from the AI-consensus aesthetic.}
    \label{tab:family_drift_summary}
    \begin{tabular}{lrllrrr}
    \toprule
    \textbf{family} & \textbf{vers.} & \textbf{first} & \textbf{last} & \textbf{drift} & \textbf{first $\to$ global} & \textbf{last $\to$ global} \\
    \midrule
    dalle & 2 & dall\_e\_2 & dall\_e\_3 & 0.0722 & 0.0198 & 0.0335 \\
    flux & 4 & flux1\_dev & flux1\_ultra & 0.0117 & 0.0066 & 0.0073 \\
    ideogram & 2 & ideogram\_v2 & ideogram\_v3 & 0.0128 & 0.0125 & 0.0261 \\
    imagen & 2 & imagen\_3 & imagen\_4 & 0.0045 & 0.0097 & 0.0113 \\
    midjourney & 3 & midjourney\_v6 & midjourney\_v7 & 0.0154 & 0.0293 & 0.0227 \\
    stable\_diffusion & 6 & sd15 & sd35\_medium & 0.0297 & 0.0346 & 0.0071 \\
    \bottomrule
    \end{tabular}
\end{table*}

\begin{figure}[!t]
    \centering
    \includegraphics[width=\linewidth]{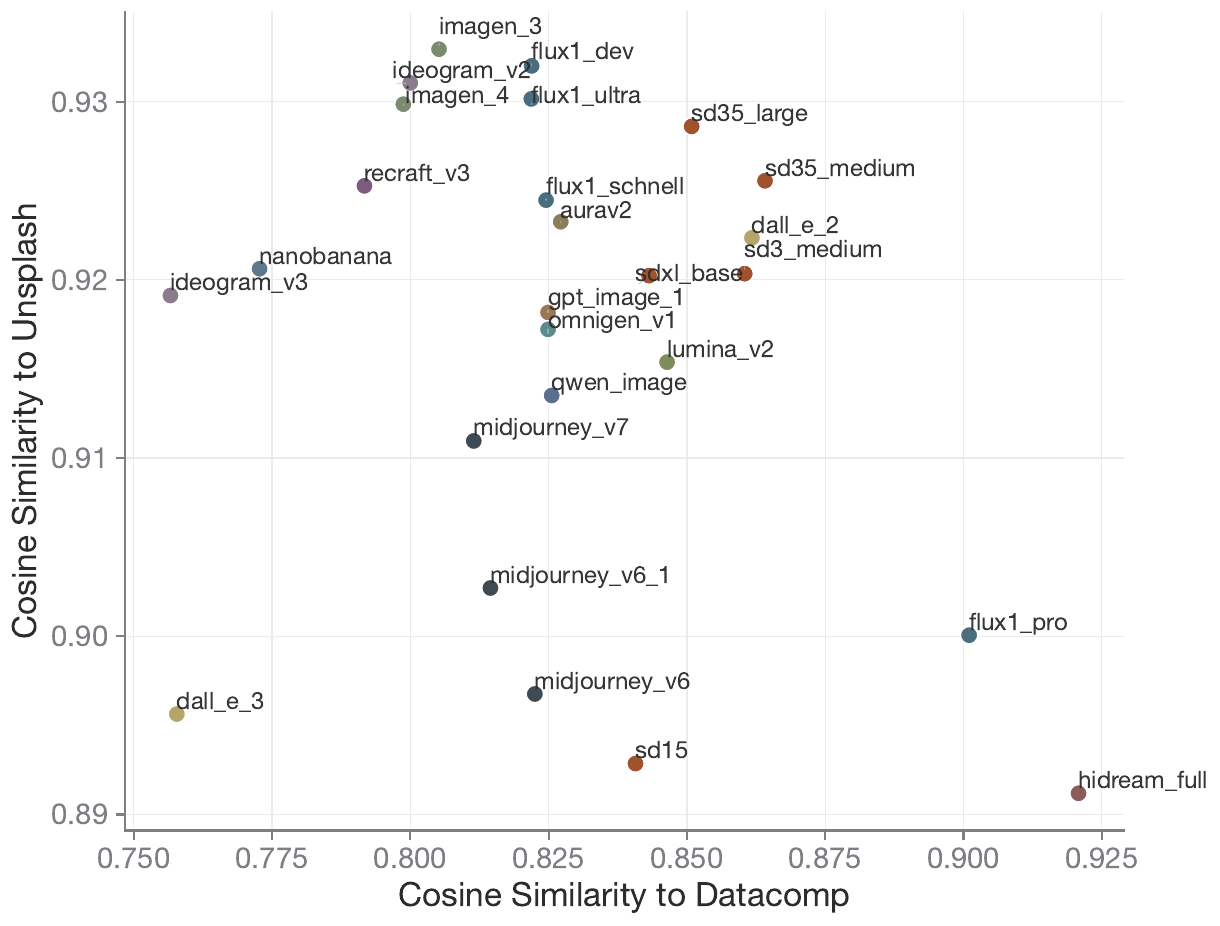}
    \caption{\textbf{All generators positioned in $(datacomp, unsplash)$ reference space.} Coordinates are cosine similarities of each model's main-subset profile to the corresponding reference distribution. Color encodes the family and marker shape the provider, without inter-family lines.}
    \label{fig:f3_1_datacomp_vs_unsplash}
\end{figure}

\begin{figure}[!t]
    \centering
    \includegraphics[width=\linewidth]{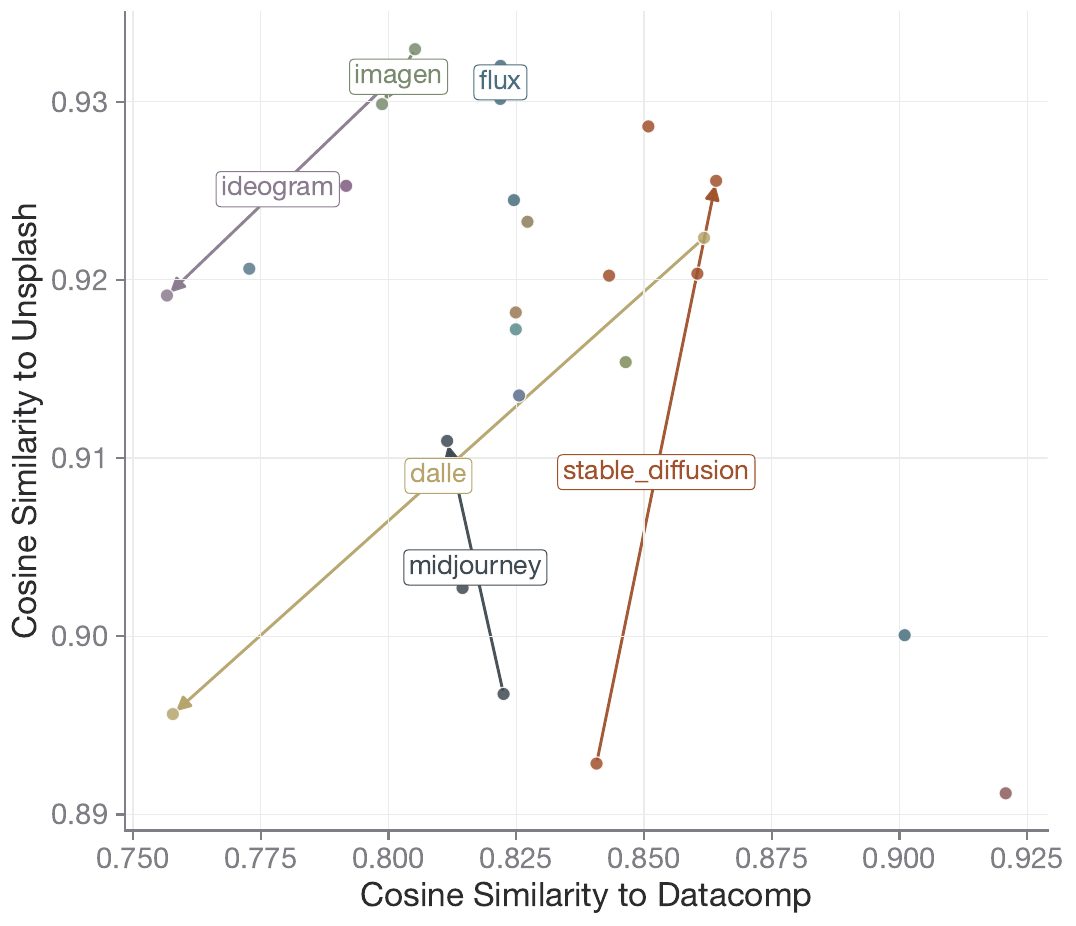}
    \caption{\textbf{Per-family drift in $(datacomp, unsplash)$ reference space.} Arrows connect each family's oldest version (tail) to its newest (head) in the same coordinates as Fig.~\ref{fig:f3_1_datacomp_vs_unsplash}. Direction indicates whether the family has trended toward $(datacomp)$, toward $(unsplash)$, or away from both.}
    \label{fig:f3_4_family_arrows_datacomp_vs_unsplash}
\end{figure}

\FloatBarrier

\subsection{Reference Comparison}
\label{app:add_find_reference}

\begin{table}[!t]
    \centering
    \small
    \caption{Closest reference distribution per generator. For each model, the reference whose population profile most closely matches the model's main-subset profile, with cosine similarity reported. Generators are ordered by similarity.}
    \label{tab:closest_reference_per_model}
    \begin{tabular}{llr}
    \toprule
    \textbf{model} & \textbf{closest reference} & \textbf{cosine sim.} \\
    \midrule
    imagen\_3 & unsplash & 0.9329 \\
    flux1\_dev & unsplash & 0.9320 \\
    ideogram\_v2 & unsplash & 0.9311 \\
    flux1\_ultra & unsplash & 0.9302 \\
    imagen\_4 & unsplash & 0.9299 \\
    sd35\_large & unsplash & 0.9286 \\
    dall\_e\_2 & photojournalism & 0.9283 \\
    sd35\_medium & photojournalism & 0.9268 \\
    recraft\_v3 & unsplash & 0.9253 \\
    flux1\_schnell & unsplash & 0.9245 \\
    aurav2 & unsplash & 0.9233 \\
    lumina\_v2 & photojournalism & 0.9216 \\
    hidream\_full & datacomp & 0.9208 \\
    nanobanana & unsplash & 0.9206 \\
    sd3\_medium & unsplash & 0.9203 \\
    sdxl\_base & unsplash & 0.9202 \\
    ideogram\_v3 & unsplash & 0.9191 \\
    gpt\_image\_1 & unsplash & 0.9182 \\
    omnigen\_v1 & unsplash & 0.9172 \\
    qwen\_image & unsplash & 0.9135 \\
    midjourney\_v7 & unsplash & 0.9110 \\
    midjourney\_v6\_1 & unsplash & 0.9027 \\
    flux1\_pro & datacomp & 0.9010 \\
    midjourney\_v6 & unsplash & 0.8968 \\
    dall\_e\_3 & unsplash & 0.8956 \\
    sd15 & photojournalism & 0.8955 \\
    sd15\_lcm & datacomp & 0.8130 \\
    \bottomrule
    \end{tabular}
\end{table}

\begin{figure}[H]
    \centering
    \includegraphics[width=\linewidth]{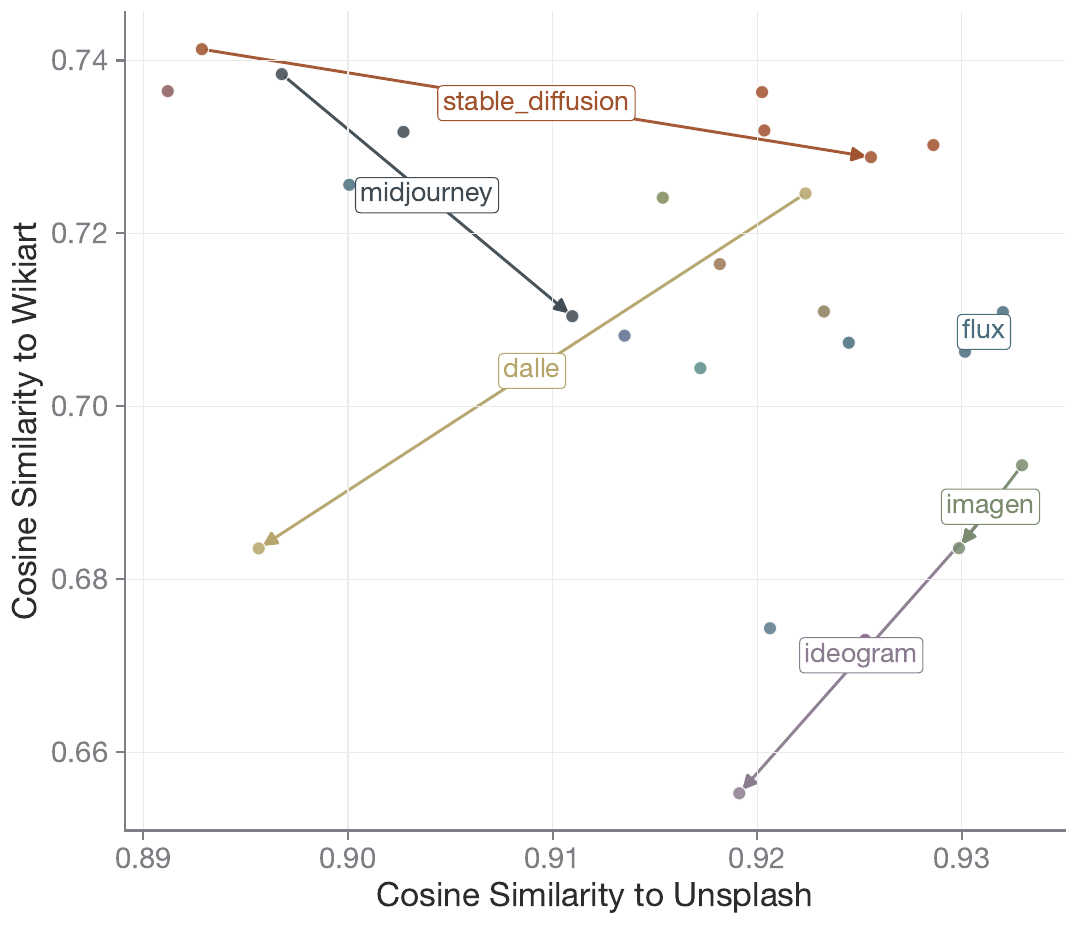}
    \caption{\textbf{Per-family drift in $(unsplash, wikiart)$ reference space.} Arrows connect each family's oldest version (tail) to its newest (head). Direction indicates whether the family has trended toward $(unsplash)$, toward $(wikiart)$, or away from both.}
    \label{fig:f3_4_family_arrows_unsplash_vs_wikiart}
\end{figure}

\FloatBarrier

\subsection{Reference Grounding and Convergence by Prompt Category}
\label{app:add_find_category}

The prompt distribution is style-neutral by construction but not content-neutral, and a prompt can imply a visual genre without naming one (e.g., interiors, food, and portraits might invite a photographic look on their own). If so, the ``photographic, not artistic'' result of Sec.~\ref{subsec:findings_q4} would partly reflect the subject distribution of the prompt bank instead of a property of the generators. We test this directly by conditioning on content. We recompute the profiles from the images of each prompt group alone, compare them against the unconditioned reference profiles, and re-derive every reference and convergence statistic within the group.

\begin{table}[t]
    \centering
    \small
    \caption{\textbf{Reference grounding and convergence within each prompt group.} Profiles recomputed from that group's images alone, against the unconditioned reference profiles. \emph{photo. closest} and \emph{wikiart far.} count generators with coverage in the group, with \emph{photographic} meaning any panel member other than \texttt{wikiart}. \emph{gap} is the mean \texttt{Unsplash}-minus-\texttt{wikiart} cosine similarity. \emph{disp.} is the mean pairwise distance within a release-year cohort. Coverage gaps are due to missing images. The three Midjourney releases have no \emph{scenes} or \emph{paraphrase} pool, and the \emph{temporal} subset contains no 2022-cohort generator, so its contraction cell cannot be tested.}
    \label{tab:per_category}
    \begin{tabular}{lrccrrrc}
    \toprule
    \textbf{prompt group} & \textbf{$|G|$} & \makecell{\textbf{photo.}\\\textbf{closest}} & \makecell{\textbf{wikiart}\\\textbf{far.}} & \textbf{gap} & \makecell{\textbf{disp.}\\\textbf{2022}} & \makecell{\textbf{disp.}\\\textbf{2024}} & \makecell{\textbf{contr.}\\\textbf{holds}} \\
    \midrule
    main (all)     & 26 & 26/26 & 26/26 & $+0.206$ & 0.045 & 0.029 & yes \\
    \midrule
    \emph{abstract}   & 26 & 26/26 & 26/26 & $+0.115$ & 0.136 & 0.067 & yes \\
    \emph{objects}    & 26 & 26/26 & 26/26 & $+0.221$ & 0.049 & 0.029 & yes \\
    \emph{people}     & 26 & 26/26 & 26/26 & $+0.193$ & 0.089 & 0.038 & yes \\
    \emph{scenes}     & 23 & 23/23 & 23/23 & $+0.246$ & 0.045 & 0.033 & yes \\
    \midrule
    leaderboard    & 26 & 26/26 & 26/26 & $+0.179$ & 0.085 & 0.041 & yes \\
    paraphrase     & 23 & 23/23 & 23/23 & $+0.221$ & 0.056 & 0.027 & yes \\
    temporal       & 20 & 20/20 & 20/20 & $+0.207$ & ---   & 0.036 & n/a \\
    \bottomrule
    \end{tabular}
\end{table}

The direction of the finding is the same across all eight groups (Tab.~\ref{tab:per_category}). Every generator with coverage is closest to a photographic reference, and \texttt{wikiart} is the farthest reference for every generator in every category. As expected, the \emph{magnitude} varies with content. The \texttt{Unsplash}-minus-\texttt{wikiart} gap is largest for \emph{scenes} ($+0.246$) and \emph{objects} ($+0.221$) and smallest for \emph{abstract} ($+0.115$, compared to $+0.206$ on the full bank). Subject matter thus affects the strength of the photographic pull but not its direction. The \emph{abstract} category is the most informative case. Its prompts describe geometry with no natural photographic reading, and it is also the category that our style-neutrality probe flags (App.~\ref{app:style_neutrality}), yet all $26$ generators remain closest to a photographic reference and farthest from \texttt{wikiart} on it. The weakest margin anywhere in the grid is \texttt{sd15} on abstract prompts, at $+0.039$. The $2022 \to 2024$ contraction in cohort dispersion likewise holds within every category that contains a 2022 cohort.

Two caveats apply. First, we build the per-category profiles from $80$ images per generator, compared to ${\sim}320$ in the whole-roster analysis, so the per-model similarities are noisier. The direction is unanimous, but individual rankings among the photographic references should not be over-interpreted. Second, on abstract prompts, the closest reference shifts to \texttt{photojournalism} for $18$ of $26$ generators. We do not rely on this attribution, since removing \texttt{photojournalism} from the panel entirely leaves every generator in every category closest to \texttt{Unsplash} or \texttt{datacomp}.

\subsection{Cross-Family Convergence}
\label{app:add_find_convergence}

\begin{table*}[!t]
    \centering
    \small
    \caption{Hierarchical-clustering assignment of generators (average linkage on cosine distance, K cuts pre-registered). Each row lists the members of one cluster.}
    \label{tab:cluster_summary}
    \begin{tabular}{lr>{\raggedright\arraybackslash}p{0.8\linewidth}}
    \toprule
    \textbf{cluster} & \textbf{$|m|$} & \textbf{members} \\
    \midrule
    0 & 1 & sd15 \\
    1 & 1 & sd15\_lcm \\
    2 & 2 & flux1\_pro, hidream\_full \\
    3 & 23 & aurav2, dall\_e\_2, dall\_e\_3, flux1\_dev, flux1\_schnell, flux1\_ultra, gpt\_image\_1, ideogram\_v2, ideogram\_v3, imagen\_3, imagen\_4, lumina\_v2, midjourney\_v6, midjourney\_v6\_1, midjourney\_v7, nanobanana, omnigen\_v1, qwen\_image, recraft\_v3, sd35\_large, sd35\_medium, sd3\_medium, sdxl\_base \\
    \bottomrule
    \end{tabular}
\end{table*}

\begin{figure}[!t]
    \centering
    \includegraphics[width=\linewidth]{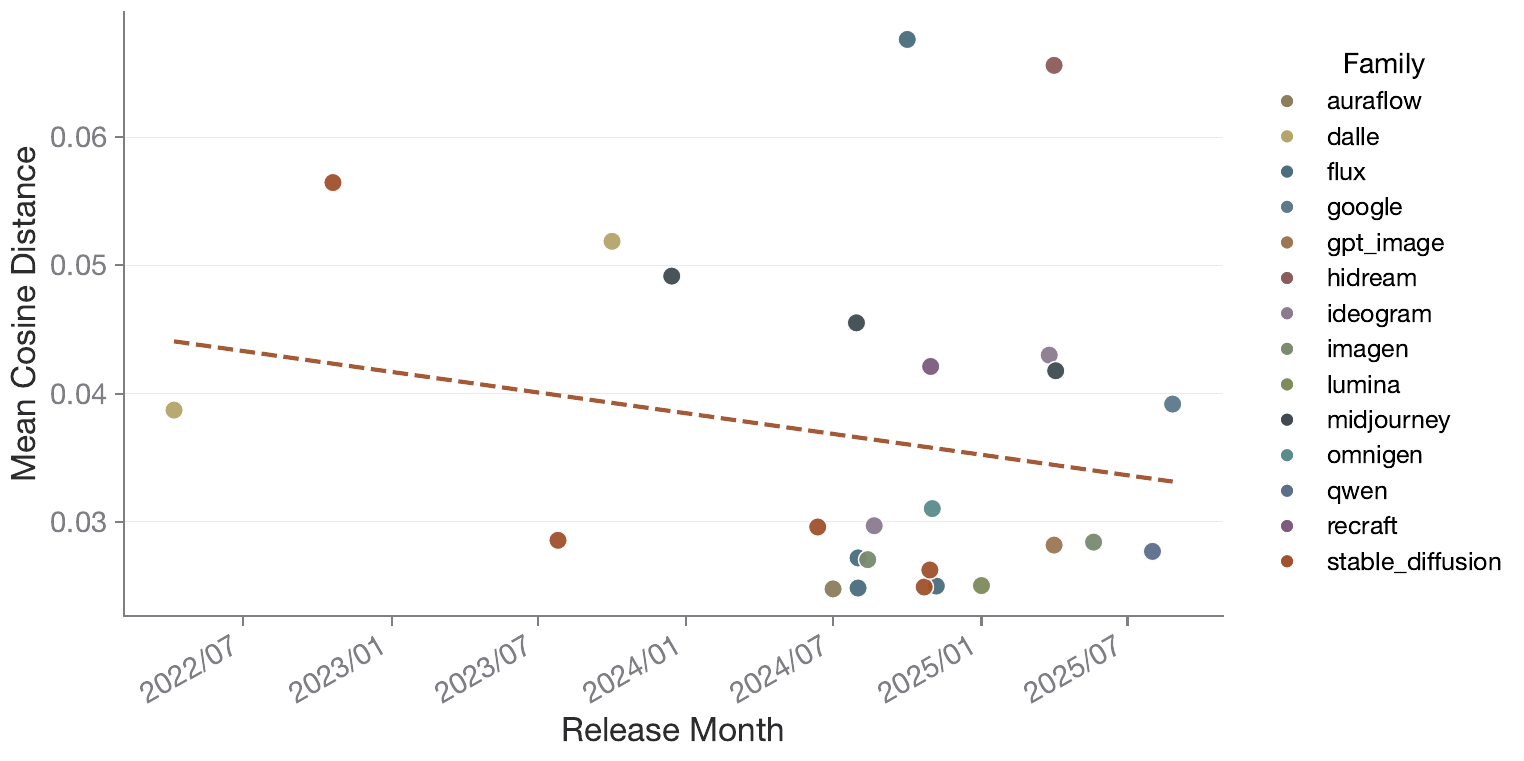}
    \caption{\textbf{Population dispersion by release-year cohort.} The thick line is the mean pairwise cosine distance among all generators released in that year; thin lines are per-provider subsets. Falling = convergence (Kleinberg--Bommasani); rising = divergence (Raghavan); differential by provider = compositional shifts within fixed clusters.}
    \label{fig:f4_1_dispersion_by_release_year}
\end{figure}

\begin{figure}[!t]
    \centering
    \includegraphics[width=\linewidth]{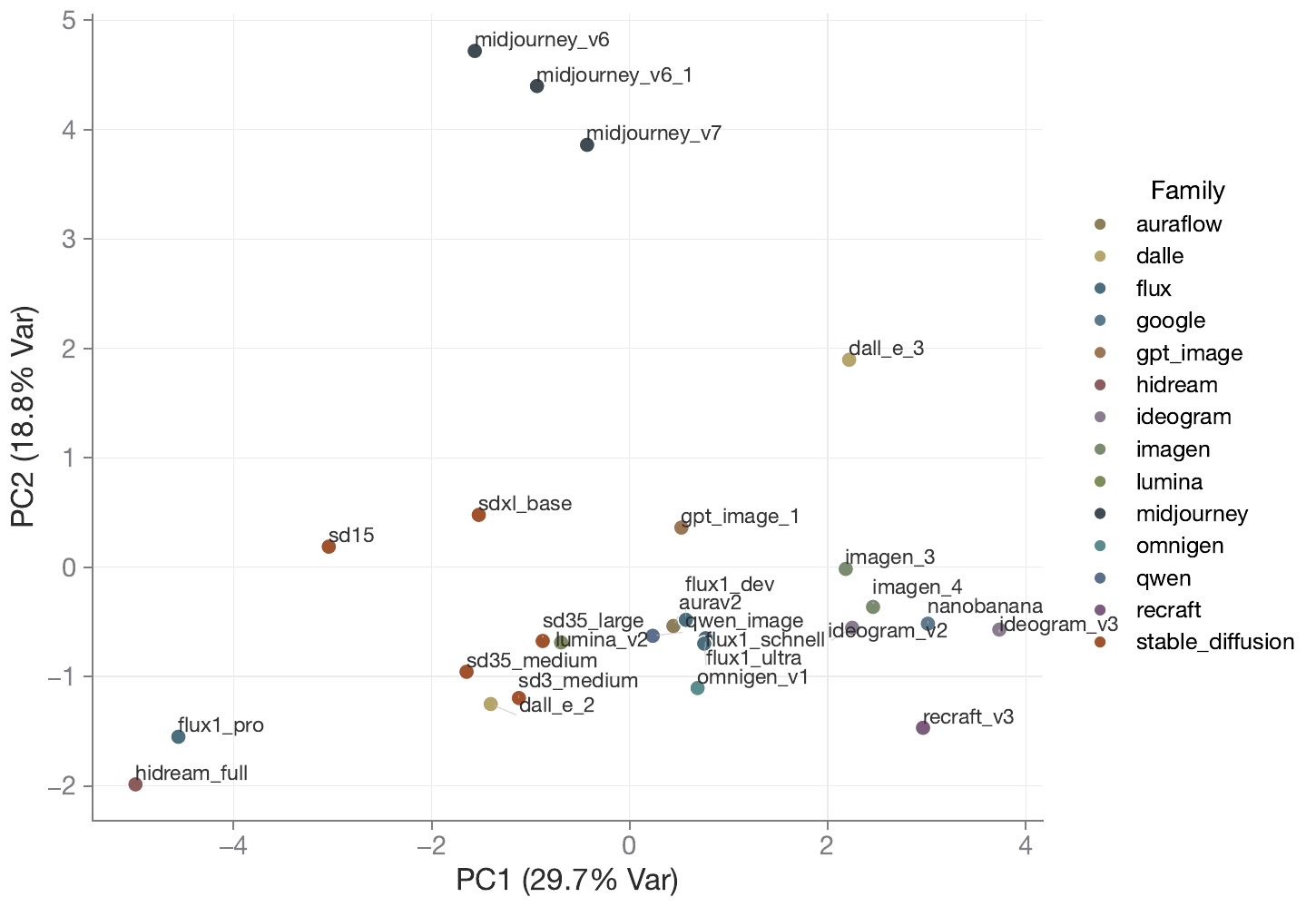}
    \caption{\textbf{All generators in 2D PCA on the main subset.} Color encodes model family, marker shape encodes provider. Models near the centroid of the cloud are closer to the AI-consensus aesthetic; models in the periphery are distinctive.}
    \label{fig:f4_3_pca_embedding}
\end{figure}

\FloatBarrier

\subsection{Clustering, Distance-Metric, and Roster Sensitivity}
\label{app:add_find_sensitivity}

Sec.~\ref{subsec:findings_q5} reports a cluster partition and two trend statistics, each of which depends on four choices (the distance, the linkage, the cut $K$, and the roster). We vary all four, after first reproducing the baseline exactly.

\begin{table}[t]
    \centering
    \small
    \caption{\textbf{Sensitivity of the clustering and convergence conclusions.} Each row re-runs the analysis of Sec.~\ref{subsec:findings_q5} under one distance/linkage choice. \emph{Intact} means the largest cluster at $K = 4$ still contains at least one release from every multi-release family; ARI is the adjusted Rand index against the reported partition. The two trend statistics depend on the distance only, not the linkage. Shrinkage-Mahalanobis~\citep{ledoit2004well} is reported for completeness but is uninformative at $n = 27$ generators against $p = 571$ non-degenerate concepts, since all $325$ pairwise distances collapse into the band $[8.25, 8.58]$.}
    \label{tab:cluster_sensitivity}
    \begin{tabular}{llccccc}
    \toprule
    \textbf{distance} & \textbf{linkage} & \makecell{\textbf{largest}\\\textbf{cluster}} & \textbf{intact} & \textbf{ARI} & \makecell{\textbf{pairs}\\\textbf{conv.}} & \makecell{\textbf{contrac-}\\\textbf{tion}} \\
    \midrule
    cosine (reported)       & average  & 23 & yes & 1.000 & 8/10 & $23.8\%$ \\
    Euclidean               & average  & 23 & yes & 1.000 & 8/10 & $13.8\%$ \\
    correlation             & average  & 23 & yes & 1.000 & 8/10 & $23.6\%$ \\
    standardized Euclidean  & average  & 22 & no  & 0.330 & 8/10 & $\phantom{0}7.4\%$ \\
    Mahalanobis (shrinkage) & average  & 24 & yes & 0.494 & 6/10 & $\phantom{0}0.2\%$ \\
    \midrule
    cosine                  & complete & 17 & no  & 0.302 & 8/10 & $23.8\%$ \\
    Euclidean               & complete & 17 & no  & 0.302 & 8/10 & $13.8\%$ \\
    Euclidean               & Ward     & 17 & no  & 0.302 & 8/10 & $13.8\%$ \\
    \bottomrule
    \end{tabular}
\end{table}

\paragraph{The partition holds at $K = 4$.} Euclidean and correlation distance under average linkage recover the reported partition \emph{identically} (adjusted Rand index $1.0$, cophenetic correlation $0.97$ and $1.00$), so the $23$-member consensus cluster and its three outliers are not artifacts of cosine geometry (Tab.~\ref{tab:cluster_sensitivity}). Complete linkage and Ward subdivide the partition, splitting the consensus cluster into a $17$-member core and a $7$-member subgroup (\{\texttt{dall\_e\_3}, \texttt{ideogram\_v2}, \texttt{ideogram\_v3}, \texttt{imagen\_3}, \texttt{imagen\_4}, \texttt{nanobanana}, \texttt{recraft\_v3}\}), both of which still span multiple families, while the same outliers separate first. Standardized Euclidean distance up-weights low-variance concepts and splits off the Midjourney trio one cut earlier. Under \emph{no} configuration, including our own, does the consensus cluster survive to $K \geq 5$, where the Midjourney trio is always the first to leave. As such, the clustering claim should be read at $K = 4$.

\paragraph{The contraction is robust across distances.} The direction of the $2022 \to 2024$ cohort contraction holds under all five distances, and exactly $8$ of $10$ family pairs converge under cosine, Euclidean, standardized Euclidean, and correlation distance, at contractions between $7.4\%$ and $23.8\%$. The exception is shrinkage-Mahalanobis, which we include for completeness. With $n = 27$ generators and $p = 571$ concepts, the covariance is rank-deficient, and the shrinkage needed to condition it whitens away most of the between-model structure, so all $325$ pairwise distances fall in the band $[8.25, 8.58]$. We take this to mean that the metric is uninformative at this $n/p$ ratio, but we still report it as a negative result.

\begin{table}[t]
    \centering
    \small
    \caption{\textbf{Roster leave-one-out on the cross-family contraction.} Cosine distance and the pairing rule of Sec.~\ref{subsec:findings_q5}; contraction is $(\textrm{earliest} - \textrm{latest}) / \textrm{earliest}$ over the cross-family mean. Dropping a family leaves six pairs. The lower block reports the $14$ single-model leave-outs, of which only \texttt{sd15} changes the sign.}
    \label{tab:leave_one_out}
    \begin{tabular}{lrrrr}
    \toprule
    \textbf{left out} & \textbf{converging} & \textbf{earliest} & \textbf{latest} & \textbf{contraction} \\
    \midrule
    --- (full roster)         & 8/10 & 0.0466 & 0.0355 & $+23.8\%$ \\
    \midrule
    DALL-E                    & 5/6  & 0.0489 & 0.0325 & $+33.5\%$ \\
    Ideogram                  & 5/6  & 0.0501 & 0.0358 & $+28.5\%$ \\
    Midjourney                & 5/6  & 0.0423 & 0.0313 & $+26.0\%$ \\
    Imagen                    & 4/6  & 0.0522 & 0.0428 & $+18.0\%$ \\
    Stable Diffusion          & 5/6  & 0.0393 & 0.0349 & $+11.2\%$ \\
    \midrule
    any single model ($13$ of $14$) & 5/6--8/10 & --- & --- & $\geq +17.6\%$ \\
    \texttt{sd15} (the exception)   & 6/10 & 0.0354 & 0.0355 & $-0.3\%$ \\
    \bottomrule
    \end{tabular}
\end{table}

\paragraph{Roster composition.} Dropping any one family leaves the contraction positive (between $+11.2\%$ and $+33.5\%$), with a majority of the remaining pairs converging in every case (Tab.~\ref{tab:leave_one_out}). Dropping any one model leaves it at $+17.6\%$ or more in $13$ of $14$ cases. The single sign flip is \texttt{sd15}, which is the roster's only open-weight release from 2022. Removing it moves the ``earliest'' anchor of the Stable Diffusion family forward to SDXL (2023/07) and shortens the window of the earliest-versus-latest comparison from roughly $2.5$ years to $1.5$, at which point the mean contraction vanishes ($-0.3\%$). The cohort-dispersion trend, which does not pair earliest and latest releases, is unaffected. We attribute the vanishing contraction to the shorter time window. Still, the \emph{magnitude} of the cross-family contraction depends on \texttt{sd15} anchoring the early cohort, and the claim should be read with this dependence in mind.

\FloatBarrier

\newpage
\section{Aesthetic Profiles as a Training-Time Control Signal}
\label{app:control}

Sec.~\ref{sec:discussion} argues that the same method that \emph{measures} a default aesthetic can also be used to \emph{shape} one. Here, we test this claim on an open-weight generator, where we control the training loop. We present it as a demonstration of what the methodology enables; we do not claim a contribution to fine-tuning, and none of the findings in Sec.~\ref{sec:findings} depend on it.

\paragraph{Setup.} Every arm fine-tunes SD~1.5 with a LoRA~\citep{hu2022lora} on content-neutral captions, and we evaluate it at fixed checkpoints with the unchanged \textit{LatentAesthetic} pipeline (the same prompt draw, SAE, and reference profiles). The target is the \texttt{wikiart} reference profile. We chose it because it is the farthest reference for every generator in the roster (Sec.~\ref{subsec:findings_q4}), so moving toward it means moving against the default shared across the roster. We track the \emph{photographic-versus-art margin} $\cos(\bar{\mathbf{z}}_{g}, \bar{\mathbf{z}}_{\texttt{Unsplash}}) - \cos(\bar{\mathbf{z}}_{g}, \bar{\mathbf{z}}_{\texttt{wikiart}})$, which an intervention toward the target should shrink, as well as CLIPScore~\citep{hessel2021clipscore} as a prompt-adherence control that should stay flat. Tab.~\ref{tab:control} reports the results.

\begin{table}[t]
    \centering
    \small
    \setlength{\tabcolsep}{4pt}
    \caption{\textbf{The aesthetic profile as a training-time control signal.} All arms fine-tune SD~1.5 with a LoRA~\citep{hu2022lora} under content-neutral captions and are re-measured with the unchanged \textit{LatentAesthetic} pipeline on the same $160$-prompt evaluation draw. \emph{margin} is $\cos(\bar{\mathbf{z}}_{g}, \bar{\mathbf{z}}_{\texttt{Unsplash}}) - \cos(\bar{\mathbf{z}}_{g}, \bar{\mathbf{z}}_{\texttt{wikiart}})$, i.e., how much more photographic than art-historical the default is; a target-directed intervention should shrink it. CLIPScore~\citep{hessel2021clipscore} tracks prompt adherence and should not move.}
    \label{tab:control}
    \begin{tabular}{llrrrrr}
    \toprule
    \textbf{arm} & \textbf{training data} & \textbf{steps} & \textbf{$\cos \texttt{wikiart}$} & \textbf{$\cos \texttt{Unsplash}$} & \textbf{margin} & \textbf{CLIPScore} \\
    \midrule
    baseline (SD 1.5)  & ---                       & 0     & 0.6801 & 0.7943 & 0.1142 & 0.2521 \\
    \midrule
    \multicolumn{7}{l}{\emph{(i) Profile as a validation-set monitor}} \\
    monitor            & WikiArt                   & 250   & 0.6894 & 0.7862 & 0.0968 & 0.2505 \\
    monitor            & WikiArt                   & 500   & 0.6904 & 0.7824 & 0.0920 & 0.2510 \\
    monitor            & WikiArt                   & 1000  & 0.6892 & 0.7787 & 0.0895 & 0.2487 \\
    monitor            & WikiArt                   & 2000  & 0.6898 & 0.7775 & \textbf{0.0878} & 0.2515 \\
    \midrule
    \multicolumn{7}{l}{\emph{(ii) Profile as a data-curation criterion (unlabeled pool: ArtBench $+$ DiffusionDB $+$ COCO)}} \\
    profile-selected   & top $6$K by profile score & 1000  & 0.6881 & 0.7936 & \textbf{0.1055} & 0.2544 \\
    random control     & random $6$K, same pool    & 1000  & 0.6777 & 0.7892 & 0.1115 & 0.2553 \\
    \midrule
    \multicolumn{7}{l}{\emph{(iii) Profile as a differentiable auxiliary objective, on the random-control data}} \\
    $\lambda = 0.3$    & random $6$K               & 1000  & 0.6887 & 0.7897 & \textbf{0.1009} & 0.2508 \\
    $\lambda = 0.3$    & random $6$K               & 2000  & 0.6759 & 0.6730 & $-0.0029$ & 0.2051 \\
    \bottomrule
    \end{tabular}
\end{table}

\paragraph{(i) The profile as a validation-set monitor.} When fine-tuning on WikiArt, the measured default moves toward the target at every checkpoint (margin $0.114 \to 0.088$, a $23\%$ contraction over $2{,}000$ steps), while prompt adherence stays flat at CLIPScore $0.252 \pm 0.002$. Unlike a scalar monitor, the per-concept deltas show what moved. \texttt{Thick brushwork} rises from $0.18$ to $0.54$, while the three concepts that Sec.~\ref{subsec:findings_q5} identifies as the roster's rising consensus (\texttt{Charm}, \texttt{Granular detail}, and \texttt{Biophilic}) all fall. As such, we can read the intervention as a movement in interpretable aesthetic properties, which neither FID nor a preference score can report.

\begin{table}[t]
    \centering
    \small
    \caption{\textbf{Three simulated training failures, as seen by a scalar monitor and by the concept layer.} Each arm repeats the healthy monitor run of Tab.~\ref{tab:control} with one defect injected. \texttt{Thick brushwork} is the target style's own signature concept and should rise; the rightmost column reports what the concept decomposition surfaces that the scalars do not. The baseline margin is $0.1142$, and the healthy run reaches $0.0878$ by step $2000$ with \texttt{Thick brushwork} at $+0.36$.}
    \label{tab:control_failures}
    \begin{tabular}{llrrrl}
    \toprule
    \textbf{injected defect} & \textbf{steps} & \textbf{margin} & \textbf{CLIPScore} & \makecell{\textbf{Thick}\\\textbf{brushwork}} & \textbf{what the concept layer reports} \\
    \midrule
    none (healthy)      & 1000 & 0.0895 & 0.2487 & $+0.39$ & --- \\
                        & 2000 & 0.0878 & 0.2515 & $+0.36$ & \\
    \midrule
    $50\%$ corrupted    & 1000 & 0.0828 & 0.2508 & $+0.31$ & \texttt{Patina} $+0.91$, \\
    (noise $+$ JPEG)    & 2000 & 0.0849 & 0.2514 & $+0.35$ & \texttt{Cellular Structure} $+0.57$ \\
    \midrule
    brushwork-heavy     & 1000 & 0.0936 & 0.2527 & $+0.21$ & approach stalls, then reverses; \\
    images removed      & 2000 & 0.0965 & 0.2558 & $+0.31$ & target concept's rise damped \\
    \midrule
    wrong dataset       & 1000 & 0.1143 & 0.2546 & --- & no movement toward the target \\
    (generic pool)      & 2000 & 0.1171 & 0.2558 & --- & at any checkpoint \\
    \bottomrule
    \end{tabular}
\end{table}

\paragraph{Catching training failures.} To test whether the concept layer catches failures that scalar metrics miss, we injected three realistic training defects into the same run (Tab.~\ref{tab:control_failures}). Under \emph{data corruption} ($50\%$ of images degraded with heavy noise and aggressive JPEG compression), the scalar metrics look healthy, with CLIPScore flat and the margin contracting faster than in the clean run. However, the concept decomposition shows that concepts mimicking the degradation drive this movement. \texttt{Patina} nearly doubles relative to the clean run, and \texttt{Cellular Structure}, which is absent from the clean run's top movers, becomes one of the largest deltas, since block artifacts read as texture. The trajectory also loses the strict monotonicity of the clean run. A scalar monitor would report this as progress; the decomposition shows that the corruption is driving it. Under the \emph{omission of a stylistic element} (removing the $30\%$ of images with the most brushwork, according to the activations of the brushwork concepts themselves), the approach to the target stalls and reverses after step $1{,}000$, and the rise of the omitted element is damped (only modestly, since the remaining paintings still contain brushwork), while CLIPScore again stays flat. Under a \emph{silent dataset mix-up} (training on a generic pool instead of WikiArt), the diffusion loss declines exactly as in a healthy run, yet the monitor shows no movement toward the target at the first checkpoint, which catches a bug that the loss curve does not show.

\paragraph{(ii) The profile as a data-curation criterion.} Next, we replace the hand-picked training data with a heterogeneous unlabeled pool (ArtBench~\citep{liao2022artbench}, DiffusionDB~\citep{wang2023diffusiondb}, and COCO~\citep{lin2014microsoft}, with no WikiArt images). From this pool, the profile selects the $6{,}000$ images whose concept activations most resemble the target, and we compare against a control fine-tuned on $6{,}000$ random images from the same pool. Without any human labels, the criterion picks out real paintings, as $81\%$ of the selection comes from ArtBench, with C\'ezanne, Monet, and Chagall at the top. Training on the selection moves the model toward the target (margin $-7.6\%$), while the random control does not ($-2.3\%$), and prompt adherence stays intact in both. The selection score is also diagnostic \emph{before} training. On an art-free pool, the best available candidates score far below real paintings ($0.55$ compared to $0.78$), and fine-tuning on them produces no movement, so the profile also predicts whether a pool can reach a target at all.

\paragraph{(iii) The profile as a differentiable auxiliary objective.} Finally, we place the profile directly in the loss as $\mathcal{L} = \mathcal{L}_{\mathrm{diffusion}} + \lambda \left(1 - \cos(\bar{\mathbf{z}}(\hat{\mathbf{x}}_{0}), \bar{\mathbf{z}}^{\star})\right)$, where $\hat{\mathbf{x}}_{0}$ is the model's one-step denoised prediction, and gradients flow through the SAE and the CLIP encoder into the LoRA weights. We train on the \emph{same random pool as the control in (ii)}, so any movement can be attributed to the profile term alone. The result is a controllable dose--response. At $\lambda = 0.3$ and $1{,}000$ steps, the margin contracts by $12\%$ with prompt adherence fully intact. When we push the objective further, the default crosses the midpoint between photography and art (which no data-side intervention reached), at a measurable cost to prompt adherence (CLIPScore drops from $0.251$ to $0.205$). This is the familiar trade-off of optimizing hard against a reward, and the monitor of (i) makes it visible through the two-sided reference distances.

\paragraph{Scope.} These runs isolate one factor at a time (first the composition of the training data, then the training objective) on a single open-weight generator, and show that each is \emph{sufficient} to move a default aesthetic in a targeted direction. They do not identify which factor produced the profiles we measure in Sec.~\ref{sec:findings} for any commercial generator, which remains out of scope (App.~\ref{app:claims}). A systematic grid over data mixture, preference tuning, and distillation on open-weight models is a natural follow-up, and these runs form one cell of it.

\end{document}